\documentclass[10pt,twocolumn,letterpaper]{article}

\usepackage[pagenumbers]{cvpr}
\usepackage[letterpaper,margin=1in,includefoot,footskip=24pt]{geometry}

\usepackage{placeins}
\usepackage{multirow}
\usepackage{colortbl}
\definecolor{referencefill}{RGB}{255,250,218}
\definecolor{trackfill}{RGB}{233,240,246}
\definecolor{replayblue}{RGB}{55,106,137}
\definecolor{replayorange}{RGB}{185,107,52}
\definecolor{replaygray}{RGB}{232,235,237}

\newcommand{\pending}[1]{\textcolor{BrickRed}{\textbf{TBD:} #1}}

\newif\ifroboexamreferences
\roboexamreferencestrue

\newif\ifroboexamappendix
\roboexamappendixtrue

\AtBeginDocument{%
  \crefname{section}{Sec.}{Secs.}%
  \Crefname{section}{Sec.}{Secs.}%
  \crefname{figure}{Fig.}{Figs.}%
  \Crefname{figure}{Fig.}{Figs.}%
  \crefname{table}{Table}{Tables}%
  \Crefname{table}{Table}{Tables}%
}
\DeclareRobustCommand{\suppref}[1]{%
  \begingroup
  \crefname{section}{Supp. Sec.}{Supp. Secs.}%
  \crefname{subsection}{Supp. Sec.}{Supp. Secs.}%
  \crefname{subsubsection}{Supp. Sec.}{Supp. Secs.}%
  \crefname{paragraph}{Supp. Sec.}{Supp. Secs.}%
  \crefname{figure}{Supp. Fig.}{Supp. Figs.}%
  \crefname{table}{Supp. Table}{Supp. Tables}%
  \crefname{equation}{Supp. Eq.}{Supp. Eqs.}%
  \ifroboexamappendix
    \cref{#1}
  \else
    \cref*{#1}
  \fi
  \endgroup
}

\definecolor{cvprblue}{rgb}{0.21,0.49,0.74}
\usepackage[pagebackref,breaklinks,colorlinks,allcolors=cvprblue]{hyperref}

\def\confName{CVPR}
\def\confYear{2027}

\title{RoboExam: A Shared-Task Benchmark for Robotic Components and Systems}

\newcommand{\roboauthor}[3]{\mbox{\href{https://openreview.net/profile?id=~#3}{\textcolor{black}{#1}}\textsuperscript{#2}}}
\newcommand{\roboauthorblock}{%
\begin{minipage}{0.98\textwidth}
\centering
\fontsize{10.5}{12.5}\selectfont
\roboauthor{Weimin Ouyang}{1,6}{Weimin_Ouyang3}\quad
\roboauthor{Jixian Wu}{1,6}{Jixian_Wu2}\quad
\roboauthor{Ziyi Wang}{2}{Ziyi_Wang33}\quad
\roboauthor{Yi Zhang}{6}{Yi_Zhang116}\quad
\roboauthor{Xiaobao Wei}{1,6}{Xiaobao_Wei1}\\
\roboauthor{Hao Jiang}{2}{Hao_Jiang33}\quad
\roboauthor{Bohua Zhang}{1,2,6}{Bohua_Zhang2}\quad
\roboauthor{Yichen Guo}{1,3}{Yichen_Guo3}\quad
\roboauthor{Sixiang Chen}{1}{Sixiang_Chen3}\quad
\roboauthor{Zhimo Song}{2}{Zhimo_Song1}\\
\roboauthor{Shilong Zou}{6}{Shilong_Zou1}\quad
\roboauthor{Haoran Li}{4,6}{Haoran_Li45}\quad
\roboauthor{Yang Ding}{1,6}{Yang_Ding14}\quad
\roboauthor{Meihao Fan}{5}{Meihao_Fan1}\quad
\roboauthor{Tinghao Wang}{1,2,6}{Tinghao_Wang2}\\
\roboauthor{Zhiyuan Qin}{1}{Zhiyuan_Qin1}\quad
\roboauthor{Xiaozhu Ju}{6}{Xiaozhu_Ju1}\quad
\roboauthor{Jian Tang}{6}{Jian_Tang5}\quad
\roboauthor{Shanghang Zhang}{1}{Shanghang_Zhang4}\par
\vspace{5pt}
{\fontsize{10}{12}\selectfont
\textsuperscript{1}Peking University\quad
\textsuperscript{2}University of Electronic Science and Technology of China\\
\textsuperscript{3}Nanyang Technological University\quad
\textsuperscript{4}University of Hong Kong\\
\textsuperscript{5}Renmin University of China\quad
\textsuperscript{6}Beijing Humanoid Robot Innovation Center\par}
\end{minipage}%
}
\author{\roboauthorblock}
\hypersetup{
  pdftitle={RoboExam: A Shared-Task Benchmark for Robotic Components and Systems},
  pdfauthor={Weimin Ouyang, Jixian Wu, Ziyi Wang, Yi Zhang, Xiaobao Wei, Hao Jiang, Bohua Zhang, Yichen Guo, Sixiang Chen, Zhimo Song, Shilong Zou, Haoran Li, Yang Ding, Meihao Fan, Tinghao Wang, Zhiyuan Qin, Xiaozhu Ju, Jian Tang, Shanghang Zhang}
}

\usepackage{tcolorbox}
\definecolor{roboaccent}{HTML}{605CB2}
\definecolor{roboabstractfill}{HTML}{F4F2FA}
\definecolor{roboheaderrule}{HTML}{D6D2E8}

\newcommand{\roboexamwebpage}{https://roboquiz.github.io/}
\newcommand{\roboexamcode}{https://github.com/roboquiz/roboquiz}
\newcommand{\roboexamdatahf}{https://huggingface.co/datasets/roboquiz/roboquiz}
\newcommand{\roboexamdatams}{https://modelscope.cn/datasets/roboquiz/roboquiz}
\definecolor{robocodelink}{HTML}{275D91}
\definecolor{robohflink}{HTML}{996000}
\definecolor{robomslink}{HTML}{1263AF}
\newcommand{\roboexamurl}[2]{\href{#2}{\textcolor{#1}{\bfseries\urlstyle{same}\expandafter\nolinkurl\expandafter{#2}}}}
\newcommand{\roboresourcerow}[4]{%
  \href{#4}{\raisebox{-2.5pt}{#1}}%
  & \textcolor{#3}{\textbf{#2}} & \roboexamurl{#3}{#4}\\[3pt]
}
\newcommand{\roboresources}{%
  {\fontsize{9}{11}\selectfont
  \setlength{\tabcolsep}{3pt}%
  \begin{tabular}{@{}lll@{}}
    \roboresourcerow{\includegraphics[height=11pt,width=13pt,keepaspectratio]{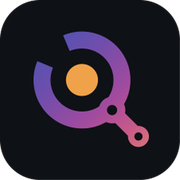}}{Webpage}{roboaccent}{\roboexamwebpage}
    \roboresourcerow{\includegraphics[height=11pt,width=13pt,keepaspectratio]{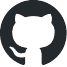}}{GitHub}{robocodelink}{\roboexamcode}
    \roboresourcerow{\includegraphics[height=11pt,width=13pt,keepaspectratio]{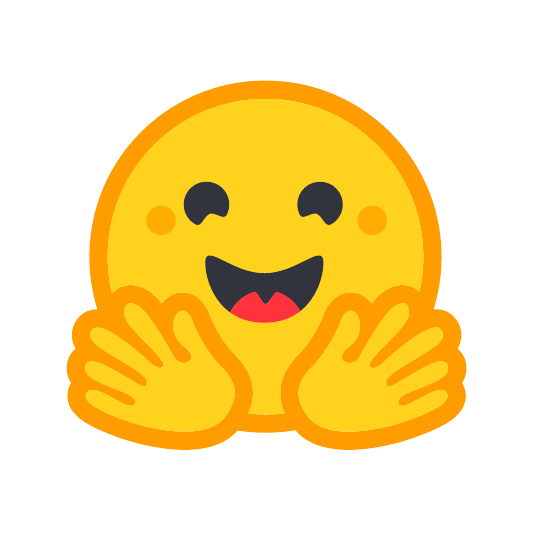}}{Hugging Face}{robohflink}{\roboexamdatahf}
    \roboresourcerow{\includegraphics[height=11pt,width=13pt,keepaspectratio]{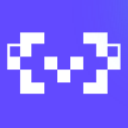}}{ModelScope}{robomslink}{\roboexamdatams}
  \end{tabular}\par}%
}

\newcommand{\roboheader}{%
  \noindent\makebox[\textwidth]{%
    \raisebox{-0.5\height}{\includegraphics[width=128pt]{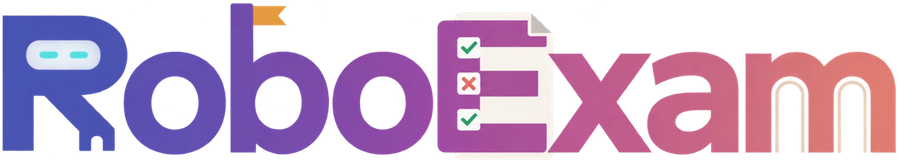}}%
    \hfill
    \raisebox{-0.5\height}{\includegraphics[width=94pt]{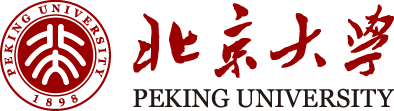}}%
    \hspace{17pt}%
    \raisebox{-0.5\height}{\includegraphics[width=94pt]{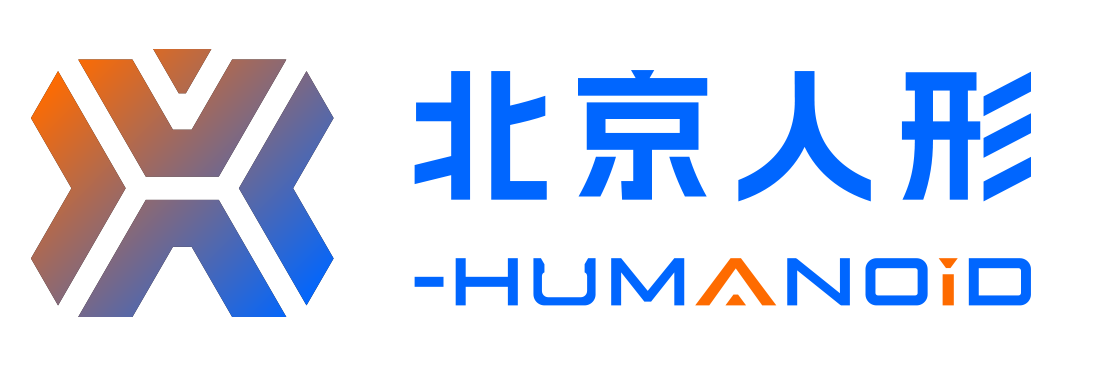}}%
  }\par
  \vspace{6pt}
  {\color{roboheaderrule}\hrule height 0.5pt}
}

\makeatletter
\renewcommand{\@maketitle}{%
  \newpage
  \roboheader
  \vspace{13pt}
  \begin{center}
    \parbox{0.8\textwidth}{\centering\Large\bfseries\@title}\par
    \vspace{9pt}
    \@author\par
  \end{center}
  \vspace{5pt}
  \begingroup
  \renewenvironment{abstract}{%
    \begin{tcolorbox}[colback=roboabstractfill,colframe=roboabstractfill,
      boxrule=0pt,arc=5pt,boxsep=0pt,left=12pt,right=12pt,
      top=10pt,bottom=11pt,before skip=0pt,after skip=0pt]
    {\color{roboaccent}\bfseries Abstract}\par\vspace{5pt}
    \normalfont\fontsize{10}{12}\selectfont\noindent\ignorespaces
  }{\par\vspace{6pt}
    \noindent\roboresources
    \end{tcolorbox}}
  \begin{abstract}
Robotic agents increasingly integrate vision-language reasoning, action-outcome prediction, and robot control into interactive control loops. However, vision-language models (VLMs), action-conditioned world models (ACWMs), and robot policies are typically evaluated on separate benchmarks with different tasks and conditions. This makes it difficult to compare their task-specific strengths and trace how component outputs inform execution. We therefore introduce \textbf{RoboExam}, a benchmark and evaluation toolkit with three simulation tracks for VLM agents, ACWMs, and robot policies. The tracks share manipulation tasks and evaluation conditions while retaining track-specific inputs and metrics. RoboExam comprises 24 manipulation tasks on a dual-arm platform, 2,400 training demonstrations, and 600 shared simulation evaluation cases under five conditions: in-distribution, visual, semantic, and behavioral variation, and failure recovery. A fourth track evaluates real-robot deployment. To study how forecasts are used within a system, we build a hybrid agent combining VLM reasoning, robotic skill execution, and an optional ACWM forecasting tool. Across tracks, VLM agents and robot policies excel on different tasks, and visual variation is the condition that most affects policies, ACWMs, and the hybrid agent. Decision replay shows that even with ground-truth futures, the agent rarely attains the local goal after a failed plan, even at states where an executable repair is known to exist.
\end{abstract}

  \endgroup

  \vspace{10pt}
}
\makeatother

\begin{document}
\maketitle
\section{Introduction}
\label{sec:intro}
Robotic agents increasingly combine vision-language reasoning, action-outcome prediction, and robot control, and they do so in different ways. Gemini Robotics 1.5 uses a vision-language model (VLM) to orchestrate a vision-language-action (VLA) model~\cite{gemini2025robotics15}. World Action Planner combines VLM-based action proposals with rollouts from action-conditioned world models (ACWMs) and optional learned policies~\cite{zhang2026worldactionplanner}. As such designs multiply, whether a task succeeds no longer tells the full story. \textbf{Where does each system excel, how does it respond to changing conditions, and how are its components' outputs used during execution?}

Existing benchmarks typically assess these components separately, focusing on embodied question answering and decision making~\cite{li2024embodied,majumdar2024openeqa,yang2025embodiedbench}, future video prediction~\cite{li2025worldmodelbench,li2026worldarena2,qin2025worldsimbench}, or robot task execution~\cite{robodojo2026,chen2025robotwin2,liu2023libero}. Two gaps remain in connecting these evaluations. First, differences in tasks and evaluation conditions make it difficult to compare where VLM agents and robot policies excel, or how execution and prediction respond to the same environmental change. Second, component scores alone do not reveal how their outputs are used within an integrated system: video prediction scores do not capture an agent’s interpretation or the effectiveness of its resulting actions. Addressing the first gap requires shared tasks and evaluation conditions; addressing the second requires tools that link predictions, interpretations, decisions, and execution outcomes.

To address the first gap, we introduce \textbf{RoboExam}, a benchmark and evaluation toolkit with three simulation tracks: VLM agents, ACWMs, and robot policies. All three tracks cover the same 600 simulation cases across 24 manipulation tasks and five conditions: in-distribution, visual, semantic, and behavioral variation, and failure recovery. The tracks share task and condition definitions while retaining appropriate inputs and metrics. Six overlapping task requirements---object grounding, spatial goals, functional interaction, pose alignment, order and stages, and multiple objects---guide task design and organize the results. This framework supports comparisons of task-specific strengths and responses to condition changes (\cref{sec:task-strengths,sec:condition-responses}). A fourth track evaluates real-robot deployment (\cref{sec:real-results}).

To address the second gap, we build a hybrid agent by adding an optional ACWM forecasting tool to PyRUA-Lean~\cite{si2026pyrualean}, a VLM-driven robot-control agent. Before executing a candidate plan, the agent can request a forecast of its outcome and then retain or revise the plan. RoboExam links each forecast to the agent's interpretation, subsequent actions, and physical outcomes. It also enables decision replay: the recorded state, observation history, and candidate plan remain fixed while the supplied video varies across model forecasts. Subsequent actions are evaluated against the same local physical goal. These tools let us examine how forecast information is interpreted and translated into physical action, including whether revisions effectively correct an unsuccessful plan (\cref{sec:system,sec:reference-experiments,sec:forecast-analysis}).

Our main contributions are as follows:
\begin{enumerate}[leftmargin=*,nosep]
  \item \textbf{A benchmark for comparing robotic components and systems.} RoboExam evaluates VLM agents, ACWMs, and robot policies on shared tasks and conditions, with an additional track for real-robot deployment.
  \item \textbf{A hybrid agent and diagnostic toolkit.} We provide an executable testbed for examining how forecast information is used during robot control and whether it enables effective physical correction.
  \item \textbf{Empirical findings across tracks and within an integrated system.} We identify complementary task strengths of VLM agents and policies despite similar aggregate success rates, and find visual variation to be the largest shift for the evaluated policies, ACWMs, and hybrid agent. In the hybrid agent, local correction remains rare with ground-truth futures even where executable repairs exist; linked records expose missed risk cues and ineffective physical revisions.
\end{enumerate}

\section{Related Work}
\label{sec:related}

\paragraph{Embodied-agent benchmarks.}
OpenEQA probes scene understanding through question answering~\cite{majumdar2024openeqa}, while EmbodiedBench tests vision-driven agents through interaction, including low-level manipulation~\cite{yang2025embodiedbench}. At the level of individual decision modules, Embodied Agent Interface evaluates goal interpretation, action sequencing, and transition modeling with fine-grained error categories~\cite{li2024embodied}. VLABench offers an initial bridge between language and action evaluation, but its non-interactive VLM protocol scores generated skill sequences against reference plans without testing their execution~\cite{zhang2025vlabench}. Embodied First Exam evaluates coding agents that control simulated robots across 35 task suites~\cite{wang2026efe}.

\paragraph{World-model benchmarks.}
World-model benchmarks assess predictions at different levels, from generated video quality to their use in embodied tasks. VBench measures the quality of generated videos~\cite{huang2024vbench}, while WorldModelBench examines whether model outputs follow instructions and adhere to physical constraints~\cite{li2025worldmodelbench}. For embodied use, WorldSimBench combines perceptual assessment with action-level evaluation~\cite{qin2025worldsimbench}, and World-in-World evaluates predictions through closed-loop task performance~\cite{zhang2026worldinworld}. WorldEcho tests whether ACWMs follow off-expert actions through end-effector trajectory alignment~\cite{chen2026worldecho}. WorldArena 2.0 broadens world-model evaluation across modalities, functions, and platforms~\cite{li2026worldarena2}.

\paragraph{Robot policy benchmarks.}
LIBERO and RoboTwin provide collections of manipulation tasks with demonstrations, allowing robot policies to be compared on common task sets~\cite{liu2023libero,mu2025robotwin,chen2025robotwin2}. The Colosseum and LIBERO-Plus place greater emphasis on robustness, examining how policy performance changes when task conditions vary~\cite{pumacay2024colosseum,fei2026liberoplus}. RoboDojo supports evaluation in both simulation and on real robots through a common interface~\cite{robodojo2026}. 
Building on this foundation, RoboExam adapts 17 RoboDojo tasks and introduces seven additional tasks. It organizes evaluation across five conditions and places policy evaluation alongside separate tracks for VLM agents and ACWMs.

\paragraph{Integrated robotic agents.}
PyRUA-Lean lets VLMs invoke robot skills through code~\cite{si2026pyrualean}. World Action Planner uses ACWM forecasts to refine candidate plans, while CheckVLA uses them for execution verification~\cite{zhang2026worldactionplanner,checkvla2026}. Qian et al.\ show that agents rarely invoke and often misuse world-model tools~\cite{qian2026worldagent}. RoboExam complements these studies with shared tasks and conditions for comparing systems, and linked execution records and decision replay for examining how forecasts inform actions and physical outcomes.

\section{The RoboExam Benchmark}
\label{sec:benchmark}

RoboExam evaluates VLM agents, ACWMs, and robot policies on shared manipulation tasks and conditions, using protocols matched to their inputs and outputs.

\subsection{Task Design}
\label{sec:data}
\label{sec:conditions}
\begin{figure*}[t]
  \centering
  \includegraphics[width=\textwidth]{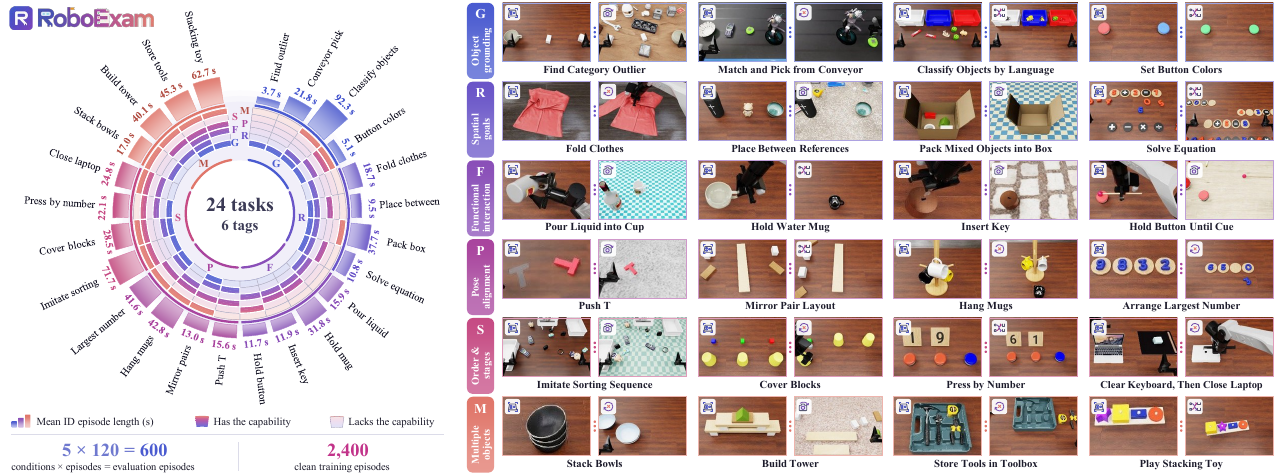}
  \caption{\textbf{Task coverage and scene design.} The circular chart shows mean ID duration and overlapping capability tags; the gallery groups all 24 tasks by their requirements. Full mapping and conditional tags: \suppref{app:task-design}.}
  \label{fig:tasks}
\end{figure*}

\textbf{24 tabletop tasks.}
RoboExam comprises 24 tabletop tasks in Isaac Sim with the dual-arm ARX X5. We adapt 17 RoboDojo tasks~\cite{robodojo2026}, spanning memory-guided selection, precision insertion, deformable-object manipulation, and multi-object assembly. Seven added tasks extend this coverage to relational goals, state-dependent action selection, sustained control, and external-event response---for example, placing an object between two references or maintaining contact until a randomly timed cue. \Cref{fig:tasks} shows all tasks; design rationales appear in the supplementary material (\suppref{app:task-design}).

\noindent\textbf{6 capability tags.}
Scene design and result grouping use six overlapping requirements: object grounding \textbf{(G)}, spatial goals \textbf{(R)}, functional interaction \textbf{(F)}, pose alignment \textbf{(P)}, order and stages \textbf{(S)}, and multiple objects \textbf{(M)}. \Cref{fig:tasks} visualizes their coverage; \cref{tab:capabilities} groups results accordingly. Task assignments and conditional applicability are specified in \suppref{tab:task-tags}.

\noindent\textbf{2,400 training demonstrations.}
Each task has 100 clean training demonstrations, totaling 2,400. Each episode pairs a task instruction with synchronized observations from three camera views and robot action trajectories, including joint-space actions and 20D absolute end-effector actions.

\begin{figure*}[t]
  \centering
  \includegraphics[width=\textwidth,trim=0 112bp 0 0,clip]{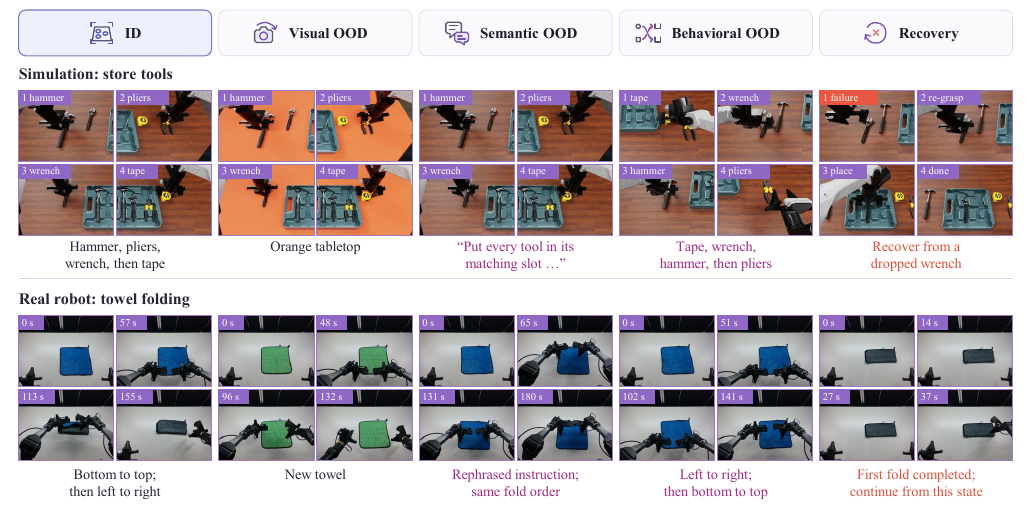}
  \caption{\textbf{Evaluation conditions.} Four-frame examples of simulated tool storage. Text specifies conditions or requested action orders; REC resumes after a replayed error prefix. Construction: \suppref{app:case-construction}. Real-robot conditions and continuation: \suppref{fig:sim-real-conditions}.}
  \label{fig:case-examples}
\end{figure*}

\noindent\textbf{600 evaluation cases.}
The simulation evaluation suite contains 600 cases: five per task under each of five conditions (\cref{fig:case-examples}):
\begin{itemize}[leftmargin=*,nosep]
\item \textbf{In-distribution (ID):} New initial states under training conditions, with source episodes disjoint from training.
\item \textbf{Visual out-of-distribution (V-OOD):} Changes to textures, lighting, backgrounds, distractors, or viewpoints.
\item \textbf{Semantic out-of-distribution (S-OOD):} Rephrased instructions preserving task requirements.
\item \textbf{Behavioral out-of-distribution (B-OOD):} Changes to task structure, temporal requirements, or physical interaction conditions.
\item \textbf{Failure recovery (REC):} Continuation from a recoverable error, retaining prior execution history and progress.
\end{itemize}
Construction procedures, action representations, and data reuse rules are given in \suppref{app:case-construction}. Task and case identifiers link track-specific inputs and results to their evaluation conditions (\suppref{app:logging}).

\subsection{Evaluation Protocols and Metrics}
\label{sec:tracks}
\begin{figure*}[t]
  \centering
  \includegraphics[width=\textwidth]{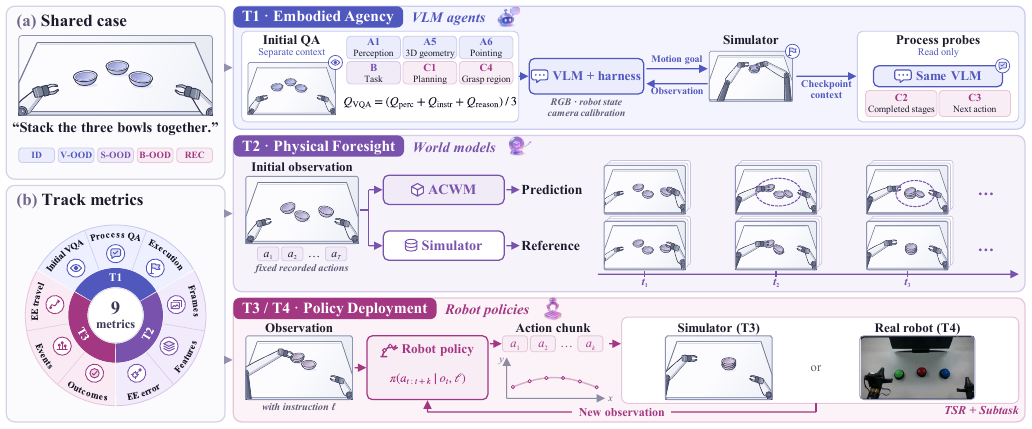}
  \caption{\textbf{RoboExam evaluation pipeline.} T1 pairs initial and process VQA with execution; probe contexts are separate and answers do not return to control. T2 compares fixed-action predictions with simulator references. T3/T4 share an observation--action--feedback loop in simulation or on real robots, reporting TSR and Subtask with additional track-specific diagnostics. Real-robot cases are designed separately.}
  \label{fig:overview}
\end{figure*}

\Cref{fig:overview} summarizes the tracks. T1, T3, and T4 evaluate task execution; T1 additionally assesses understanding through visual question answering (VQA). T2 predicts future video for specified actions.

\paragraph{Execution metrics.}
For $N$ scored episodes of a task under one condition, we report task success rate (TSR) and task-specific Subtask score:
\begin{align}
\mathrm{TSR}&=\frac{100}{N}\sum_{e=1}^{N}s_e, &s_e&\in\{0,1\}, \label{eq:tsr}\\
\mathrm{Subtask}&=\frac{100}{N}\sum_{e=1}^{N}u_e, &u_e&\in[0,1]. \label{eq:subgoal-attainment}
\end{align}
Here $s_e$ follows the track's task-success protocol: simulation checkers enforce terminal-state, order, and sustained-state constraints, while T4 uses on-site verified terminal labels and denotes the resulting success rate as SR. Progress $u_e$ follows each task's subtasks and scoring rules, normalized to $[0,1]$. T1, T3, and T4 report both metrics; scoring and aggregation are specified in \suppref{app:t1,app:t3,app:real,app:track-result-aggregation}.

\paragraph{T1: VLM agents.}
VLMs use a fixed robot-tool harness with observations, instructions, and execution feedback. Initial VQA assesses perception, instruction understanding, and planning/manipulation judgments; process VQA assesses completed stages and admissible next actions during execution. Probes use separate contexts and their answers do not enter the control loop. Question-specific scores lie in $[0,1]$ and aggregate into three dimensions:
\begin{equation}
Q_{\mathrm{VQA}}=\frac{Q_{\mathrm{perc}}+Q_{\mathrm{instr}}+Q_{\mathrm{reason}}}{3}.
\label{eq:vqa}
\end{equation}
Equal dimension weights prevent question-rich categories from dominating. Probe definitions and coverage are specified in \suppref{app:t1}.

\paragraph{T2: Action-conditioned world models.}
Given initial observations and a fixed action sequence, an ACWM predicts video for comparison with a simulator reference under the same actions. We assess three complementary properties:

\textbf{Video quality:} PSNR, SSIM, motion-weighted mean squared error (M-MSE), and motion smoothness measure reconstruction and temporal continuity. \textbf{Feature consistency:} JEPA similarity compares predicted/reference feature distributions, while subject consistency measures appearance consistency across frames. Definitions and aggregation are in \suppref{app:video-quality}.

\begin{figure*}[t]
  \centering
  \includegraphics[width=\textwidth]{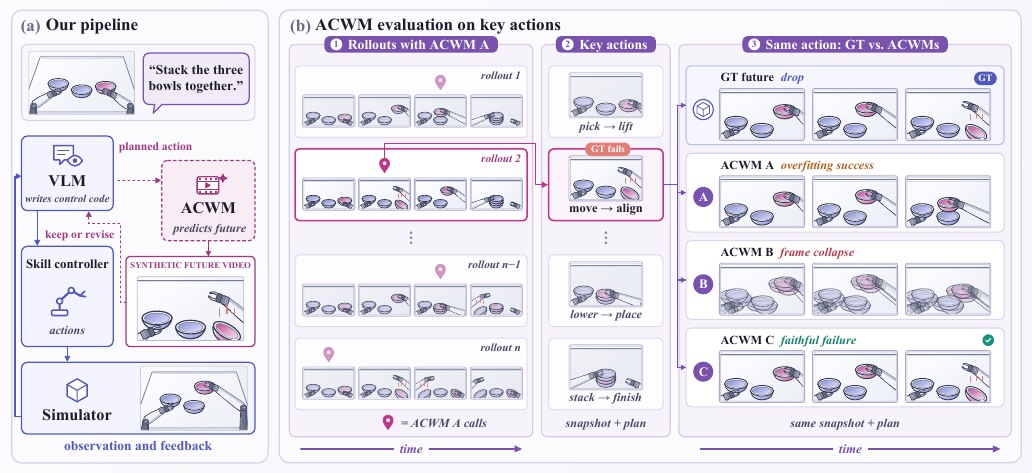}
  \caption{\textbf{Hybrid agent and forecast comparison.} (a) An optional ACWM previews candidate actions in the VLM--robot-control loop. (b) Recorded calls bind snapshots and plans to compare predicted futures with simulator GT under the same actions. The examples illustrate forecast differences; matched decision replay is reported in \cref{sec:q4}.}
  \label{fig:agent}
\end{figure*}

\textbf{Action following:} A frozen AnyPos reader~\cite{tan2025anypos} estimates end-effector (EE) poses in predicted and reference videos. For valid same-arm, same-time pairs $\mathcal V$, errors are
\begin{align}
E_{\mathrm{pos}}&=\frac{1000}{|\mathcal V|}\sum_{j\in\mathcal V}\left\|p_j^{\mathrm{pred}}-p_j^{\mathrm{ref}}\right\|_2,\label{eq:pose-position}\\
E_{\mathrm{rot}}&=\frac{180}{\pi|\mathcal V|}\sum_{j\in\mathcal V}\theta\!\left[\left(R_j^{\mathrm{ref}}\right)^\top R_j^{\mathrm{pred}}\right].\label{eq:pose-errors}
\end{align}
Positions $p$ are in meters and relative rotation angles $\theta$ in radians, yielding errors in millimeters and degrees. The reader is validated against simulator poses on held-out reference videos, and model ordering is unchanged on the tasks that pass (\suppref{app:reader-checks,tab:acwm-reader-sensitivity}). Its errors agree with reader-independent pixel metrics (\suppref{tab:reader-pixel-agreement}).

\paragraph{T3/T4: Robot policy deployment.}
T3 and T4 share an observation--action--feedback loop, with policies generating action chunks from updated observations and instructions. T3 executes in Isaac Sim and adds target-selection, grasp/drop, stage-progression, and trajectory diagnostics (\suppref{app:t3}). T4 reports SR, Subtask, and measured motion on independent real-robot cases for button sequences, towel folding, and puzzle insertion (\suppref{app:real}). \Cref{tab:capabilities} also reports one composite per track (\suppref{app:composite-scores}): the T1 Score weights Subtask and VQA by 0.7 and 0.3; the T3 Score is Subtask scaled by $0.50+0.25I+0.25K$, where $I$ and $K\in[0,1]$ are interaction and motion quality; and the T2 Pred.\ averages normalized video-quality, feature-consistency, and action-following scores.

\section{A Hybrid Agent for System Analysis}
\label{sec:system}


\paragraph{Role in RoboExam.} The hybrid agent illustrates how the three simulation tracks support analysis of an integrated system. Its VLM is assessed with selected T1 initial-state probes; its forecasting checkpoint is evaluated in T2; and execution on the same 600 cases uses shared success checkers and T3 process metrics. We report it separately from track rankings because its interface and budgets differ. The same analysis tools apply to other integrated systems.

\paragraph{Base system.} Our hybrid agent extends PyRUA-Lean~\cite{si2026pyrualean} with an optional ACWM forecasting tool (\cref{fig:agent}). The VLM generates robot-control code from instructions, observations, and interaction history. The inherited skill controller handles skill invocation, motion planning, and execution feedback.

\paragraph{Forecasting tool.} The harness compiles candidate API calls into action trajectories. Conditioned on these actions and current observations, the ACWM generates multiview future videos without changing the simulation state. The tool returns timestamped frames marked as synthetic, enabling the VLM to retain or revise the plan, zoom in on forecast frames, or request another forecast. Executed actions provide feedback for subsequent decisions; direct execution without forecasting remains available.

\paragraph{Analysis support.} Tool integration includes prompt and workflow adaptations for invoking and interpreting forecasts. The toolkit links candidate plans, delivered frames, VLM interpretations, executed actions, and outcomes, and saves restorable decision states for process analysis and forecast-source comparisons (\cref{fig:agent}(b)). Interfaces and adaptations are detailed in \suppref{app:reference-agent,app:logging}.

\section{Experiments and Results}
\label{sec:experiments}

\subsection{Experimental Setup}
\label{sec:setup}
\begin{table*}[t]
\centering\footnotesize
\setlength{\tabcolsep}{1.8pt}
\definecolor{trackfill}{HTML}{E8E7F3}
\definecolor{caprowfill}{HTML}{F5F4FA}
\makeatletter
\newcommand{\caprowshade}[1]{\rlap{\color{#1}\rule[-\dp\@arstrutbox]{\textwidth}{\dimexpr\ht\@arstrutbox+\dp\@arstrutbox\relax}}}
\newcommand{\caprowstripe}{\caprowshade{caprowfill}}
\makeatother
\newcommand{\captracklabel}[1]{\caprowshade{trackfill}\textbf{#1}}
\caption{\textbf{Capability profiles.} T1/T3: TSR (\%) and Score; T2: EE error (mm) and video prediction score (Pred.). Best values within each track and column are bold. Arrows in Overall indicate the preferred direction for all corresponding columns. Scores are track-specific (\suppref{app:composite-scores}). The hybrid agent is reported in \cref{sec:reference-experiments}. T4: SR and Subtask (\%) for 20 ordinary and three missing-color (Missing) or continuation (Cont.) cases per task; Overall averages all cases. Protocols and scoring catalogs appear in \suppref{app:real}.}
\label{tab:capabilities}
\begin{tabular*}{\textwidth}{@{\extracolsep{\fill}}l*{12}{r}>{\columncolor{trackfill!55}[\tabcolsep][2em]}r>{\columncolor{trackfill!55}[\tabcolsep][0pt]}r@{}}
\toprule
Model / system & \multicolumn{2}{c}{G} & \multicolumn{2}{c}{R} & \multicolumn{2}{c}{F} & \multicolumn{2}{c}{P} & \multicolumn{2}{c}{S} & \multicolumn{2}{c}{M} & \multicolumn{2}{>{\columncolor{trackfill}[\tabcolsep][0pt]}c}{\textbf{Overall}} \\
\cmidrule(lr){2-3} \cmidrule(lr){4-5} \cmidrule(lr){6-7} \cmidrule(lr){8-9} \cmidrule(lr){10-11} \cmidrule(lr){12-13} \cmidrule(lr){14-15}
\rowcolor{trackfill}[0pt][0pt]\captracklabel{T1: VLM agents} & \textbf{TSR} & \textbf{Score} & \textbf{TSR} & \textbf{Score} & \textbf{TSR} & \textbf{Score} & \textbf{TSR} & \textbf{Score} & \textbf{TSR} & \textbf{Score} & \textbf{TSR} & \textbf{Score} & \textbf{TSR $\uparrow$} & \textbf{Score $\uparrow$} \\
GPT-6.1 Sol & \textbf{34.7} & \textbf{47.5} & \textbf{21.5} & \textbf{42.9} & \textbf{18.4} & \textbf{43.3} & \textbf{13.1} & \textbf{35.5} & \textbf{16.3} & \textbf{40.8} & \textbf{21.9} & \textbf{45.6} & \textbf{26.3} & \textbf{45.6} \\
\caprowstripe DeepSeek-V4.1 Flash & 18.3 & 34.5 & 6.5 & 28.6 & 14.4 & 38.1 & 5.1 & 27.6 & 4.6 & 30.0 & 4.9 & 29.3 & 13.8 & 34.4 \\
MiniMax-M3.1 Flash & 15.7 & 29.8 & 5.8 & 25.3 & 8.8 & 31.8 & 2.2 & 23.7 & 0.6 & 24.2 & 4.0 & 25.4 & 10.3 & 29.5 \\
\caprowstripe GLM-5.3 Flash & 14.7 & 30.6 & 4.3 & 23.5 & 10.0 & 31.0 & 1.5 & 22.2 & 1.5 & 23.3 & 5.3 & 26.4 & 9.2 & 28.4 \\
GPT-6 Luna & 15.0 & 28.4 & 2.5 & 19.0 & 10.8 & 28.7 & 0.7 & 21.9 & 1.5 & 19.6 & 4.6 & 24.4 & 8.8 & 24.8 \\
\midrule
\rowcolor{trackfill}[0pt][0pt]\captracklabel{T2: ACWMs} & \textbf{EE} & \textbf{Pred.} & \textbf{EE} & \textbf{Pred.} & \textbf{EE} & \textbf{Pred.} & \textbf{EE} & \textbf{Pred.} & \textbf{EE} & \textbf{Pred.} & \textbf{EE} & \textbf{Pred.} & \textbf{EE $\downarrow$} & \textbf{Pred. $\uparrow$} \\
Motus & 108.6 & 38.9 & 100.2 & 40.2 & 95.6 & 37.2 & 111.3 & 35.8 & 86.7 & 39.1 & 111.6 & 38.2 & 97.3 & 39.5 \\
\caprowstripe Ctrl-World & 15.3 & 50.9 & 14.7 & 54.2 & 15.0 & 50.1 & 15.6 & 50.5 & 16.7 & 50.6 & 16.1 & 50.5 & 15.7 & 51.7 \\
LingBot-VA & 12.1 & 58.1 & 12.3 & \textbf{60.3} & 12.8 & 57.1 & 14.5 & 56.5 & 15.0 & 56.0 & 13.6 & 57.3 & 13.5 & 57.5 \\
\caprowstripe Pelican-Sim & \textbf{7.2} & \textbf{58.9} & \textbf{8.8} & 59.7 & \textbf{6.8} & \textbf{59.2} & \textbf{7.1} & \textbf{60.3} & \textbf{8.8} & \textbf{57.1} & \textbf{7.8} & \textbf{59.9} & \textbf{8.2} & \textbf{58.3} \\
IRASim & 18.7 & 45.9 & 19.4 & 46.2 & 21.2 & 42.6 & 23.2 & 42.9 & 23.5 & 43.6 & 21.4 & 43.9 & 21.4 & 44.4 \\
\midrule
\rowcolor{trackfill}[0pt][0pt]\captracklabel{T3: Policies} & \textbf{TSR} & \textbf{Score} & \textbf{TSR} & \textbf{Score} & \textbf{TSR} & \textbf{Score} & \textbf{TSR} & \textbf{Score} & \textbf{TSR} & \textbf{Score} & \textbf{TSR} & \textbf{Score} & \textbf{TSR $\uparrow$} & \textbf{Score $\uparrow$} \\
G0.5 & 17.3 & 17.8 & 22.8 & 23.1 & 15.2 & 16.4 & 4.0 & 7.1 & 12.9 & \textbf{14.0} & 17.0 & 19.8 & 20.7 & 20.6 \\
\caprowstripe HyVLA & 11.7 & 10.9 & 6.5 & 8.6 & 9.6 & 10.1 & 0.7 & 4.1 & 4.6 & 5.8 & 5.4 & 8.9 & 9.0 & 9.9 \\
X-VLA & 6.3 & 6.6 & 6.5 & 8.3 & 5.6 & 7.1 & 0.7 & 4.3 & 4.0 & 5.7 & 4.9 & 7.9 & 6.3 & 7.7 \\
\caprowstripe $\pi_{0.5}$ & 8.7 & 9.2 & 8.6 & 10.6 & 7.6 & 9.3 & 1.1 & 4.3 & 4.6 & 7.0 & 6.7 & 9.6 & 9.3 & 10.6 \\
OpenDM & 14.7 & 12.6 & 10.2 & 13.3 & 8.4 & 7.6 & 3.3 & 5.5 & 2.2 & 5.7 & 8.6 & 11.6 & 11.3 & 12.0 \\
\caprowstripe OpenWAM & \textbf{20.0} & \textbf{18.8} & \textbf{28.3} & \textbf{27.2} & \textbf{20.4} & \textbf{18.7} & \textbf{12.0} & \textbf{13.3} & \textbf{13.5} & 13.8 & \textbf{25.5} & \textbf{26.4} & \textbf{24.8} & \textbf{23.2} \\
Fast-WAM & 12.3 & 11.8 & 8.0 & 10.8 & 8.8 & 9.8 & 0.4 & 4.9 & 4.3 & 5.8 & 7.8 & 12.1 & 10.7 & 11.8 \\
\midrule
\end{tabular*}
\begin{tabular*}{\textwidth}{@{\extracolsep{\fill}}l*{12}{r}>{\columncolor{trackfill!55}[\tabcolsep][2em]}r>{\columncolor{trackfill!55}[\tabcolsep][0pt]}r@{}}
\caprowshade{trackfill} & \multicolumn{4}{c}{\cellcolor{trackfill}\textbf{Buttons}} & \multicolumn{4}{c}{\cellcolor{trackfill}\textbf{Towel}} & \multicolumn{4}{c}{\cellcolor{trackfill}\textbf{Puzzle}} & \multicolumn{2}{>{\columncolor{trackfill}[\tabcolsep][0pt]}c}{\textbf{Overall}} \\
\caprowshade{trackfill} & \multicolumn{2}{c}{\cellcolor{trackfill}\textbf{Ordinary}} & \multicolumn{2}{c}{\cellcolor{trackfill}\textbf{Missing}} & \multicolumn{2}{c}{\cellcolor{trackfill}\textbf{Ordinary}} & \multicolumn{2}{c}{\cellcolor{trackfill}\textbf{Cont.}} & \multicolumn{2}{c}{\cellcolor{trackfill}\textbf{Ordinary}} & \multicolumn{2}{c}{\cellcolor{trackfill}\textbf{Cont.}} & \multicolumn{2}{>{\columncolor{trackfill}[\tabcolsep][0pt]}c}{\textbf{All 69 cases}} \\
\rowcolor{trackfill}[0pt][0pt]\captracklabel{T4: Real robots} & \textbf{SR} & \textbf{Subtask} & \textbf{SR} & \textbf{Subtask} & \textbf{SR} & \textbf{Subtask} & \textbf{SR} & \textbf{Subtask} & \textbf{SR} & \textbf{Subtask} & \textbf{SR} & \textbf{Subtask} & \textbf{SR $\uparrow$} & \textbf{Subtask $\uparrow$} \\
X-VLA & 0.0 & 10.00 & \textbf{33.3} & \textbf{33.33} & 0.0 & 17.50 & 0.0 & 0.00 & 0.0 & 0.00 & 0.0 & 25.00 & 1.4 & 10.51 \\
\caprowstripe HyVLA & 0.0 & 0.00 & 0.0 & 0.00 & 0.0 & 0.00 & 0.0 & 0.00 & 0.0 & 0.00 & 0.0 & 16.67 & 0.0 & 0.72 \\
Fast-WAM & 0.0 & 5.00 & 0.0 & 0.00 & 0.0 & 20.00 & 0.0 & 0.00 & 0.0 & 11.25 & 0.0 & 16.67 & 0.0 & 11.23 \\
\caprowstripe OpenWAM & 0.0 & 0.00 & 0.0 & 0.00 & 5.0 & 31.67 & 0.0 & 22.22 & 0.0 & 23.75 & 0.0 & 33.33 & 1.4 & 18.48 \\
$\pi_{0.5}$ & \textbf{10.0} & \textbf{30.00} & 0.0 & 8.33 & \textbf{35.0} & \textbf{65.83} & \textbf{33.3} & \textbf{77.78} & \textbf{25.0} & \textbf{66.25} & \textbf{100.0} & \textbf{100.00} & \textbf{26.1} & \textbf{55.07} \\
\bottomrule
\end{tabular*}
\end{table*}

\paragraph{Evaluated systems.}
Each model in T1--T3 is evaluated on the same 600 simulation cases, 120 per condition, instantiated from the same source episodes and initialization files (\suppref{app:construction-records}).
T1 evaluates GPT-6.1 Sol, DeepSeek-V4.1 Flash, MiniMax-M3.1 Flash, GLM-5.3 Flash, and GPT-6 Luna with frozen weights through a shared robot-control harness adapted from Galbot's Astra evaluation~\cite{galbot2026astra}. Tools and budgets are fixed across models (\suppref{app:t1-implementation}). T2 evaluates Motus~\cite{bi2025motus}, Ctrl-World~\cite{guo2026ctrlworld}, LingBot-VA~\cite{li2026lingbotva}, Pelican-Sim~\cite{zou2026pelicansim}, and IRASim~\cite{zhu2025irasim}. Forecasts use fixed recorded actions (\suppref{app:t2-implementation,app:acwm-results}). T3 evaluates the fine-tuned G0.5~\cite{liu2026g05}, HyVLA~\cite{zhang2026hyvla}, X-VLA~\cite{zheng2026xvla}, $\pi_{0.5}$~\cite{physical2025pi05}, OpenDM~\cite{dexmal2026opendm}, OpenWAM~\cite{wang2026openwam}, and Fast-WAM~\cite{yuan2026fastwam} policies in Isaac Sim (\suppref{app:t3-implementation}).

T1 receives RGB, measured robot state, and camera calibration; its geometric tools do not expose simulator depth or object ground-truth poses (\suppref{app:t1-implementation}).

T4 deploys five policies on dual Piper arms for button sequences, towel folding, and puzzle insertion. Inputs, checkpoints, interfaces, and case definitions appear in \suppref{app:real}.

\paragraph{Hybrid agent.}
We compare the hybrid agent without and with the ACWM tool on the same 600 cases, with matched initializations, success criteria, and execution budgets. Both configurations use DeepSeek-V4.1 Flash; the forecasting configuration uses LingBot-VA fine-tuned for 50,000 steps on the 2,400 clean RoboExam demonstrations. Each episode allows 100 Python attempts, 90 minutes of wall time, and the native control-step limit; the forecasting configuration additionally allows up to 16 forecasts. Further settings are in \suppref{app:reference-agent,app:hybrid-configuration}.

\paragraph{Comparisons and uncertainty.}
Cross-track comparisons use shared task and condition definitions, averaging five T1 agents, seven T3 policies, and five T2 models equally within each track (\suppref{app:cross-track}). We bootstrap whole tasks with these model rosters fixed to obtain 95\% intervals.

\subsection{Complementary Task Strengths}
\label{sec:q1}
\label{sec:task-strengths}
\begin{figure}[t]
\centering
\includegraphics[width=\linewidth]{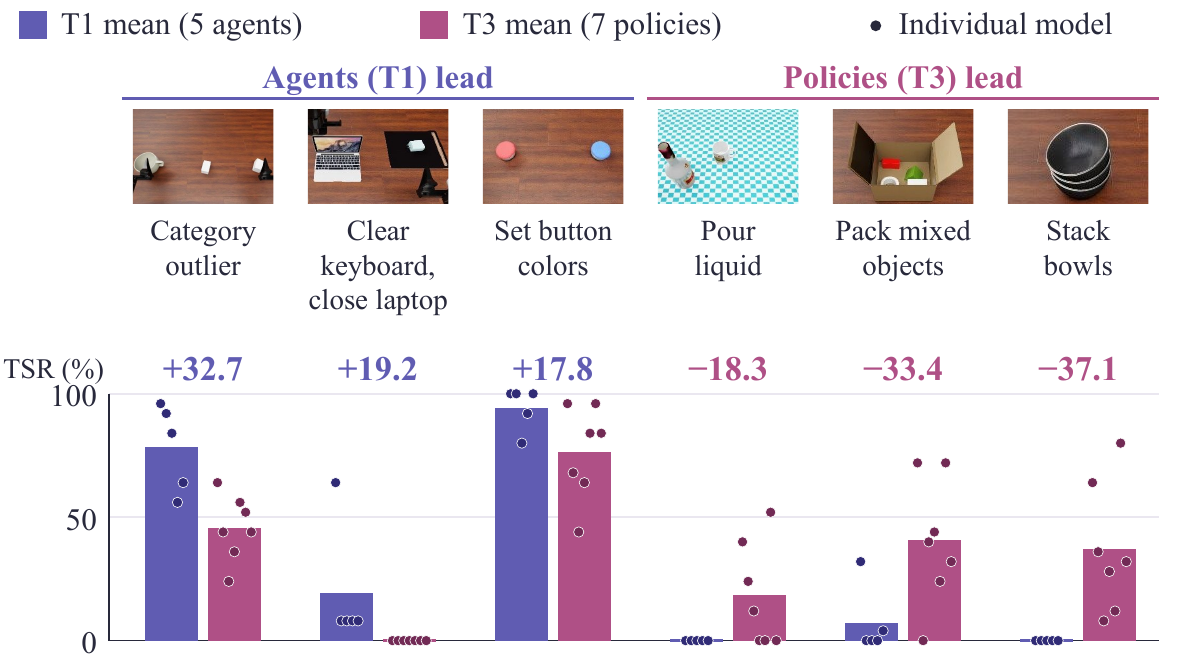}
\caption{\textbf{Task advantages reverse across systems.} Three largest gaps in each direction. Bars show track means; dots show individual models; labels give T1$-$T3 in pp. All 24 tasks and model sensitivity: \suppref{app:cross-track}.}
\label{fig:cross-track}
\end{figure}

\Cref{fig:cross-track} compares mean agent and policy TSR on individual tasks; \cref{tab:capabilities} reports tag-level results.

\paragraph{Advantages reverse across tasks.}
Under the T1 harness and budgets, VLM agents lead on tasks requiring relational target selection, prerequisite manipulation, or state-dependent actions, whereas policies lead on stacking, packing, and pouring (\cref{fig:cross-track}). Yet their overall mean TSRs are close---13.7\% for T1 and 13.2\% for T3---so aggregate scores obscure these task-level differences. Comparing tasks with and without each tag, the T1$-$T3 gap is 12.3 percentage points (pp) larger on object-grounding tasks (95\% CI $[2.0,23.4]$) and 11.7\,pp smaller on spatial-goal tasks ($[-22.9,-1.8]$); the other four intervals span zero (\suppref{app:shared-diagnostics}). All six task-advantage directions highlighted in \cref{fig:cross-track} survive omission of any one baseline (\suppref{app:cross-track}).

\paragraph{The same VLM in different system configurations.}
DeepSeek-V4.1 Flash attains 13.8\% TSR through the T1 harness and 30.3\% in the hybrid configuration without forecasting (\suppref{tab:metrics}). These configurations differ in tools, prompts, and interaction budgets, illustrating why VLM performance must be interpreted together with its control interface. Policy advantages on stacking, pouring, hanging, and folding also persist in this comparison: neither hybrid configuration succeeds on these tasks.

\subsection{Visual Variation across Execution and Prediction}
\label{sec:q2}
\label{sec:condition-responses}
\begin{figure}[t]
\centering
\includegraphics[width=\linewidth]{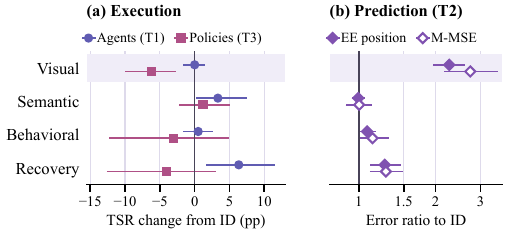}
\caption{\textbf{Responses to shared conditions.} (a) TSR changes from ID. (b) Prediction error ratios to ID, geometrically averaged across models and tasks; log scale. Lines: 95\% task-bootstrap intervals with fixed models. Shading: visual variation (\suppref{app:cross-track}).}
\label{fig:condition-responses}
\end{figure}

\paragraph{Visual variation has the clearest effect.}
Under V-OOD, TSR drops by 6.19 pp for T3 policies and by 11.67/10.83 pp for the hybrid agent without/with forecasting. T2 EE-position error and M-MSE rise to 2.26 and 2.73 times ID, respectively, making visual variation the largest shift for the evaluated policies, ACWMs, and hybrid agent. T1 agents show no mean visual change; restricting the comparison to their nine tasks with nonzero ID success gives a change of $-0.44$ pp. The T3$-$T1 difference in visual response is $-6.19$ pp (95\% CI $[-10.17,-2.71]$; \cref{fig:condition-responses} and \suppref{app:cross-track}).

REC raises T2 error to 1.26 times ID for EE position and 1.28 for M-MSE, whereas S-OOD and B-OOD EE errors remain near ID (\suppref{app:cross-track}). Here REC predicts recorded continuations from recovery states: even with actions supplied, these states increase prediction error. Policy-process diagnostics appear in \suppref{app:t3-diagnostics}.

\subsection{From Forecast Information to Physical Correction}
\label{sec:q4}
\label{sec:q5}
\label{sec:reference-experiments}
\paragraph{Answering versus acting.}
The five T1 agents score 57.1--71.4\% on VQA but attain 8.8--26.3\% TSR (\suppref{tab:metrics}). Within task, condition, and model, initial-probe scores show little association with execution progress ($r=0.04$; 95\% CI: $[-0.05,0.17]$; \suppref{app:shared-diagnostics}).

\paragraph{Full-task performance.}
Without forecasting, the hybrid agent attains 30.33\% TSR and 34.28\% Subtask on the 600 cases. With forecasting, these reach 31.67\% and 36.04\%, respectively (\suppref{tab:metrics}). The paired TSR difference is $+1.33$ pp (task-cluster 95\% CI: $[-2.17,5.00]$; exact McNemar $p=.488$), with no statistically significant gain (\suppref{app:paired-terminal}).

\begin{table}[t]
\centering
\small
\setlength{\tabcolsep}{4pt}
\caption{\textbf{Decision replay with a Blank control.} Local-goal attainment: count (\%). $A_0$ denotes the original candidate plan. Results are grouped by whether $A_0$ attains the local goal. Replay protocols and scoring are detailed in \suppref{app:decision-replay-design}.}
\label{tab:decision-replay}
\begin{tabular}{@{}lrrr@{}}
\toprule
Forecast & All & $A_0$ succeeds & $A_0$ fails \\
 & ($n=200$) & ($n=137$) & ($n=63$) \\
\midrule
Blank & 130 (65.0) & 125 (91.2) & 5 (7.9) \\
LingBot-VA & 130 (65.0) & 127 (92.7) & 3 (4.8) \\
Motus & 132 (66.0) & 128 (93.4) & 4 (6.3) \\
Ctrl-World & 133 (66.5) & 127 (92.7) & 6 (9.5) \\
Pelican-Sim & 135 (67.5) & 128 (93.4) & 7 (11.1) \\
GT & 136 (68.0) & 128 (93.4) & 8 (12.7) \\
\bottomrule
\end{tabular}
\end{table}

\paragraph{Ground-truth futures add few local successes.}
At 200 recorded points from 154 episodes and 21 tasks, we restore the state and fix the observation history, candidate plan, and local physical goal. Blank withholds future frames; four ACWM conditions supply predictions; GT supplies simulator ground-truth video of the candidate plan. Local-goal attainment is 130/200 with Blank, 130--135/200 with ACWMs, and 136/200 with GT (\cref{tab:decision-replay}; protocol in \suppref{app:decision-replay-design}). At the 63 points where the original plan fails, these counts are 5, 3--7, and 8, respectively.

\paragraph{Repairs exist but are rarely found.}
At the 52 failed-plan points with no success under any of the six conditions, a bounded search of up to ten candidate programs per point finds executable repairs at 21 points. Candidates use privileged geometry and execute through the agent's action interface under the same physical execution limits, satisfying the original local goals. On these 21 points, three fresh agent runs per condition yield 0/63 successes with Blank and 1/63 with GT (\suppref{app:repairability}). Even where executable repairs exist, accurate outcome information alone does not ensure effective physical correction in the evaluated agent.

\paragraph{Additional information and another VLM.}
Explicit outcome feedback shows no consistent benefit: in a separate paired comparison, GT alone attains the local goal at 6/63 originally failed points, versus 4/63 with an added binary outcome card (\suppref{app:outcome-feedback}). With GPT-6.1 Sol, Blank and GT attain 2/58 and 7/58 among complete pairs (exact McNemar $p=.125$). Supplying simulator geometry on demand does not help either.

\subsection{Locating Interpretation and Correction Failures}
\label{sec:forecast-analysis}
\begin{figure}[t]
\centering
\includegraphics[width=\linewidth]{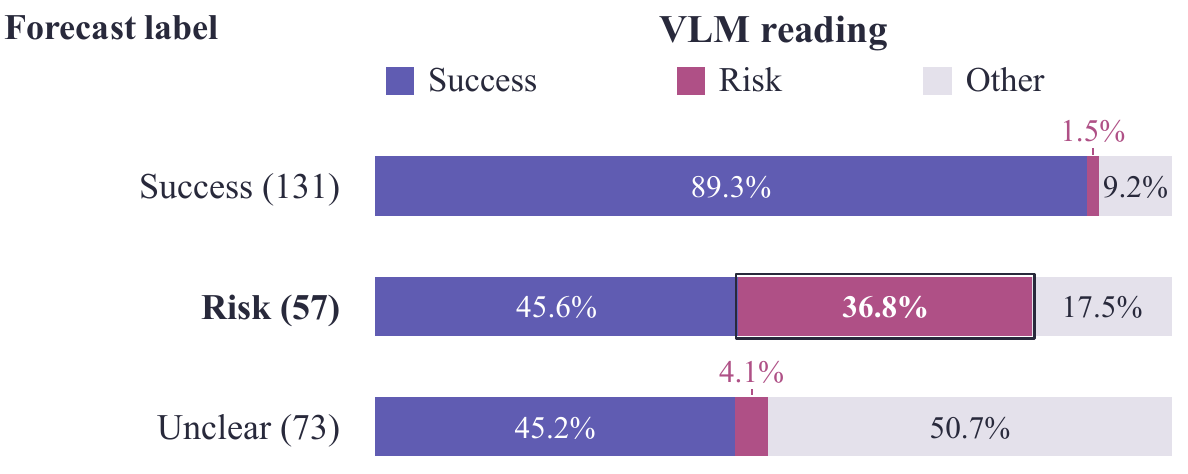}
\caption{\textbf{Forecast content versus interpretation.} Within-row percentages for 261 reviewed calls, grouped by forecast label. Outline: risk read as risk. Other groups the remaining response types. Counts give denominators; definitions and human review: \suppref{app:call-evidence}.}
\label{fig:acwm-call-diagnostics}
\end{figure}

We review 261 forecasting calls from 104 episodes, labeled by an AI assistant. Two human reviewers independently labeled the forecast visuals in a stratified sample of 85 calls ($\kappa=.39$; \suppref{app:call-evidence}).

\paragraph{Forecast interpretation.}
Among 57 forecasts labeled as showing risk, the VLM reads 21 as risk (36.8\%) and 26 as success (45.6\%; \cref{fig:acwm-call-diagnostics}). The agent thus misses most of the risks these forecasts show.

\paragraph{Physical effects of revised actions.}
Among 139 selected failed revised branches from 59 replay points across five ACWM sources, 70 retain the initial placement or release and revise only later actions, while 12 retain an empty grasp and change only the lift (\suppref{tab:replay-revision-observations}). In one bowl-grasp replay, approach, closure, and the revised lift are issued in a single reply. Closure reports an empty grasp, yet the lift proceeds, and the bowl is never held or lifted. The revision changes the lifting motion without establishing the grasp required for the local goal (\suppref{app:replay-execution-diagnostics}).

\paragraph{Linked cases.}
\suppref{fig:acwm-call-cases} follows four prediction--decision--execution chains. Linked records distinguish prediction error, interpretation error, and ineffective correction.

\subsection{Real-Robot Deployment}
\label{sec:real-results}
Across each task's 23-case suite, $\pi_{0.5}$ succeeds in 2 button-sequence, 8 towel-folding, and 8 puzzle-insertion cases; X-VLA succeeds in one button case and OpenWAM in one towel case. \Cref{tab:capabilities} reports SR and Subtask; ordinary, missing-color, and continuation results are broken down in \suppref{app:real}, with examples in \suppref{fig:real-examples}.

\section{Conclusion and Limitations}
\label{sec:conclusion}

RoboExam evaluates robotic models and systems through shared manipulation tasks, conditions, and analysis tools. VLM agents and robot policies have similar aggregate success rates but complementary task strengths, while visual variation produces the largest shift for the evaluated policies, ACWMs, and hybrid agent. Within the hybrid agent, accurate outcome information alone does not ensure effective correction, even where executable repairs exist. Linked records show where forecast interpretation and action revision fail to produce the required contact and object motion.

\paragraph{Limitations.} Evaluation centers on simulated tabletop manipulation with limited real-robot coverage, and T1 evaluates VLMs within one fixed control harness. EE-based action-following metrics capture only part of object interaction and physical consistency. Process analysis centers on one hybrid agent, with the additional replays drawn from 63 originally failed decision points.

\FloatBarrier
\ifroboexamreferences
{
    \small
    \bibliographystyle{ieeenat_fullname}
    \bibliography{main}
}
\fi

\ifroboexamappendix
\backrefsetup{disable}
\appendix
\onecolumn
\begin{center}
\Large\textbf{\thetitle}\\[0.5em]
Supplementary Material
\end{center}
\raggedbottom
\setcounter{dbltopnumber}{8}
\renewcommand{\floatpagefraction}{0.70}
\renewcommand{\dblfloatpagefraction}{0.70}
\renewcommand{\dbltopfraction}{0.94}
\renewcommand{\textfraction}{0.04}

\begingroup
\small
\setlength{\parskip}{0pt}
\definecolor{appendixrow}{RGB}{239,245,250}
\newcommand{\appcontentssection}[2]{%
  \par\smallskip\noindent\colorbox{appendixrow}{%
    \parbox{\dimexpr\linewidth-2\fboxsep\relax}{%
      \strut\bfseries\makebox[1.5em][l]{\hyperref[#1]{\ref*{#1}}}\hyperref[#1]{#2}%
      \hfill\pageref*{#1}\strut}}\par}
\newcommand{\appcontentsitem}[2]{%
  \noindent\hspace*{1em}$\scriptstyle\blacksquare$\hspace{.6em}%
  \makebox[2.3em][l]{\hyperref[#1]{\ref*{#1}}}\hyperref[#1]{#2}%
  \hfill\pageref*{#1}\par}
\newcommand{\appcontentssubitem}[2]{%
  \noindent\hspace*{3.2em}$\bullet$\hspace{.6em}%
  \makebox[3.2em][l]{\hyperref[#1]{\ref*{#1}}}\hyperref[#1]{#2}%
  \hfill\pageref*{#1}\par}
\noindent{\large\bfseries Appendix Contents}\par\vspace{0.2em}
\appcontentssection{app:tasks}{Benchmark Construction}
\appcontentsitem{app:task-design}{Task Design}
\appcontentsitem{app:case-construction}{Dataset Construction}
\appcontentsitem{app:construction-records}{Case Records}
\appcontentssection{app:metrics}{Evaluation Protocols}
\appcontentsitem{app:protocol}{Execution Scoring}
\appcontentsitem{app:t1}{T1: VLM Evaluation}
\appcontentssubitem{app:t1-vqa-protocol}{VQA Protocol}
\appcontentssubitem{app:t1-question-scoring}{VQA Scoring}
\appcontentsitem{app:t2}{T2: ACWM Evaluation}
\appcontentssubitem{app:t2-metrics}{Video Quality and Feature Consistency}
\appcontentssubitem{app:reader-checks}{Action Following}
\appcontentsitem{app:t3}{T3: Policy Evaluation}
\appcontentssubitem{app:t3-outcomes}{Execution Protocol}
\appcontentssubitem{app:t3-process-metrics}{Process Metrics}
\appcontentsitem{app:aggregation}{Capability Profiles and Effective Denominators}
\appcontentsitem{app:composite-scores}{Track-Specific Composite Scores}
\appcontentssection{app:implementation}{Experimental Setup}
\appcontentsitem{app:t1-implementation}{T1: VLM Agents}
\appcontentsitem{app:t2-implementation}{T2: World Models}
\appcontentsitem{app:t3-implementation}{T3: Simulation Policies}
\appcontentsitem{app:reference-agent}{Hybrid Agent}
\appcontentssubitem{app:reference-coverage}{Hybrid-Agent Evaluation Settings}
\appcontentssubitem{app:forecast-workflow}{Forecasting Interface and Decision Workflow}
\appcontentssection{app:additional-results}{Additional Results and Analysis}
\appcontentsitem{app:team-results}{T1: VLM-Agent Results}
\appcontentsitem{app:acwm-results}{T2: World-Model Results}
\appcontentsitem{app:execution-results}{Execution and Capability Profiles}
\appcontentsitem{app:cross-track}{Cross-Track Comparisons}
\appcontentsitem{app:t3-diagnostics}{T3: Policy Process Diagnostics}
\appcontentsitem{app:shared-diagnostics}{Task-Tag and Probe Associations}
\appcontentssection{app:acwm-analysis}{Hybrid-Agent Analysis}
\appcontentsitem{app:paired-terminal}{Forecast Effects: Episode-Level Outcomes}
\appcontentsitem{app:decision-replay-design}{Forecast Effects: Matched Decision Replay}
\appcontentsitem{app:outcome-feedback}{Forecast Effects: Outcome Feedback}
\appcontentsitem{app:replay-execution-diagnostics}{Executed Revisions and Physical Readouts}
\appcontentsitem{app:call-evidence}{Call Review: Evidence and Aggregate Findings}
\appcontentsitem{app:call-cases}{Case Evidence Chains}
\appcontentsitem{app:reference-vqa}{Hybrid-Agent Initial-State Diagnostics}
\appcontentsitem{app:reference-diagnostics}{Hybrid-Agent Execution Diagnostics}
\appcontentssection{app:real}{Real-Robot Evaluation}
\appcontentsitem{app:real-platform}{Evaluation Setup}
\appcontentsitem{app:real-scoring}{Scoring and Results}
\appcontentsitem{app:real-motion-records}{Motion Diagnostics}
\appcontentsitem{app:real-hybrid}{PyRUA-Lean Hybrid Agent on Real Robots}
\endgroup

\twocolumn

\section{Benchmark Construction}
\label{app:tasks}
\subsection{Task Design}
\label{app:task-design}
The inherited tasks provide object selection, spatial placement, part-based interaction, pose alignment, temporal dependencies, and multi-object completion using rigid, articulated, fluid, and deformable objects. The seven added tasks extend these six requirements with relational goals, state-conditioned choices, sustained control, and responses to external events. \Cref{tab:task-tags} records the provenance, tags, and distinguishing requirements of all 24 tasks.

\begin{table*}[!tp]
\centering
\small
\setlength{\tabcolsep}{4pt}
\caption{\textbf{Task provenance and design requirements.} The first 17 tasks are inherited from RoboDojo; the last seven are newly designed. Checkmarks denote overlapping task design requirements.}
\label{tab:task-tags}
\begin{tabular}{@{}p{0.29\textwidth}ccccccp{0.40\textwidth}@{}}
\toprule
Task & G & R & F & P & S & M & Distinguishing requirement \\
\midrule
\multicolumn{8}{@{}l}{\emph{Inherited from RoboDojo (17 tasks)}} \\
Imitate Sorting Sequence & $\checkmark$ & -- & -- & -- & $\checkmark$ & $\checkmark$ & Reproduce a demonstrated object order \\
Classify Objects by Language & $\checkmark$ & $\checkmark$ & -- & -- & -- & $\checkmark$ & Bind object categories to bins \\
Pour Liquid Into Cup & -- & $\checkmark$ & $\checkmark$ & -- & $\checkmark$ & -- & Align, pour, and return the container upright \\
Arrange Largest Number & $\checkmark$ & $\checkmark$ & -- & $\checkmark$ & -- & $\checkmark$ & Place digits to form the largest number \\
Solve Equation & $\checkmark$ & $\checkmark$ & -- & $\checkmark$ & -- & $\checkmark$ & Select and place the missing answer \\
Pack Mixed Objects Into Box v1 & -- & $\checkmark$ & -- & -- & $\checkmark$ & $\checkmark$ & Pack role-bound objects in a specified order \\
Hang Mugs & -- & -- & $\checkmark$ & $\checkmark$ & -- & $\checkmark$ & Align handles and hang all mugs \\
Cover Blocks & $\checkmark$ & $\checkmark$ & -- & -- & $\checkmark$ & $\checkmark$ & Cover and uncover objects in the required order \\
Press By Number & $\checkmark$ & -- & $\checkmark$ & -- & $\checkmark$ & -- & Count presses and confirm each stage \\
Play Stacking Toy & $\checkmark$ & -- & $\checkmark$ & $\checkmark$ & $\checkmark$ & $\checkmark$ & Match and insert shapes in the required order \\
Store Tools In Toolbox & $\checkmark$ & $\checkmark$ & $\checkmark$ & $\checkmark$ & -- & $\checkmark$ & Fit all tools into their matching slots \\
Fold Clothes & -- & $\checkmark$ & -- & -- & $\checkmark$ & -- & Execute dependent folds on a deformable object \\
Stack Bowls & -- & $\checkmark$ & -- & -- & -- & $\checkmark$ & Complete a stable multi-bowl stack \\
Match And Pick From Conveyor & $\checkmark$ & -- & -- & -- & $\checkmark$ & -- & Identify and intercept a matching moving object \\
Push T & -- & $\checkmark$ & -- & $\checkmark$ & -- & -- & Align a pushed object with its target pose \\
Insert Key & -- & -- & $\checkmark$ & $\checkmark$ & $\checkmark$ & -- & Grasp, align, insert, and turn a key \\
Build Tower & -- & $\checkmark$ & -- & $\checkmark$ & $\checkmark$ & $\checkmark$ & Place multiple parts with support dependencies \\
\midrule
\multicolumn{8}{@{}l}{\emph{Newly designed (7 tasks)}} \\
Find Category Outlier & $\checkmark$ & -- & -- & -- & -- & -- & Infer the target from a relation among objects \\
Set Button Colors & $\checkmark$ & -- & $\checkmark$ & -- & -- & $\checkmark$ & Reach target colors from visible current states \\
Place Between References & -- & $\checkmark$ & -- & -- & -- & -- & Place an object at a reference-defined midpoint \\
Mirror Pair Layout & $\checkmark$ & $\checkmark$ & -- & $\checkmark$ & -- & $\checkmark$ & Reflect object positions and orientation across an axis \\
Clear Keyboard Then Close Laptop & -- & -- & $\checkmark$ & -- & $\checkmark$ & $\checkmark$ & Clear and stabilize an obstacle before closing \\
Hold Water Mug & -- & -- & $\checkmark$ & $\checkmark$ & $\checkmark$ & -- & Maintain a lifted pose while retaining free fluid \\
Hold Button Until Cue & -- & -- & $\checkmark$ & $\checkmark$ & $\checkmark$ & -- & Maintain contact, then release after a visual cue \\
\midrule
Task count & 12 & 13 & 10 & 11 & 13 & 14 & Overlapping groups; 24 unique tasks \\
\bottomrule
\end{tabular}
\end{table*}

\paragraph{Target selection and spatial grounding.}
Find Category Outlier and Place Between References require deriving a target from scene relationships: the former identifies a single object relative to the other objects, while the latter infers an unmarked destination from two reference positions.

\paragraph{Goal transformation, state setting, and prerequisites.}
Mirror Pair Layout transforms positions and orientations; Set Button Colors selects actions from the observed and requested states; and Clear Keyboard Then Close Laptop requires completing a prerequisite before beginning a different type of manipulation.

\paragraph{Sustained control and event response.}
Hold Water Mug maintains height and orientation while retaining liquid over a continuous interval. Hold Button Until Cue maintains mallet contact, then releases within a fixed window after a randomly timed visual cue. Together, they test sustained constraints and responses to external events.

\paragraph{Assignment criteria and overlaps.}
G (Object grounding) identifies objects and relevant attributes; R (Spatial goals) binds objects to spatial targets; F (Functional interaction) selects functional parts and interaction locations; P (Pose alignment) requires precise position or orientation alignment; S (Order \& stages) requires history, temporal dependencies, or stage control; and M (Multiple objects) requires completion over multiple objects. S covers history dependence, stage constraints, and sustained control; it excludes plain pick--move--place sequences and free-order placement of several objects.

The design assigns G/R/F/P/S/M to 12/13/10/11/13/14 tasks, respectively, with overlaps shown in \cref{tab:task-tags}. The scene gallery in \cref{fig:tasks} presents all 24 tasks; the table specifies their task-level groups.

\subsection{Dataset Construction}
\label{app:case-construction}
\Cref{tab:case-axes} summarizes condition construction and controlled factors. \Cref{fig:case-examples} illustrates the simulation conditions; real-robot conditions are shown in \cref{fig:sim-real-conditions}.
\begin{table*}[!tp]
\centering
\footnotesize
\setlength{\tabcolsep}{5pt}
\renewcommand{\arraystretch}{1.05}
\caption{\textbf{Construction of the five simulation evaluation conditions.} The table specifies the intended change, controlled factors, and task-level acceptance requirements. Each released family contains 120 indexed cases. Task-specific construction and source reuse are described in \suppref{app:case-construction}.}
\label{tab:case-axes}
\begin{tabular}{@{}p{0.15\textwidth}p{0.405\textwidth}p{0.395\textwidth}@{}}
\toprule
Condition / question & Construction and controlled factors & Example and acceptance requirement \\
\midrule
\textbf{ID}\newline
New-instance execution & Generate five new initializations per task within the training asset, task-program, and parameter support. Preserve the task definition and success rule. & Set Button Colors uses transitions seen in training, with new initialization records. Verify separation from clean-training episodes and membership in the training support. \\
\addlinespace
\textbf{V-OOD}\newline
Visual robustness & The design specifies five perturbation types: surface/background appearance, lighting, higher camera view, lower camera view, and irrelevant distractors. Apply the registered visual change while preserving goal bindings, task physics, and success criteria. & Change the table texture without changing the target objects; place distractors outside required work and viewing areas. Acceptance requires the specified visual change to be visible while goal bindings, success criteria, and task feasibility are preserved. \\
\addlinespace
\textbf{S-OOD}\newline
Language robustness & Construct five equivalent instruction variants: paraphrases, reordered clauses, or verified alternative references. Preserve entities, goals, quantities, required action order, thresholds, and completion constraints. A shared physical source can support several language views. & For Set Button Colors, describe the right-button target before the left-button target without changing either color or imposing an execution order. Check reference equivalence, ambiguity, and overlap with training language augmentation. \\
\addlinespace
\textbf{B-OOD}\newline
Behavioral generalization & Change task structure, temporal requirements, or physical interaction conditions. Program variants exclude the declared held-out combination from training and ID; physical variants retain task goals while changing registered factors. & Set Button Colors varies state transitions. Verify each specified change using task events or simulator readbacks; task-specific changed factors are summarized in \cref{tab:behavioral-task-variants}. \\
\addlinespace
\textbf{Recovery}\newline
Continuation after error & Construct a real, recoverable error prefix and hand control to the system at a fixed boundary. Replay from the source initialization; retain physical state, completed work, and task history. Use applicable error types without resetting the task. & In Classify Objects by Language, an object placed in the wrong category's bin must be retrieved and correctly sorted. Acceptance requires a recorded task error before takeover, preservation of the resulting physical and task state, and a feasible corrective continuation under the original success rules. Cases that require clearing an irreversible failure flag to succeed are excluded. \\
\bottomrule
\end{tabular}
\end{table*}

\paragraph{Training and evaluation membership.}
The training collection contains 100 demonstrations per task, totaling 2,400 across 24 tasks. The simulation evaluation suite contains 600 cases: five per task under each of ID, visual OOD, semantic OOD, behavioral OOD, and recovery. ID source episodes are disjoint from training source episodes.

\paragraph{Seeds and source reuse.}
An OOD case can share its seed, initialization, or source trajectory with another case and change only the evaluation condition. Each case records its object layout, visual settings, instruction, and task requirements.

\paragraph{Condition applicability.}
ID uses the training task and asset support with new initialization records. Visual cases use the task-specific appearance, lighting, camera, or distractor changes in \cref{tab:case-axes}. Semantic cases vary wording while retaining the required task program. B-OOD varies task structure, temporal requirements, or physical interaction conditions. Task-program changes include joint button-color transitions and object-packing orders; \cref{tab:behavioral-task-variants} summarizes the changed factors across all 24 tasks. Physical variants retain the task goal and success criterion; program and timing variants modify their declared requirements. Case manifests and task-state or simulator readbacks record the changed factors.

\begin{table*}[!tp]
\centering
\footnotesize
\setlength{\tabcolsep}{6pt}
\renewcommand{\arraystretch}{1.06}
\caption{\textbf{Behavioral OOD designs for all 24 tasks.} Each task has five indexed B-OOD cases. Entries summarize the task-program or physical-condition change; each case uses its specified parameter values.}
\label{tab:behavioral-task-variants}
\begin{tabular}{@{}p{0.32\textwidth}p{0.64\textwidth}@{}}
\toprule
Task & Changed factor across B1--B5 \\
\midrule
Imitate Sorting Sequence & Demonstrated object order and corresponding target sequence. \\
Classify Objects by Language & Object categories and their basket assignments. \\
Pour Liquid Into Cup & Bottle mass and friction. \\
Arrange Largest Number & Required four-digit target number. \\
Solve Equation & Three-equation extension with case-specific equations. \\
Pack Mixed Objects Into Box v1 & Required packing order of four objects. \\
Hang Mugs & Four-mug task with varied initial layouts. \\
Cover Blocks & Required color order for uncovering. \\
Press By Number & Left/right button press counts shown on number cards. \\
Play Stacking Toy & Shape-group order and piece counts. \\
Store Tools In Toolbox & Required tool placement order. \\
Fold Clothes & Required fold sequence. \\
Stack Bowls & Mass and friction of the three bowls. \\
Match And Pick From Conveyor & Conveyor belt speed. \\
Push T & T-shaped object's mass and friction. \\
Insert Key & Key mass and friction. \\
Build Tower & Mass and friction of two support boards. \\
\addlinespace
Find Category Outlier & Outlier and majority object categories. \\
Set Button Colors & Joint initial and target button-color states. \\
Place Between References & Mass and friction of the target and reference objects. \\
Mirror Pair Layout & Number and composition of movable objects. \\
Clear Keyboard Then Close Laptop & Destination mat size. \\
Hold Water Mug & Mug geometry or fluid particle initialization. \\
Hold Button Until Cue & Release deadline or mallet mass/friction. \\
\bottomrule
\end{tabular}
\end{table*}

\paragraph{Recovery construction.}
Each of the 120 simulation REC cases specifies a source initialization, a recorded error prefix, and a continuation. For T1 VLM agents and T3 robot policies, the evaluator replays the prefix to the designated takeover boundary, retaining the physical state and task history. The evaluated system then selects and executes its own continuation. T2 ACWMs receive observations at the recovery boundary and the recorded continuation actions, and predict the corresponding future video (\suppref{app:t2}). The hybrid-agent takeover protocol is described in \suppref{app:reference-coverage}.

\subsection{Case Records}
\label{app:construction-records}
\label{app:logging}
\paragraph{Observation and action representations.}
Demonstrations contain head and two wrist camera views with joint-space and end-effector actions. The 20D absolute EE representation concatenates two 10D arm commands: 3D target position, a 6D rotation representation formed by the first two columns of the rotation matrix, and one gripper command. EE targets are derived from commanded joint targets through forward kinematics; observed EE poses instead use measured joint states. Arm ordering and coordinate conventions follow the corresponding control adapters.

Case linkage records task and case identifiers, initialization, instruction, condition, input assets, and evaluator version. T1 links initial questions, executed tool calls, trajectory checkpoints, and outcomes. T3 links policy actions, state/event records, and terminal results. T2 links fixed actions, reference/predicted videos, timestamps, and pose readouts.
Every case is defined by a source episode and its initialization files. All three simulation tracks and the hybrid agent instantiate a case from these same files. The accompanying 600-row case manifest records, for each case, the source episode ID, the content hashes of its initialization and mapping files, and the identifier each track uses for it, so that any result can be traced to its inputs. For recovery cases, the manifest also records the takeover point at which control passes to the evaluated system. Cross-track comparisons in this paper are made at the task--condition level (\suppref{app:cross-track}).

Forecast requests additionally link candidate actions, delivered videos, subsequent decisions, and outcomes. Recovery and decision replay retain the physical and logical task state required by their scoring rules (\suppref{app:reference-coverage,app:call-evidence,app:decision-replay-design}).

\paragraph{Source package and release.}
The accompanying source package retains task and condition assignments, scoring tables, figure-frame provenance, and source manifests with artifact identities and hashes.

\FloatBarrier

\section{Evaluation Protocols}
\label{app:metrics}
\subsection{Execution Scoring}
\label{app:protocol}
Execution tracks report TSR (denoted SR for T4) and Subtask using \cref{eq:tsr,eq:subgoal-attainment}: terminal success and task-defined partial progress, respectively. Subtask follows each task's predefined subtasks and scoring rules, normalized to $[0,1]$ before aggregation; real-task rules appear in \suppref{app:real}. Hybrid-agent evaluation settings and recovery takeover are described in \suppref{app:reference-coverage}.

Execution tracks act in a closed loop, whereas T2 predicts videos for fixed recorded actions. The shared T1--T3 evaluation design specifies five cases per task and condition (600 cases overall); cross-track comparisons use the task--condition panel in \suppref{app:cross-track}.

\subsection{T1: VLM Evaluation}
\label{app:t1}
\subsubsection{VQA Protocol}
\label{app:t1-vqa-protocol}
\paragraph{Initial and process VQA.}
Initial VQA assesses the task and scene before execution; process VQA assesses completed stages and admissible next actions at trajectory checkpoints. Initial probes and control share a scene reset but use independent conversations. Task-specific question templates are instantiated from the instruction and actual scene state. Reference answers use object states, geometry, and task rules, subject to visibility and unambiguous-reference checks. Neither answers nor scoring references enter the controller's context.

Process probes use observations and interaction history up to the checkpoint; tools are disabled and answers never return to control.

The shared control interface and model budgets are specified in \suppref{app:t1-implementation}.

\paragraph{Dimensions and aggregation.}
Six initial dimensions comprise basic perception (A1), 3D geometry (A5), 2D pointing (A6), task understanding ($B$), planning (C1), and grasp/place-region judgments (C4). Two process dimensions assess completed stages (C2) and the next admissible action (C3). Initial VQA covers ID and the three OOD conditions; process VQA covers ID; REC contributes execution scores. The dimensions form the three components of \cref{eq:vqa}.
All quantities below are computed separately within each task--condition cell. Let $\mathcal Q_B$ be its scored task-understanding questions, with item score $b_q$. The perception and instruction scores are
\begin{align}
A&=\operatorname{mean}(A1,A5,A6),
\label{eq:t1-vqa-perception}\\
B&=\operatorname{mean}_{q\in\mathcal Q_B} b_q.
\label{eq:t1-vqa-instruction}
\end{align}
The reasoning score depends on the condition $c$:
\begin{equation}
C=\begin{cases}
\operatorname{mean}(C1,C4,C2,C3), & c=\mathrm{ID},\\
\operatorname{mean}(C1,C4), & c\in\{\mathrm{V,S,B}\}.
\end{cases}
\label{eq:t1-vqa-reason}
\end{equation}
The VQA score for that cell is
\begin{equation}
Q_{\mathrm{VQA}}=\frac{A+B+C}{3}.
\label{eq:t1-vqa-hierarchy}
\end{equation}
Thus $Q_{\mathrm{perc}}=A$, $Q_{\mathrm{instr}}=B$, and $Q_{\mathrm{reason}}=C$, as in \cref{eq:vqa}. Means forming $A$ and $C$ use applicable scored subgroups. Within each task and condition, A1 first averages each question over scorable case instances, then questions within each subgroup, and finally subgroups with equal weight. A5, A6, and C4 instead average all scored binary items within their respective groups. For process probes, C2/C3 first average checkpoint scores within each episode and then episodes within the task. These component scores form the three dimensions above; task scores receive equal weight within each condition.

A recorded failure to reach a prescribed checkpoint contributes zero to its process slot. Missing evidence or unscored answers remain distinct from non-reach. C1 and the mean of C2/C3 may also be reported separately as planning and process diagnostics. C1 in \cref{eq:t1-vqa-reason} averages the per-question planning scores defined below within the current task--condition cell.

\subsubsection{VQA Scoring}
\label{app:t1-question-scoring}
\paragraph{Answer-specific scoring.}
The first submitted answer is scored deterministically on $[0,1]$ under a fixed rubric. Basic fact questions credit correct required facts and penalize incorrect extras; sequence questions combine membership F1 and order agreement. Spatial groups A5/A6/C4 use binary manipulation-usable tests: 3D center error at most 2\,cm, yaw error at most $10^\circ$, size error at most $\max(1\,\mathrm{cm},10\%\text{ of reference size})$, pointing on or within 8 pixels of the object mask, and grasp/place points inside the admissible region. Their group means can be fractional even though individual tests are binary. Fixed synonym rules, visibility exemptions, and one-to-one matching are applied before scoring. Invalid answer formats receive zero; unavailable truth and transport failures are tracked separately.

\paragraph{Planning.}
For a planning question $q$, each complete legal reference plan $v$ defines one-to-one semantic step matches by action, object, goal, and mandatory parameters. With $M_v$ matches, $N_v$ reference steps, and $N_p$ predicted steps,
\begin{equation}
 c_{1,q}=\max_v\left[
 \frac{2M_v}{N_v+N_p}
 \left(\frac{1}{2}+\frac{1}{2}O_v\right)\right].
\label{eq:plan-score}
\end{equation}
$O_v$ measures correct ordering among reference dependencies whose endpoints are both matched, including transitive dependencies. A prediction asserting both directions does not satisfy a dependency. If no dependency is comparable, $O_v=0$ when reference dependencies exist and $O_v=1$ when none exist. Missing steps reduce the content F1; dependency coverage is recorded separately. Maximization chooses a whole legal plan, rather than combining favorable steps across incompatible references. This evaluates high-level plan content and order, not motion feasibility.

For example, clearing an obstacle must precede closing the laptop lid. Listing both actions in reverse order therefore earns less credit than a legal plan. Conversely, when two object placements can be completed in either order, the scorer does not penalize one merely for differing from an arbitrary reference sequence. Content matching checks what must be done; dependency matching checks which steps must precede others.

\paragraph{Process VQA scoring.}
Let $\widehat G_k$ and $G_k$ be the predicted and recorded sets of completed subgoals at checkpoint $k$. The C2 item score uses exact agreement:
\begin{equation}
 c_{2,k}=\mathbb{1}[\widehat G_k=G_k].
\label{eq:completed-stages}
\end{equation}
Checkpoint scores are averaged within an episode before task aggregation. C3 assesses the next legal action. At checkpoint $k$, for a complete reference action $r$, let $s_r,o_r,p_r$ indicate matches of skill, object, and parameters:
\begin{equation}
 c_{3,k}=\max_r(s_r+s_ro_r+s_ro_rp_r)/3.
\label{eq:next-action}
\end{equation}
All matches must refer to the same legal action. C2 and C3 average their checkpoint scores as described above. Because unreached checkpoint slots score zero, both dimensions reflect checkpoint reachability and judgment quality at reached states.

\subsection{T2: ACWM Evaluation}
\label{app:t2}
\label{app:t2-protocol}
The fixed-action protocol evaluates the head-camera view on a common 0.16\,s time grid and excludes the initial frame from future-error averages. Later prediction windows use generated context, without future reference frames. Predicted and reference outputs retain exact action, timestamp, and arm correspondence. No temporal warping is applied.

\subsubsection{Video Quality and Feature Consistency}
\label{app:t2-metrics}
\label{app:video-quality}
\Cref{tab:video-quality} lists four video-quality measures (PSNR, SSIM, M-MSE, and motion smoothness) and two feature-consistency measures (JEPA similarity and subject consistency), together with their aggregation scopes.
\begin{table*}[!tp]
\centering
\small
\caption{\textbf{Video-quality and feature-consistency measures.} These measurements describe reconstruction fidelity, feature-distribution agreement, and temporal consistency, using frozen readers and settings.}
\label{tab:video-quality}
\setlength{\tabcolsep}{5pt}
\renewcommand{\arraystretch}{1.15}
\begin{tabular}{@{}p{0.17\textwidth}p{0.46\textwidth}p{0.32\textwidth}@{}}
\toprule
Measure & Computation and interpretation & Scope and aggregation \\
\midrule
PSNR $\uparrow$ & Logarithmic inverse pixel MSE against reference RGB; measures frame reconstruction fidelity. & dB; mean over matched future frames across eligible cases. \\
SSIM $\uparrow$ & Local luminance, contrast, and structure agreement with reference RGB. & Mean over matched future frames; fixed Gaussian-window settings. \\
Motion smoothness $\uparrow$ & SSIM between a generated middle frame and its interpolation from neighboring frames, weighted by endpoint image change. & Average over genuine future-frame triples within a case, then equal-weight case mean. \\
M-MSE $\downarrow$ & RGB squared error weighted by reference-frame change from the initial observation. & Pool weighted-error numerators and pixel-weight denominators across cases. \\
JEPA similarity $\uparrow$ & Similarity derived from a polynomial-kernel discrepancy between frozen V-JEPA feature sets. & Set level; at least two independent source episodes per set. No per-case value. \\
Subject consistency $\uparrow$ & Full-frame DINO feature consistency across time, multiplied by a frozen motion gate. & Equal-weight case mean. This is not object-specific identity tracking. \\
\bottomrule
\end{tabular}
\end{table*}

\paragraph{Video quality.}
\textit{PSNR and SSIM.}
For normalized RGB, framewise PSNR is $-10\log_{10}\max(\mathrm{MSE}_t,10^{-10})$ in dB. SSIM uses an $11\times11$ Gaussian window with $\sigma=1.5$, data range 1, $K_1=0.01$, $K_2=0.03$, and population covariance. Both compare predicted and reference future frames and average over frames across the selected cases.

\textit{Motion smoothness.}
For each genuine consecutive triple of predicted future frames, a frozen interpolation model reconstructs the middle frame from its two neighbors. Let $q_t$ be SSIM between the reconstructed and actual middle frame, and $\delta_t$ the mean absolute RGB difference between the two endpoints on the uint8 scale. The case score averages $q_t\log(1+\delta_t)$ over valid triples. This motion weighting differs from unweighted interpolation SSIM, so the score is not restricted to $[0,1]$. Initial-frame, padding, and cross-reset triples are excluded. Case scores are then averaged equally.

\textit{Motion-weighted MSE.}
For RGB reference frames $I_t$, predictions $\hat I_t$, pixel $u$, and channel $c$, with intensities in $[0,1]$, define
\begin{align}
 w_t(u)&=\max_c|I_t(u,c)-I_0(u,c)|+0.01,\\
 E_{\mathrm{motion}}&=\frac{\sum_{t>0,u,c}w_t(u)[\hat I_t(u,c)-I_t(u,c)]^2}
 {3\sum_{t>0,u}w_t(u)}.
\label{eq:motion-mse}
\end{align}
Reference-based weights emphasize expected changes and cannot be reduced by a model predicting a static image. The small base weight retains sensitivity to static regions.

\paragraph{Feature consistency.}
\label{app:feature-consistency}
\textit{JEPA similarity.}
Frozen, L2-normalized V-JEPA features represent each source episode. We compute the unbiased squared maximum mean discrepancy $d$ between predicted and reference feature sets with $k(x,y)=(x^\top y)^2$, and report
\begin{equation}
S_{\mathrm{JEPA}}=\exp(-40d).
\end{equation}
Each set requires at least two independent source episodes; repeated views of one source are not independent samples. JEPA is a set-level score without a per-case value. The unbiased estimate may be negative, and the resulting similarity is not clipped.

\textit{Subject consistency.}
Let $f_t$ be the unit-normalized full-frame DINO feature of predicted frame $t$, and $D$ the frozen RAFT-based dynamic-degree readout. The case score is
\begin{equation}
 S_{\mathrm{subject}}=\min(1,D/\gamma)\,
 \frac{1}{T}\sum_{t=1}^{T}\frac{f_t^\top f_0+f_t^\top f_{t-1}}{2},
\end{equation}
with fixed $\gamma=0.724$. The motion gate reduces the score for near-static outputs. Scores are averaged equally across cases.

\subsubsection{Action Following}
\label{app:reader-checks}
We adapt the visual pose estimator from AnyPos~\cite{tan2025anypos}, using a pretrained DINOv2 backbone and a newly initialized 18-dimensional regression head for the two end effectors (3D position and 6D rotation per arm). Training supervision uses simulator pose labels.

The 2,400 demonstrations are split by layout and episode into 1,850 training, 252 validation, and 298 test trajectories. Training uses 186,471 head-camera frames sampled every sixth frame. We optimize the backbone and regression head for two epochs using AdamW (batch size 256; head learning rate $2.14\times10^{-4}$, with a 0.1 multiplier for the backbone; weight decay 0.01), Smooth L1 loss, and cosine decay with 10\% warm-up. The fixed final checkpoint after 1,458 updates is frozen for scoring. Held-out checks use clean demonstration videos, with all 24 tasks covered by the test split. We apply the same reader to reference and generated video to estimate positions $p$ (meters) and rotations $R$.

Position and rotation errors follow \cref{eq:pose-position,eq:pose-errors}, using valid same-arm, same-time pairs. The relative rotation angle is
\begin{equation}
 \theta(Q)=\arccos\!\left(\operatorname{clip}\!\left[
 \frac{\operatorname{tr}(Q)-1}{2},-1,1\right]\right).
\end{equation}
The main comparison uses visual readouts on both sides. Simulator pose is used only to check the reader on reference video.

\textit{Reader checks.}
We check the reader by extracting trajectories from reference videos and comparing them with the corresponding simulator-recorded end-effector positions and rotations. We uniformly sample 10 episodes without replacement from each task's held-out reference-video pool (fixed seed 20261111), yielding 240 episodes across 24 tasks. \Cref{tab:reader-checks} reports errors on these episodes with the same AnyPos checkpoint as the ACWM evaluation; both arms pass on 19 tasks. The other five are Pour Liquid Into Cup, Hang Mugs, Stack Bowls, Push T, and Find Category Outlier. Restricting the T2 pose comparison to the 19 passing tasks preserves the ordering of all five models (\cref{tab:acwm-reader-sensitivity}).
\begin{table*}[!tp]
\centering
\small
\caption{\textbf{AnyPos checks on held-out reference videos.} Reader estimates are compared with simulator end-effector poses on 10 randomly sampled episodes per task: 240 episodes in total (24,017 frames; 48,034 arm--frames). For each task, the p95 columns show the larger of the two arm-specific 95th-percentile errors; joint pass shows the lower arm-specific rate of meeting both the 20\,mm position and $10^\circ$ rotation thresholds. Qualification requires each arm to have at least 90\% joint pass, position p95 at most 30\,mm, and rotation p95 at most $15^\circ$.}
\label{tab:reader-checks}
\begin{tabular*}{\textwidth}{@{\extracolsep{\fill}}lrrrrl@{}}
\toprule
Task & Episodes & Pos. p95 (mm) & Rot. p95 (deg) & Joint pass (\%) & Status \\
\midrule
Imitate Sorting Sequence & 10 & 9.92 & 9.28 & 95.79 & Pass \\
Classify Objects by Language & 10 & 8.80 & 10.92 & 93.76 & Pass \\
Pour Liquid into Cup & 10 & 28.19 & 43.38 & 61.79 & Limited \\
Arrange Largest Number & 10 & 6.07 & 5.87 & 98.56 & Pass \\
Solve Equation & 10 & 5.24 & 3.94 & 100.00 & Pass \\
Pack Mixed Objects into Box v1 & 10 & 6.13 & 7.97 & 97.01 & Pass \\
Hang Mugs & 10 & 28.67 & 25.04 & 60.56 & Limited \\
Cover Blocks & 10 & 4.21 & 3.02 & 100.00 & Pass \\
Press by Number & 10 & 4.24 & 2.90 & 100.00 & Pass \\
Play Stacking Toy & 10 & 7.58 & 8.13 & 96.25 & Pass \\
Store Tools In Toolbox & 10 & 7.11 & 5.86 & 99.51 & Pass \\
Fold Clothes & 10 & 17.15 & 10.43 & 91.83 & Pass \\
Stack Bowls & 10 & 17.41 & 12.92 & 86.57 & Limited \\
Match And Pick from Conveyor & 10 & 15.56 & 10.22 & 93.27 & Pass \\
Push T & 10 & 17.22 & 15.45 & 80.79 & Limited \\
Insert Key & 10 & 18.22 & 11.54 & 90.03 & Pass \\
Build Tower & 10 & 11.15 & 8.75 & 96.21 & Pass \\
Find Category Outlier & 10 & 43.52 & 11.65 & 83.54 & Limited \\
Set Button Colors & 10 & 3.36 & 2.05 & 100.00 & Pass \\
Place Between References & 10 & 6.08 & 6.31 & 98.05 & Pass \\
Mirror Pair Layout & 10 & 8.82 & 8.99 & 96.17 & Pass \\
Clear Keyboard then Close Laptop & 10 & 7.07 & 6.08 & 98.75 & Pass \\
Hold Water Mug & 10 & 3.19 & 2.93 & 100.00 & Pass \\
Hold Button until Cue & 10 & 11.65 & 10.27 & 93.93 & Pass \\
\bottomrule
\end{tabular*}
\end{table*}

The reported errors are differences between two trajectories estimated by the same frozen reader, one from the predicted video and one from the reference video.

\textit{Agreement with pixel metrics.}
M-MSE and PSNR compare pixels directly and do not use the reader, so they provide an independent check on generated video. The three measurements rank the five ACWMs identically: Pelican-Sim, LingBot-VA, Ctrl-World, IRASim, and Motus, from best to worst (\cref{tab:acwm-full}). Across each model's 600 cases, EE position error is rank-correlated with M-MSE at 0.71--0.79 and with PSNR at $-0.62$ to $-0.76$ within task--condition groups (\cref{tab:reader-pixel-agreement}). From ID to visual OOD, EE position error and M-MSE both rise for every model. The model ordering, the case-level ordering, and the visual-OOD increase are therefore each reproduced without the reader.
\begin{table}[t]
\centering\small
\setlength{\tabcolsep}{3pt}
\caption{\textbf{Agreement between AnyPos pose error and pixel metrics.} $r$: rank correlation across each model's 600 cases between EE position error and a pixel metric, within task--condition groups. V/ID: visual-OOD value divided by the ID value.}
\label{tab:reader-pixel-agreement}
\begin{tabular}{@{}lrrrr@{}}
\toprule
 & \multicolumn{2}{c}{$r$ with EE error} & \multicolumn{2}{c}{V/ID} \\
\cmidrule(lr){2-3}\cmidrule(lr){4-5}
Model & M-MSE & PSNR & EE pos. & M-MSE \\
\midrule
Motus & 0.71 & $-0.66$ & 1.07 & 1.27 \\
Ctrl-World & 0.74 & $-0.62$ & 2.52 & 2.65 \\
LingBot-VA & 0.79 & $-0.75$ & 2.79 & 2.59 \\
Pelican-Sim & 0.73 & $-0.76$ & 1.75 & 1.60 \\
IRASim & 0.75 & $-0.76$ & 2.47 & 2.21 \\
\bottomrule
\end{tabular}
\end{table}

\subsection{T3: Policy Evaluation}
\label{app:t3}
\subsubsection{Execution Protocol}
\label{app:t3-outcomes}
Policies execute in Isaac Sim through their native joint-space or end-effector adapters. Terminal success $s_e$ and task-defined progress $u_e$ yield TSR and Subtask by \cref{eq:tsr,eq:subgoal-attainment}. The latter follows each task's scoring program and is not interchangeable with the registered-event ratios below. Both outcomes are defined for scored episodes in all five conditions.

Process measurements use timestamped policy actions, gripper and contact states, robot/object trajectories, and task-state events. A choice, grasp attempt, release, or transition enters a ratio only when its corresponding event can be evaluated. For each event ratio, numerators and denominators are pooled within a task--condition cell before eligible task means are averaged; episode-valued measures are averaged within that cell. A zero denominator is unavailable, whereas an observed unsuccessful event contributes zero.

\subsubsection{Process Metrics}
\label{app:t3-process-metrics}
\paragraph{Target selection.}
First-target selection records whether the first selected object is eligible at episode start; it is averaged over episodes with an evaluable first choice. Let $\mathcal J$ contain all evaluable object-interaction choices in a task--condition cell, with selected object $z_j$ and eligible set $E_j$ at each choice. All-target selection is
\begin{equation}
\mathrm{ATS}=\frac{1}{|\mathcal J|}\sum_{j\in\mathcal J}\mathbb{1}[z_j\in E_j].
\end{equation}
Repeated choices contribute separate events; actions without a resolvable selected object are excluded.

\paragraph{Closed-loop manipulation.}
An established grasp is counted when the recorded gripper/contact rule confirms acquisition; an invalid attempt fails that rule. Grasp stability is operationalized as the grasp-establishment rate, $N_{\rm established}/(N_{\rm established}+N_{\rm invalid})$. A drop is an unintended loss of a held object, while a normal release is an observed intentional release. Drop rate is $N_{\rm drop}/(N_{\rm drop}+N_{\rm release})$; an unreleased hold contributes to neither term. The complementary normal-release fraction is used as transport stability in the T3 Score.

For each arm, let $(t_i,p_i)$ be timestamped end-effector (EE) positions. Path length sums $\|p_i-p_{i-1}\|_2$ over intervals $0<t_i-t_{i-1}\leq0.10$\,s; end displacement is $\|p_{\mathrm{last}}-p_{\mathrm{first}}\|_2$. Path length sums the two arms, whereas displacement averages them. For SPARC, a fully contiguous trajectory provides speeds $v_i=\|p_i-p_{i-1}\|_2/(t_i-t_{i-1})$; $f_s=1/\operatorname{median}_i(t_i-t_{i-1})$ is used without resampling. Let $m_k$ be the real-FFT magnitude of $v_i$, divided by its spectral peak, at frequency $f_k$. The cutoff bin $K$ is the last with $f_K\leq\min(10\,\mathrm{Hz},f_s/2)$ and $m_K\geq0.05$, with at least one positive-frequency bin retained. The discrete spectral arc length is
\begin{equation}
\mathrm{SPARC}=-\sum_{k=1}^{K}\sqrt{\left(\frac{f_k-f_{k-1}}{f_K}\right)^2+(m_k-m_{k-1})^2}.
\end{equation}
At least four speed samples and a nonzero spectrum are required. For RMS jerk, a five-sample moving average of EE positions with endpoint padding precedes three successive timestamp-aware gradients with second-order endpoint differences. Excluding three samples at each end, the root-mean-square norm is
\begin{equation}
J_{\mathrm{RMS}}=\sqrt{\frac{1}{|\mathcal I|}\sum_{i\in\mathcal I}\|D_t^3\widetilde p_i\|_2^2},
\end{equation}
where $\mathcal I$ contains the remaining samples. Jerk requires at least seven samples with no interval exceeding 0.10\,s and is measured in $\mathrm{m/s^3}$; SPARC is dimensionless. The reported SPARC and jerk values average eligible arms within an episode.

For a successful episode $e$, let $L_e$ be the summed path length of both arms and $T_e$ the simulation time to first verified task success. Both are measured from evaluation start, or from takeover for REC; successful execution time is $\mathrm{SET}_e=T_e$ in seconds. Let $L_e^{\mathrm{ref}}$ and $T_e^{\mathrm{ref}}$ be the corresponding measurements on a matched, successful source trajectory; REC uses its continuation segment. Reference-relative efficiencies are
\begin{align}
E^{\mathrm{path}}_e&=\frac{L_e^{\mathrm{ref}}}{\max(L_e,L_e^{\mathrm{ref}})},\\
E^{\mathrm{time}}_e&=\frac{T_e^{\mathrm{ref}}}{\max(T_e,T_e^{\mathrm{ref}})}.
\end{align}
The efficiency ratios are capped at one and require positive denominators and a matched reference. SET and efficiency are unavailable for failed episodes; efficiency is also unavailable when the reference segment is missing. Path length, displacement, and SPARC describe executed motion independently of terminal success.

\paragraph{Stage progression.}
Stage-transition accuracy is $N_{\rm correct}/(N_{\rm correct}+N_{\rm incorrect}+N_{\rm stagnant})$ over evaluable stage events. For episode $e$, let $G_e$ be the registered scoring subgoals, $H_e$ those achieved at least once, $F_e$ those active at termination, and $L_e\subseteq H_e$ those lost after completion, including later recovered goals. Local success once and at end are $|H_e|/|G_e|$ and $|F_e|/|G_e|$; post-success loss is $|L_e|/|H_e|$ when $H_e$ is nonempty. Final-goal retention indicates whether the last registered goal is active at termination, conditional on that goal having been achieved. Registered-subgoal ratios apply to 21 tasks; the remaining three tasks still contribute their native Subtask scores. Condition-wise results and association analyses are in \suppref{app:t3-diagnostics}.

\subsection{Capability Profiles and Effective Denominators}
\label{app:aggregation}
\label{app:track-result-aggregation}
For execution and VQA summaries, episode or question scores are first aggregated within each task--condition cell. Eligible tasks receive equal weight within a condition, followed by equal weighting of the applicable conditions. Capability profiles overlap; Overall averages unique tasks rather than tag columns. Unavailable measurements are omitted at their aggregation level, while observed zero scores remain included. Each process ratio retains its own event denominator.

For M, the case-level eligibility rule retains only three-equation cases of Solve Equation and cases of Set Button Colors requiring both buttons to change; other M-tagged tasks retain their cases. Selection precedes aggregation and preserves each metric's aggregation rules. For task–condition summaries, cells with no eligible cases are omitted; within each condition, the means of the remaining nonempty task cells are averaged with equal weight.

For a metric $m$, let $\bar m_{s,t,c,k}$ be the available within-cell mean after applying capability $k$'s case selection, for system $s$, task $t$, and condition $c$. For the contributing tasks $\mathcal T_{k,c}^{(m)}$, the reported condition mean is
\begin{equation}
S_{s,k,c}^{(m)}=\frac{1}{|\mathcal T_{k,c}^{(m)}|}
\sum_{t\in\mathcal T_{k,c}^{(m)}}\bar m_{s,t,c,k}.
\label{eq:aggregation}
\end{equation}
The overall result averages the applicable condition means. For T2, M-MSE pools weighted-error numerators and pixel-weight denominators, while EE errors pool valid arm--frames. For eligible cases $\mathcal E$, with motion-error numerator $a_e$, denominator $b_e$, arm-frame count $n_e$, and mean pose error $d_e$, these aggregations are
\begin{equation}
E_{\mathrm{motion},\mathcal E}=\frac{\sum_e a_e}{\sum_e b_e},
\qquad
E_{\mathrm{pose},\mathcal E}=\frac{\sum_e n_ed_e}{\sum_e n_e}.
\label{eq:acwm-aggregation}
\end{equation}
Task-macro condition responses are defined separately in \suppref{app:cross-track}.

\subsection{Track-Specific Composite Scores}
\label{app:composite-scores}
The Score columns in \cref{tab:capabilities} combine complementary measurements within each track. They are track-specific; TSR is reported separately.

\paragraph{T1: execution progress and VQA.}
\label{app:t1-execution-score}
Subtask follows each task's predefined subtasks and scoring rules, with normalized progress $u_e\in[0,1]$ summarized by \cref{eq:subgoal-attainment}. Hybrid-agent initial VQA subgroups are described in \suppref{app:reference-vqa}.

Let $\mathcal C=\{\mathrm{ID,V,S,B}\}$; $P_c$ is task-averaged Subtask and $Q_c$ is the task-averaged $Q_{\mathrm{VQA}}$ in condition $c$, both expressed as percentages. The T1 composite gives 70\% weight to execution progress and 30\% to VQA:
\begin{equation}
S_1=\frac{0.7}{5}\left(\sum_{c\in\mathcal C}P_c+P_{\mathrm{REC}}\right)
    +\frac{0.3}{4}\sum_{c\in\mathcal C}Q_c.
\label{eq:t1-score}
\end{equation}
Subtask covers all five conditions; VQA covers ID and three OOD conditions.

\paragraph{T2: video prediction score.}
\label{app:t2-score-details}
The Pred. score gives equal weight to video quality $V$, feature consistency $F$, and action following $A_{\mathrm{follow}}$:
\begin{equation}
S_2=\frac{100}{3}(V+F+A_{\mathrm{follow}}).
\end{equation}
$V$ averages normalized PSNR, SSIM, M-MSE, and motion smoothness; $F$ averages normalized JEPA similarity and subject consistency; $A_{\mathrm{follow}}$ averages the EE position and rotation scores. PSNR/SSIM average matched future frames; M-MSE pools weighted-error numerators and denominators; EE errors pool valid arm--frames. Motion smoothness and subject consistency average case scores. JEPA is recomputed within each reported scope after deduplicating source episodes (\suppref{app:acwm-results}).

Each native metric is aggregated before normalization. For $x_+=\max(0,x)$ and its fixed positive anchor $a$, higher-is-better values map to $x_+/(x_++a)$ and lower-is-better errors to $a/(x_++a)$. Anchors are the geometric means of the five baseline models' overall values and remain fixed across capability tags and new models. \Cref{tab:score-anchors} lists the T2 and T3 anchors. Decision utility is evaluated separately in \suppref{app:decision-replay-design}.

\paragraph{T3: progress-weighted execution quality.}
\label{app:t3-score-details}
Let $I$ average grasp stability and the normal-release fraction, and let $K$ average normalized spectral smoothness and RMS jerk; both lie in $[0,1]$. With task-averaged Subtask progress $\bar u$, the composite is
\begin{equation}
S_3=100\bar u\left(0.50+0.25I+0.25K\right).
\end{equation}
Grasp, release, and motion measurements are aggregated within eligible task--condition cells before the five conditions receive equal weight. Motion costs $-\mathrm{SPARC}$ and RMS jerk use the T2 normalization mapping with fixed anchors from the original five policy baselines (\cref{tab:score-anchors}); the same anchors apply to OpenWAM, Fast-WAM, and the hybrid agent.

\begin{table}[!tp]
\centering\small
\caption{\textbf{Fixed score anchors.} These constants apply to every tag; adding a model does not change them.}
\label{tab:score-anchors}
\begin{tabular}{llr}
\toprule
Track & Metric & Anchor $a$ \\
\midrule
T2 & PSNR (dB) & 21.495633 \\
T2 & SSIM & 0.795117 \\
T2 & M-MSE & 0.031139 \\
T2 & Motion smoothness & 1.693104 \\
T2 & Subject consistency & 0.606579 \\
T2 & JEPA similarity & 0.296947 \\
T2 & EE position (mm) & 20.502979 \\
T2 & EE rotation (deg) & 10.909786 \\
T3 & $-\mathrm{SPARC}$ & 4.520238 \\
T3 & RMS jerk ($\mathrm{m/s^3}$) & 4.673600 \\
\bottomrule
\end{tabular}
\end{table}

\FloatBarrier

\section{Experimental Setup}
\label{app:implementation}
\subsection{T1: VLM Agents}
\label{app:t1-implementation}
The T1 harness adapts Galbot's GPT-as-Policy control framework~\cite{galbot2026astra} with target-pose motion planning and geometric queries. The five VLMs retain frozen weights and share this interface. Each episode allows 200 model turns, four hours of wall time, and the task's native control-step limit. GPT-6.1 Sol and GPT-6 Luna use xhigh reasoning; DeepSeek-V4.1 Flash, GLM-5.3 Flash, and MiniMax-M3.1 Flash use high reasoning.

The controller receives instructions, head/wrist RGB, measured robot state, and camera calibration. Fixed tools expose target-pose motion, bounded local motion, gripper control, holding, geometric queries, and reachability checks. The VLM selects objects, arms, poses, action order, and gripper timing; observations and tool feedback inform subsequent decisions. This interface is fixed across models; the hybrid agent uses the code-based interface in \cref{sec:system}.

Geometric queries compute quantities from explicit image coordinates, calibration, and geometric assumptions, including projection and ray--plane intersections. They do not provide implicit simulator depth, object ground-truth localization, or task-specific semantic grasp answers. Ground-truth states used by evaluators are separate from controller-visible observations.

\subsection{T2: World Models}
\label{app:t2-implementation}
\paragraph{Evaluation settings.}
The five ACWM baselines each have 600 scored videos, with 120 per condition. Evaluation uses head RGB and aligns actual times on a 0.16\,s grid without interpolation or time warping. The initial frame is excluded as a scored future target but retained as a reference for M-MSE and subject consistency. Motus and LingBot-VA generate at 6.25\,Hz, Ctrl-World and IRASim at 25\,Hz, and Pelican-Sim's scoring videos use 12.5\,Hz. For IRASim, every fourth native frame is paired with the reference at the same timestamp on the 0.16\,s grid. The grid retains 119,463 future frames and 238,926 valid arm--frames per model. Checkpoints are Motus step 40,000, Ctrl-World step 50,000, LingBot-VA step 50,000, and IRASim step 300,000 with EMA. Saved configurations specify 10 denoising steps for Motus, 25 for LingBot-VA, and 50 for IRASim. Pelican-Sim uses its 78,000-step EMA checkpoint.

\paragraph{Scoring inputs.}
Pelican-Sim and IRASim outputs stored as MP4 videos are decoded, cropped, and resized by a fixed adapter; pixel metrics include these output-encoding steps.

\subsection{T3: Simulation Policies}
\label{app:t3-implementation}
We evaluate seven fine-tuned policies: G0.5, HyVLA, X-VLA, $\pi_{0.5}$, OpenDM, OpenWAM, and Fast-WAM. The shared Isaac Sim suite has 600 cases, with 120 per condition. Native joint-space or end-effector action outputs are passed through model-specific adapters to the shared task environment. Policies receive updated observations and task instructions during execution; task-specific control-step limits and the same terminal success checkers determine their outcomes. Timestamped actions, simulator states, and task events support the target-selection, manipulation, stage-progression, and motion measurements defined in \suppref{app:t3}. The condition-wise tables include all seven policies, while the matched-response and adjusted episode-level association analyses use the five-policy cohort specified in \suppref{app:t3-diagnostics}.

\subsection{Hybrid Agent}
\label{app:reference-agent}

\subsubsection{Hybrid-Agent Evaluation Settings}
\label{app:reference-coverage}
\label{app:hybrid-configuration}
\paragraph{Models and control interface.}
The hybrid agent uses DeepSeek-V4.1 Flash with high reasoning effort and a limit of 8,192 output tokens per request. Its PyRUA-Lean control interface supports perception, state queries, Cartesian motion planning, and gripper control through generated control code. Executed actions return textual feedback and requested camera observations. This interface differs from the target-motion tools used in T1. The forecasting component uses the LingBot-VA checkpoint evaluated in T2 (\suppref{app:t2-implementation}), fine-tuned for 50,000 steps on 2,400 clean RoboExam demonstrations and sampled with 25 denoising steps. Whereas T2 evaluates head-view predictions conditioned on recorded actions, the hybrid agent predicts from its own candidate actions and receives three camera views. Head RGB ($256\times320$) and two wrist views ($128\times160$ each) form a $384\times320$ canvas (height $\times$ width); forecasts are conditioned on dual-arm end-effector actions at 25\,Hz.

\paragraph{ID/OOD cases.}
The ID/OOD cohort comprises 480 cases, each evaluated once in each of two configurations, for 960 rollouts. Configuration B executes without forecasting, whereas C can consult an action-conditioned world model before acting.

\paragraph{Recovery takeover.}
For each recovery case, previously applied controls reproduce the failure prefix at 250\,Hz from the case initialization to a fixed takeover point. During this prefix, both configurations receive real observations from three cameras under the same protocol and maintain separate interaction histories. Proposed actions and forecasts are recorded without affecting the simulator; closed-loop execution and its budgets begin at takeover. We verify that the replayed control sequence, elapsed simulation steps, object and joint states, task stages and scores, and takeover snapshots agree across the paired runs.

Recovery score gain is the terminal native score minus the score at takeover and may be negative. Trajectory diagnostics cover only the policy-controlled segment after takeover.

Behavioral cases include changes to task requirements and physical conditions (\suppref{app:case-construction}). Each B/C pair uses the same variant, so the aggregate reflects adaptation to both kinds of change.

\paragraph{Execution budgets.}
Both configurations allow 100 code-execution attempts, 20 continuation prompts, 5,400\,s of policy wall time, and the task's native action limit. Configuration C additionally allows up to 16 forecasts and 64 generation windows per episode. Forecasting consumes inference time and interaction budget without advancing simulation time. The evaluation comprises 1,200 runs paired across 600 cases.

\subsubsection{Forecasting Interface and Decision Workflow}
\label{app:forecast-workflow}
\paragraph{Candidate-action forecasting.}
Object localization combines image segmentation or color-based measurements with geometric estimation; it does not expose simulator ground-truth poses. Measured robot state and motion-planning feedback remain available. A forecasting request accepts the same motion and gripper arguments as an executable plan but compiles the proposed actions without advancing the simulator. The resulting joint and end-effector trajectories are accompanied by reachability, inverse-kinematics error, and nominal step counts. An optional hold extends the preview beyond the proposed actions. Video is generated in 1.28\,s windows over a horizon of up to 7.68\,s, with frames at 0.16\,s intervals. Each camera view presents up to nine timestamped frames. The interface also projects the final motion target into the head view and, when valid, provides enlarged crops from the current real observation and final predicted frame.

\paragraph{Prompt and decision workflow.}
Configuration B retains the original control prompt. Configuration C extends the tool description, control instructions, and operating guidance to explain the forecast output, establish a forecast--inspect--act workflow, and distinguish synthetic frames from observations. For grasping, the suggested preview spans approach, gripper closure, and lift from a pre-contact pose; guidance also covers release, pushing or rotation, hanging, and insertion. The instructions encourage forecast use, but omitting a forecast neither prevents execution nor changes task scoring. After a forecast request, further physical actions in the same control step are disallowed so that the agent can inspect the prediction before acting. Task instructions and scoring text are identical across configurations.

\paragraph{Decision records.}
For each decision, records associate proposed actions, compiled trajectories, returned forecasts, subsequent choices, executed actions, and task outcomes. Physical evidence is described in \suppref{app:call-evidence}, with representative decision sequences in \suppref{app:call-cases}.

\FloatBarrier

\section{Additional Results and Analysis}
\label{app:additional-results}
\subsection{T1: VLM-Agent Results}
\label{app:team-results}
\Cref{tab:team-vlm-full} reports TSR from episode terminal outcomes and Subtask/VQA from task-level score aggregates. Scoring follows \suppref{app:t1}, with implementation settings in \suppref{app:t1-implementation}.
The shared evaluation suite contains 600 cases, with 120 per condition.
\begin{table*}[!tp]
\centering\footnotesize
\setlength{\tabcolsep}{4pt}
\caption{\textbf{T1 understanding and execution results by condition.} All values use a 0--100 scale. ID VQA combines initial-state and process questions; OOD VQA uses initial-state questions only, and REC has no VQA assessment. A dash denotes an inapplicable VQA entry.}
\label{tab:team-vlm-full}
\begin{tabular*}{\textwidth}{@{\extracolsep{\fill}}l*{9}{r}@{}}
\toprule
 & \multicolumn{3}{c}{ID} & \multicolumn{3}{c}{V-OOD} & \multicolumn{3}{c}{S-OOD} \\
\cmidrule(lr){2-4}\cmidrule(lr){5-7}\cmidrule(lr){8-10}
Model & TSR & Subtask & VQA & TSR & Subtask & VQA & TSR & Subtask & VQA \\
\midrule
GPT-6.1 Sol & 23.33 & 34.46 & 72.33 & 23.33 & 33.68 & 69.53 & 30.00 & 39.58 & 72.65 \\
DeepSeek-V4.1 Flash & 11.67 & 19.88 & 63.36 & 12.50 & 19.58 & 63.67 & 14.17 & 22.64 & 67.86 \\
MiniMax-M3.1 Flash & 9.17 & 16.85 & 56.93 & 8.33 & 17.29 & 56.38 & 10.83 & 18.99 & 56.49 \\
GLM-5.3 Flash & 9.17 & 14.54 & 56.91 & 7.50 & 14.92 & 59.23 & 9.17 & 16.16 & 60.33 \\
GPT-6 Luna & 5.00 & 8.88 & 53.38 & 6.67 & 7.43 & 60.57 & 10.83 & 12.15 & 59.88 \\
\midrule
\addlinespace[3pt]
 & \multicolumn{3}{c}{B-OOD} & \multicolumn{3}{c}{REC} & \multicolumn{3}{c}{Overall} \\
\cmidrule(lr){2-4}\cmidrule(lr){5-7}\cmidrule(lr){8-10}
Model & TSR & Subtask & VQA & TSR & Subtask & VQA & TSR & Subtask & VQA \\
\midrule
GPT-6.1 Sol & 23.33 & 32.94 & 71.20 & 31.67 & 31.82 & -- & 26.33 & 34.50 & 71.43 \\
DeepSeek-V4.1 Flash & 14.17 & 22.22 & 68.56 & 16.67 & 20.00 & -- & 13.83 & 20.86 & 65.86 \\
MiniMax-M3.1 Flash & 10.00 & 20.00 & 58.45 & 13.33 & 15.00 & -- & 10.33 & 17.63 & 57.06 \\
GLM-5.3 Flash & 6.67 & 17.38 & 58.87 & 13.33 & 13.94 & -- & 9.17 & 15.39 & 58.83 \\
GPT-6 Luna & 6.67 & 7.94 & 60.03 & 15.00 & 15.61 & -- & 8.83 & 10.40 & 58.46 \\
\bottomrule
\end{tabular*}
\end{table*}

\subsection{T2: World-Model Results}
\label{app:acwm-results}
Prediction and scoring-input configurations are given in \suppref{app:t2-implementation}.

\Cref{tab:acwm-full} reports video quality, feature consistency, and two EE pose errors. EE capability profiles pool valid arm--frames; other metrics retain the aggregation rules in \cref{tab:video-quality}.
\begin{table*}[!tp]
\centering\footnotesize
\setlength{\tabcolsep}{3pt}
\caption{\textbf{Offline ACWM prediction measurements.} Each of the five models has 600 scored cases. PSNR/SSIM pool future frames; M-MSE pools weighted pixel errors; Smooth./Subject average per-case scores; JEPA uses 526 source identities (\suppref{app:acwm-results}). EE errors use 238,926 valid arm--frames. Best values are bold per metric.}
\label{tab:acwm-full}
\begin{tabular*}{\textwidth}{@{\extracolsep{\fill}}lrrrrrrrr@{}}
\toprule
 & \multicolumn{4}{c}{\textbf{Video quality}} & \multicolumn{2}{c}{\textbf{Feature consistency}} & \multicolumn{2}{c}{\textbf{Action following}} \\
\cmidrule(lr){2-5}\cmidrule(lr){6-7}\cmidrule(lr){8-9}
 & PSNR & SSIM & M-MSE & Smooth. & JEPA sim. & Subject & EE pos. & EE rot. \\
Model & dB $\uparrow$ & $\uparrow$ & $\downarrow$ & $\uparrow$ & $\uparrow$ & $\uparrow$ & mm $\downarrow$ & deg $\downarrow$ \\
\midrule
Motus & 18.03 & 0.762 & 0.0789 & 1.581 & 0.409 & 0.570 & 97.35 & 28.16 \\
Ctrl-World & 21.33 & 0.775 & 0.0315 & 1.711 & 0.282 & \textbf{0.623} & 15.75 & 9.08 \\
LingBot-VA & 23.67 & 0.839 & 0.0226 & 1.667 & \textbf{0.656} & 0.618 & 13.54 & 7.39 \\
Pelican-Sim & \textbf{24.25} & \textbf{0.864} & \textbf{0.0146} & 1.630 & 0.348 & 0.621 & \textbf{8.17} & \textbf{6.50} \\
IRASim & 20.78 & 0.742 & 0.0357 & \textbf{1.892} & 0.088 & 0.602 & 21.36 & 12.57 \\
\bottomrule
\end{tabular*}
\end{table*}

\paragraph{Feature-distribution aggregation.}
For JEPA similarity, the 600 cases are grouped by the evaluation index's original episode identity, yielding 526 source groups. We select the lexicographically first case per group, identically for all models, and aggregate the saved feature vectors. Within ID, visual, semantic, behavioral, and recovery conditions, the source-group counts are 120, 110, 72, 120, and 111. Cases that share a source episode contribute one feature vector; other metrics retain their 600-case aggregation.

\paragraph{Condition profiles and reader sensitivity.}
\Cref{tab:acwm-conditions,tab:acwm-ee-conditions} report each model's absolute ID error and the changes under the other conditions, in the original metric units. Each condition uses 120 cases per model with its actual pixel or arm-frame denominators. Recovery scores measure prediction of the recorded continuation. Task-matched relative responses for the cross-track comparison are analyzed in \suppref{app:cross-track}.
\begin{table}[!tp]
\centering\footnotesize
\setlength{\tabcolsep}{1.7pt}
\caption{\textbf{ACWM M-MSE changes relative to ID.} ID reports absolute error; the other columns show condition minus ID. Positive changes indicate increased error. Each condition contains 120 cases per model.}
\label{tab:acwm-conditions}
\begin{tabular*}{\linewidth}{@{\extracolsep{\fill}}lrrrrr@{}}
\toprule
 & ID & \multicolumn{4}{c}{Change from ID} \\
\cmidrule(lr){3-6}
Model & Absolute & V-OOD & S-OOD & B-OOD & REC \\
\midrule
Motus & 0.0707 & $+0.0192$ & $+0.0045$ & $+0.0048$ & $+0.0117$ \\
Ctrl-World & 0.0235 & $+0.0387$ & $-0.0007$ & $+0.0021$ & $-0.0011$ \\
LingBot-VA & 0.0171 & $+0.0272$ & $-0.0013$ & $+0.0013$ & $0.0000$ \\
Pelican-Sim & 0.0137 & $+0.0082$ & $-0.0013$ & $-0.0002$ & $-0.0024$ \\
IRASim & 0.0280 & $+0.0340$ & $-0.0007$ & $+0.0032$ & $+0.0014$ \\
\bottomrule
\end{tabular*}
\end{table}

\begin{table}[!tp]
\centering\footnotesize
\setlength{\tabcolsep}{1.7pt}
\caption{\textbf{ACWM EE-position error changes relative to ID.} Values are in mm. ID reports absolute error; the other columns show condition minus ID. Positive changes indicate increased error. Each condition contains 120 cases per model.}
\label{tab:acwm-ee-conditions}
\begin{tabular*}{\linewidth}{@{\extracolsep{\fill}}lrrrrr@{}}
\toprule
 & ID & \multicolumn{4}{c}{Change from ID} \\
\cmidrule(lr){3-6}
Model & Absolute & V-OOD & S-OOD & B-OOD & REC \\
\midrule
Motus & 89.12 & $+5.99$ & $+7.13$ & $+6.32$ & $+20.19$ \\
Ctrl-World & 12.00 & $+18.30$ & $-0.24$ & $+0.36$ & $-0.10$ \\
LingBot-VA & 9.55 & $+17.10$ & $-0.04$ & $+0.41$ & $+2.00$ \\
Pelican-Sim & 7.24 & $+5.41$ & $-0.15$ & $+0.13$ & $-0.79$ \\
IRASim & 16.03 & $+23.62$ & $-0.18$ & $+0.40$ & $+2.13$ \\
\bottomrule
\end{tabular*}
\end{table}

EE errors depend on AnyPos pose readouts from both predicted and reference videos. Reference-video validation finds that readout quality varies across tasks, with 19 of the 24 tasks meeting the reader criteria (\suppref{app:reader-checks}). To check whether the full-suite model ordering depends on the other five tasks, \cref{tab:acwm-reader-sensitivity} repeats the comparison on these 19 tasks (475 cases per model). The ordering of all five ACWMs is unchanged for both position and rotation errors.
\begin{table}[!tp]
\centering\small
\setlength{\tabcolsep}{2.5pt}
\caption{\textbf{Pose-error comparison across task sets.} All includes 24 tasks (600 cases per model); Validated includes the 19 tasks that pass reference-video reader validation (475 cases). Values are pooled AnyPos errors. Model ordering is unchanged for both metrics.}
\label{tab:acwm-reader-sensitivity}
\begin{tabular*}{\linewidth}{@{\extracolsep{\fill}}lrrrr@{}}
\toprule
 & \multicolumn{2}{c}{EE position (mm) $\downarrow$} & \multicolumn{2}{c}{EE rotation (deg) $\downarrow$} \\
\cmidrule(lr){2-3}\cmidrule(lr){4-5}
Model & All & Validated & All & Validated \\
\midrule
Motus & 97.35 & 96.77 & 28.16 & 28.38 \\
Ctrl-World & 15.75 & 15.71 & 9.08 & 9.02 \\
LingBot-VA & 13.54 & 13.51 & 7.39 & 7.34 \\
Pelican-Sim & 8.17 & 8.02 & 6.50 & 6.37 \\
IRASim & 21.36 & 20.61 & 12.57 & 11.17 \\
\bottomrule
\end{tabular*}
\end{table}

\subsection{Execution and Capability Profiles}
\label{app:execution-results}
\Cref{tab:metrics} collects overall TSR and Subtask progress, T1 VQA, and the interaction and motion components of T3 and the hybrid agent. Interaction $I$ averages grasp establishment and normal release; motion $K$ averages normalized SPARC and RMS-jerk quality (\suppref{app:t3-score-details}). Hybrid configurations form a separate block; their question subgroups and recovery progress appear in \cref{tab:reference-qa,tab:reference-diagnostics}.
\begin{table*}[!tp]
\centering\footnotesize
\setlength{\tabcolsep}{2.2pt}
\caption{\textbf{Overall execution, understanding, and process measurements.} All values use a 0--100 scale. Interaction $I$ and motion $K$ are defined in \suppref{app:t3-score-details}. Hybrid configurations are grouped separately.}
\label{tab:metrics}
\begin{minipage}[t]{.49\textwidth}
\vspace{0pt}\centering
\begin{tabular*}{\linewidth}{@{\extracolsep{\fill}}lrrr@{}}
\toprule
\multicolumn{4}{@{}l}{\textit{T1: VLM agents}} \\
Model / system & TSR & Subtask & VQA \\
\midrule
GPT-6.1 Sol & 26.33 & 34.50 & 71.43 \\
DeepSeek-V4.1 Flash & 13.83 & 20.86 & 65.86 \\
MiniMax-M3.1 Flash & 10.33 & 17.63 & 57.06 \\
GLM-5.3 Flash & 9.17 & 15.39 & 58.83 \\
GPT-6 Luna & 8.83 & 10.40 & 58.46 \\
\bottomrule
\end{tabular*}

\vspace{6pt}
\begin{tabular*}{\linewidth}{@{\extracolsep{\fill}}lrrrr@{}}
\toprule
\multicolumn{5}{@{}l}{\textit{Hybrid agent (PyRUA-Lean harness)}} \\
Configuration & TSR & Subtask & \shortstack{Interaction\\$I$} & \shortstack{Motion\\$K$} \\
\midrule
Without forecasting & 30.33 & 34.28 & 69.80 & 35.42 \\
With forecasting & 31.67 & 36.04 & 72.89 & 35.82 \\
\bottomrule
\end{tabular*}
\end{minipage}\hfill
\begin{minipage}[t]{.49\textwidth}
\vspace{0pt}\centering
\begin{tabular*}{\linewidth}{@{\extracolsep{\fill}}lrrrr@{}}
\toprule
\multicolumn{5}{@{}l}{\textit{T3: Simulation policies}} \\
Model & TSR & Subtask & \shortstack{Interaction\\$I$} & \shortstack{Motion\\$K$} \\
\midrule
G0.5 & 20.67 & 26.21 & 62.43 & 52.36 \\
HyVLA & 9.00 & 12.95 & 55.82 & 49.98 \\
X-VLA & 6.33 & 10.31 & 51.04 & 49.01 \\
$\pi_{0.5}$ & 9.33 & 13.94 & 52.27 & 51.89 \\
OpenDM & 11.33 & 16.10 & 51.16 & 46.77 \\
OpenWAM & 24.83 & 29.29 & 65.58 & 51.65 \\
Fast-WAM & 10.67 & 15.37 & 52.01 & 54.03 \\
\bottomrule
\end{tabular*}
\end{minipage}
\end{table*}

\Cref{tab:policy-subtask-tags} breaks down Subtask progress by the six capability tags, complementing the TSR and composite Score profiles in the main table. Overall averages unique tasks. The hybrid rows compare the configurations without and with forecasting.
\begin{table*}[!tp]
\centering\small
\setlength{\tabcolsep}{3.2pt}
\caption{\textbf{Subtask progress by capability tag (\%).} Overall aggregates unique tasks.}
\label{tab:policy-subtask-tags}
\begin{tabular*}{\textwidth}{@{\extracolsep{\fill}}lrrrrrrr@{}}
\toprule
Model / system & G & R & F & P & S & M & Overall \\
\midrule
\multicolumn{8}{@{}l}{\textit{T1: VLM agents}} \\
GPT-6.1 Sol & 36.94 & 30.12 & 31.32 & 19.88 & 27.64 & 33.93 & 34.50 \\
DeepSeek-V4.1 Flash & 21.75 & 13.20 & 24.12 & 9.83 & 14.25 & 13.97 & 20.86 \\
MiniMax-M3.1 Flash & 19.51 & 11.77 & 20.54 & 8.05 & 10.68 & 11.91 & 17.63 \\
GLM-5.3 Flash & 18.43 & 8.99 & 18.12 & 6.49 & 8.53 & 12.24 & 15.39 \\
GPT-6 Luna & 16.73 & 3.38 & 13.39 & 3.39 & 2.59 & 10.59 & 10.40 \\
\midrule
\multicolumn{8}{@{}l}{\textit{T3: Simulation policies}} \\
G0.5 & 22.74 & 28.63 & 21.52 & 9.30 & 18.00 & 24.65 & 26.21 \\
HyVLA & 14.79 & 10.99 & 13.42 & 5.41 & 7.66 & 11.57 & 12.95 \\
X-VLA & 9.06 & 10.87 & 9.62 & 5.76 & 7.57 & 10.48 & 10.31 \\
$\pi_{0.5}$ & 12.41 & 13.73 & 12.36 & 5.67 & 9.25 & 12.62 & 13.94 \\
OpenDM & 17.16 & 17.44 & 10.64 & 7.50 & 7.71 & 15.21 & 16.10 \\
OpenWAM & 23.76 & 33.55 & 24.34 & 16.83 & 17.60 & 32.33 & 29.29 \\
Fast-WAM & 15.76 & 13.96 & 13.02 & 6.48 & 7.65 & 15.70 & 15.37 \\
\midrule
\multicolumn{8}{@{}l}{\textit{Hybrid agent (PyRUA-Lean harness)}} \\
Without forecasting & 53.47 & 34.11 & 21.82 & 21.07 & 25.26 & 32.93 & 34.28 \\
With forecasting & 55.38 & 37.66 & 21.68 & 20.62 & 27.89 & 37.05 & 36.04 \\
\bottomrule
\end{tabular*}
\end{table*}

\Cref{fig:capability-tsr-radar} visualizes the T1 and T3 baselines' TSR profiles across the same six tags. Each curve represents one baseline, and the two panels use a common percentage scale.
\begin{figure*}[!tp]
  \centering
  \includegraphics[width=\textwidth]{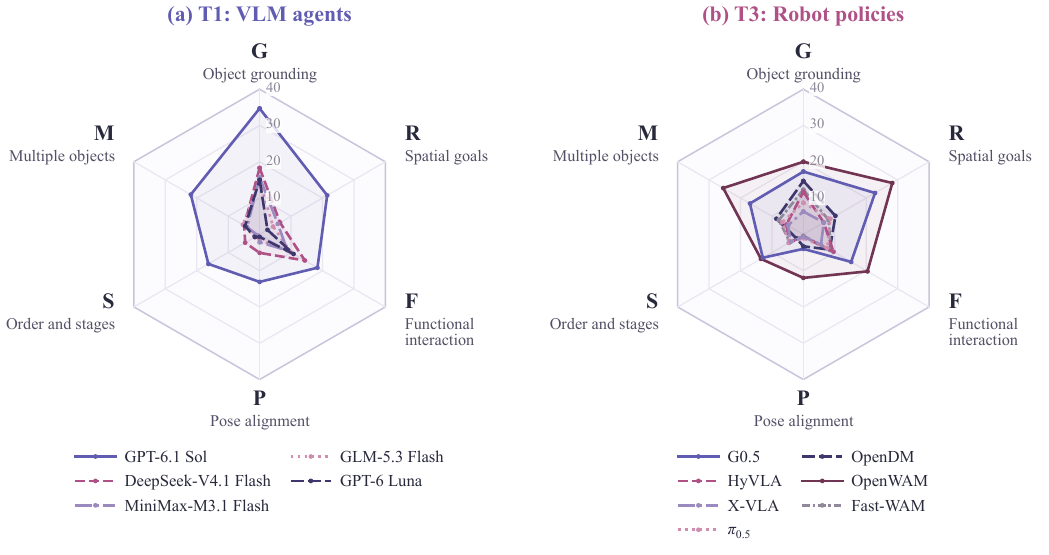}
  \caption{\textbf{Task-success profiles by capability tag.} Each curve represents one baseline. Both panels use a linear TSR scale from 0 to 40\%. Values reproduce \cref{tab:capabilities}.}
  \label{fig:capability-tsr-radar}
\end{figure*}

\subsection{Cross-Track Comparisons}
\label{app:cross-track}
\paragraph{Task--condition panel.}
The 600 shared cases comprise 24 tasks, five conditions per task, and five cases per task--condition group. We summarize results in these 120 groups. Track means weight the five T1 VLM agents, five T2 ACWMs, and seven T3 robot policies equally within their respective tracks. Hybrid-agent results with and without forecasting appear separately in \cref{tab:axes} and \suppref{app:paired-terminal}.

\paragraph{Task profiles and track differences.}
We compare T1 and T3 success on each shared task to identify task-specific strengths behind their aggregate scores. Let $s_{m,t,c}$ be model $m$'s mean success over all cases of task $t$ and condition $c$. For track $f$ with model set $\mathcal M_f$, its group mean is $s_{f,t,c}=\frac{1}{|\mathcal M_f|}\sum_{m\in\mathcal M_f}s_{m,t,c}$, with five T1 agents or seven T3 policies. A task profile averages these means over the five conditions $\mathcal C_t$:
\begin{equation}
 p_{f,t}=\frac{1}{|\mathcal C_t|}\sum_{c\in\mathcal C_t}s_{f,t,c},
 \qquad D_t=100(p_{\mathrm{T1},t}-p_{\mathrm{T3},t}).
\end{equation}
Models and conditions receive equal weight. \Cref{fig:cross-track-tasks} displays all 24 task profiles and their T1--T3 differences. The six task-advantage directions highlighted in \cref{fig:cross-track} persist after omitting any one T1 or T3 baseline, and for every five-policy subset of the seven T3 models with T1 fixed. Beyond those six tasks, T1 leads by 6.40\,pp on conveyor matching, 5.37\,pp on mirroring a layout, and 11.09\,pp on placement between references. The placement advantage remains positive under every single-model omission.

Across the five T1 VLM agents and seven T3 robot policies, no baseline succeeds on Play Stacking Toy, Press By Number, Push T, or Store Tools In Toolbox. Hold Button Until Cue has only one successful T3 case, yielding a task mean of 0.57\%.

\begin{figure*}[!tp]
\centering
\includegraphics[width=.88\textwidth]{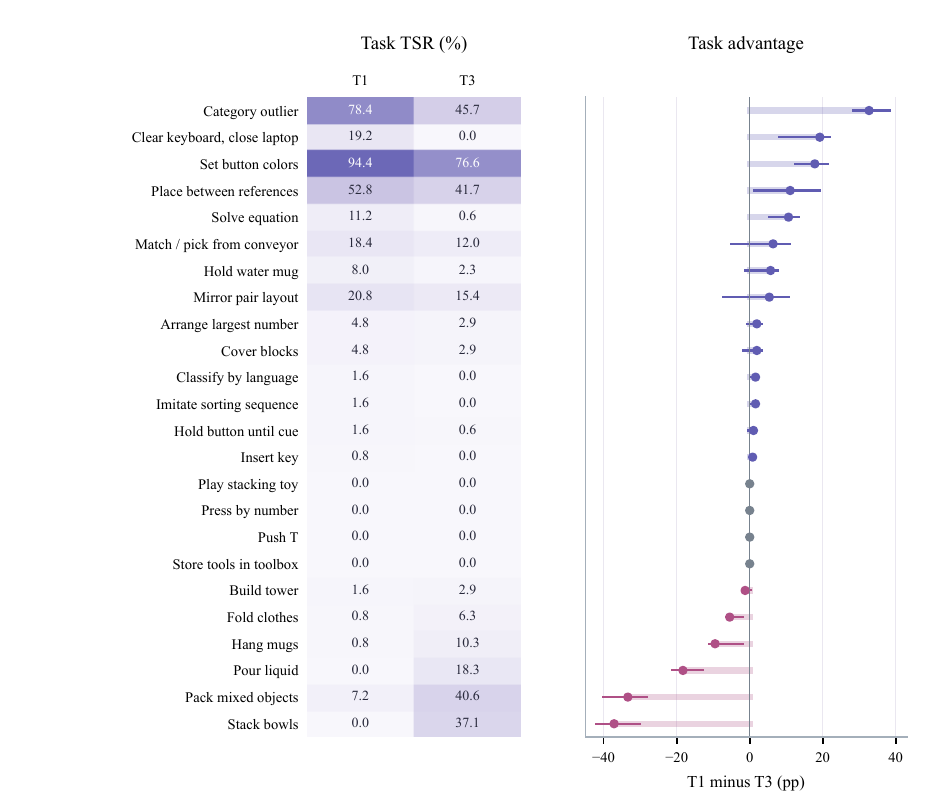}
\caption{\textbf{Complete cross-track task profiles.} Left: complete-task success rates of five T1 VLM agents and seven T3 policies, with equal model and within-task condition weights. Right: T1 minus T3; short lines span the differences obtained by omitting one baseline at a time. Tasks are sorted by the track difference.}
\label{fig:cross-track-tasks}
\end{figure*}

\paragraph{Responses relative to ID.}
For a condition $c$, let $\mathcal T_c$ be the tasks with ID and condition-$c$ results. The T1/T3 execution response, in percentage points, is
\begin{equation}
 \Delta_{f,c}=\frac{100}{|\mathcal T_c|}
 \sum_{t\in\mathcal T_c}(s_{f,t,c}-s_{f,t,\mathrm{ID}}).
\end{equation}
For T2, \cref{tab:acwm-conditions,tab:acwm-ee-conditions} give individual-model error changes in the original units. Here we summarize relative responses on matched tasks for comparison across tracks. Let $e_{m,t,c}$ be the mean video error over the five cases for model $m$, task $t$, and condition $c$. We form the condition-to-ID ratio for each model and task, then take its geometric mean:
\begin{equation}
 R_c=\exp\!\left[\frac{1}{5|\mathcal T_c|}
 \sum_{m\in\mathrm{T2}}\sum_{t\in\mathcal T_c}
 \log\frac{e_{m,t,c}}{e_{m,t,\mathrm{ID}}}\right].
\end{equation}
Ratios above one indicate increased prediction error. We compute the ratio separately for EE position error and M-MSE, weighting models and tasks equally, as shown in \cref{fig:condition-responses}(b). For REC, the ratios are 1.26 ($95\%$ CI $[1.11,1.46]$) and 1.28 ($[1.11,1.49]$), respectively.

\paragraph{Intervals and sensitivity.}
We obtain 95\% percentile intervals from 10,000 task-bootstrap resamples, retaining each task's matched model and condition measurements. For T2, we resample the mean log ratio and exponentiate the interval endpoints.

Visual responses are $0.00$\,pp for T1 ($[-1.67,1.50]$) and $-6.19$\,pp for T3 ($[-10.00,-2.74]$); their paired contrast, T3 minus T1, is $-6.19$\,pp ($[-10.17,-2.71]$). T2's visual EE ratio is 2.26 ($[1.95,2.61]$), and its M-MSE ratio is 2.73 ($[2.16,3.50]$).

As a floor-effect check, restricting each execution family to its ID-nonzero tasks gives visual changes of $-0.44$ points for T1 (nine tasks) and $-9.90$ for T3 (15 tasks).

T1 changes by $+3.33$\,pp under semantic variation ($[0.17,7.50]$) and $+6.33$\,pp under REC ($[1.67,11.50]$). T3 changes by $-4.05$\,pp under REC ($[-12.62,3.10]$), with individual responses shown in \cref{fig:cross-track-models}. Behavioral-response intervals span zero for both tracks. Comparing the two tracks' responses, the REC contrast (T3 minus T1) is $-10.38$\,pp ($[-20.86,-0.45]$); the semantic and behavioral contrasts have intervals spanning zero.

\begin{figure*}[!tp]
\centering
\includegraphics[width=\textwidth]{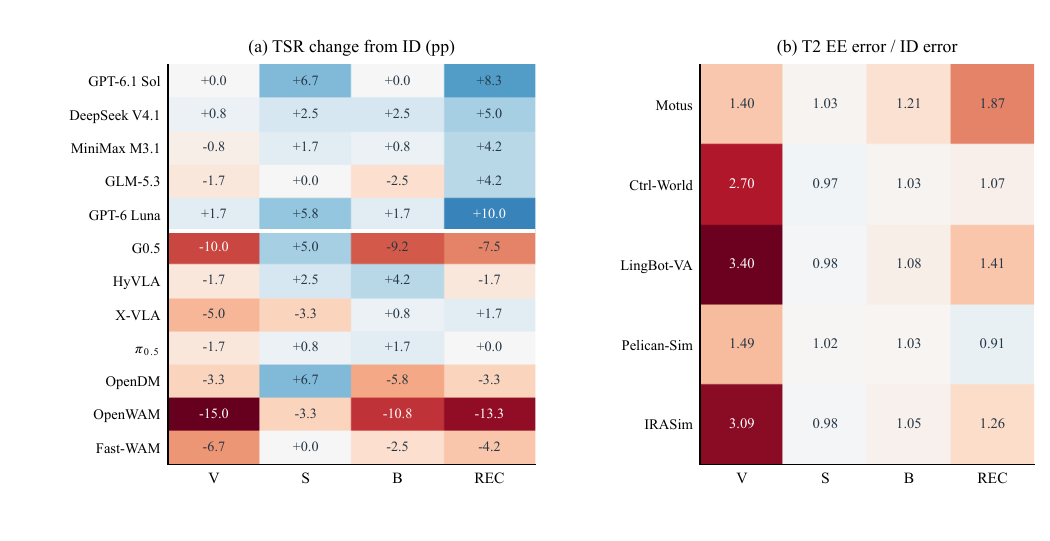}
\caption{\textbf{Individual-model condition responses.} (a) Success-rate changes from ID for the five T1 agents (top) and seven T3 policies (bottom), in percentage points. (b) Geometric mean T2 EE-error ratios to ID. Red indicates lower success or higher error; blue indicates higher success or lower error. Panel (a) uses percentage points and panel (b) error ratios. V/S/B denote the three OOD axes; REC denotes recovery. Absolute execution scores appear in \cref{tab:axes}.}
\label{fig:cross-track-models}
\end{figure*}

\begin{table*}[!tp]
\centering\small
\setlength{\tabcolsep}{3.2pt}
\caption{\textbf{Execution success by evaluation condition.} TSR (\%) is averaged over tasks in each condition. ID$-$OOD is ID minus the mean of V-OOD, S-OOD, and B-OOD, in percentage points. Hybrid configurations are grouped separately.}
\label{tab:axes}
\begin{tabular*}{\textwidth}{@{\extracolsep{\fill}}lrrrrrr@{}}
\toprule
Model / system & ID & V-OOD & S-OOD & B-OOD & Recovery & ID$-$OOD (pp) \\
\midrule
\multicolumn{7}{@{}l}{\textit{T1: VLM agents}} \\
GPT-6.1 Sol & 23.33 & 23.33 & 30.00 & 23.33 & 31.67 & -2.22 \\
DeepSeek-V4.1 Flash & 11.67 & 12.50 & 14.17 & 14.17 & 16.67 & -1.94 \\
MiniMax-M3.1 Flash & 9.17 & 8.33 & 10.83 & 10.00 & 13.33 & -0.56 \\
GLM-5.3 Flash & 9.17 & 7.50 & 9.17 & 6.67 & 13.33 & 1.39 \\
GPT-6 Luna & 5.00 & 6.67 & 10.83 & 6.67 & 15.00 & -3.06 \\
\midrule
\multicolumn{7}{@{}l}{\textit{T3: Simulation policies}} \\
G0.5 & 25.00 & 15.00 & 30.00 & 15.83 & 17.50 & 4.72 \\
HyVLA & 8.33 & 6.67 & 10.83 & 12.50 & 6.67 & -1.67 \\
X-VLA & 7.50 & 2.50 & 4.17 & 8.33 & 9.17 & 2.50 \\
$\pi_{0.5}$ & 9.17 & 7.50 & 10.00 & 10.83 & 9.17 & -0.28 \\
OpenDM & 12.50 & 9.17 & 19.17 & 6.67 & 9.17 & 0.83 \\
OpenWAM & 33.33 & 18.33 & 30.00 & 22.50 & 20.00 & 9.72 \\
Fast-WAM & 13.33 & 6.67 & 13.33 & 10.83 & 9.17 & 3.06 \\
\midrule
\multicolumn{7}{@{}l}{\textit{Hybrid agent (PyRUA-Lean harness)}} \\
Without forecasting & 31.67 & 20.00 & 34.17 & 31.67 & 34.17 & 3.06 \\
With forecasting & 33.33 & 22.50 & 33.33 & 33.33 & 35.83 & 3.61 \\
\bottomrule
\end{tabular*}
\end{table*}

\subsection{T3: Policy Process Diagnostics}
\label{app:t3-diagnostics}
We first describe policy execution through target selection, manipulation, stage progress, and motion measurements. We then examine how these processes change across conditions and how they relate to task completion at the episode and model levels.

\paragraph{Process profiles and analysis scope.}
\Cref{tab:t3-condition-diagnostics}(a,b) reports all seven policies. Event ratios pool eligible counts within each task--condition cell; episode-valued measurements are averaged within the cell, and eligible tasks receive equal weight. Metric definitions and eligibility are given in \suppref{app:t3-process-metrics}. The matched condition responses and adjusted episode associations use G0.5, HyVLA, X-VLA, $\pi_{0.5}$, and OpenDM.

\Cref{tab:t3-condition-diagnostics}(a) separates final outcomes, target selection, manipulation and stage transitions, and registered-subgoal attainment. On ID cases, first-target selection is 82.6--89.1\% across the seven policies, while TSR ranges from 7.5\% to 33.3\%. Correct initial object choice is therefore common even when subsequent manipulation remains difficult. Final-goal retention measures whether an attained final goal remains active at termination; LSO and LSE report the fractions of registered subgoals attained at least once and active at termination, respectively.

\Cref{tab:t3-motion-diagnostics}(b) separates executed-trajectory measurements from success-conditional time and efficiency. Across policies, grasp stability and trajectory smoothness respond differently to visual shifts, indicating that contact reliability and motion quality capture distinct aspects of execution. SET and reference-relative efficiencies follow the condition-specific start times and matched segments defined in \suppref{app:t3-process-metrics}.
\begin{table*}[!tp]
\centering\small
\setlength{\tabcolsep}{3pt}
\renewcommand{\arraystretch}{1.04}
\caption{\textbf{Condition-wise policy diagnostics. (a) Interaction and progress.} Percentages, with eligible tasks equally weighted. FTS/ATS: first/all target selection; GS/DR: grasp stability/drop rate; ST: stage-transition accuracy; LSO/LSE: local success once/at end; GR: final-goal retention (\suppref{app:t3-process-metrics}). Shading marks ID; bold marks the highest TSR, Subtask, and GS within each condition. Matched changes use the common panels in \cref{tab:t3-condition-changes}.}
\label{tab:t3-condition-diagnostics}
\begin{tabular*}{\textwidth}{@{\extracolsep{\fill}}llrrrrrrrrrr@{}}
\toprule
 & & \multicolumn{2}{c}{\textbf{Task outcomes}} & \multicolumn{2}{c}{\textbf{Target selection}} & \multicolumn{3}{c}{\textbf{Manipulation / stages}} & \multicolumn{3}{c}{\textbf{Subgoal attainment}} \\
\cmidrule(lr){3-4}\cmidrule(lr){5-6}\cmidrule(lr){7-9}\cmidrule(lr){10-12}
Policy & Condition & TSR$\uparrow$ & Subtask$\uparrow$ & FTS$\uparrow$ & ATS$\uparrow$ & GS$\uparrow$ & DR$\downarrow$ & ST$\uparrow$ & LSO$\uparrow$ & LSE$\uparrow$ & GR$\uparrow$ \\
\midrule
\rowcolor{black!4} \textbf{G0.5} & ID & 25.00 & 29.54 & 87.50 & 92.59 & 59.64 & 31.87 & 67.56 & 41.97 & 39.11 & 97.78 \\
 & V-OOD & 15.00 & 21.08 & 88.26 & 92.97 & 43.38 & 44.96 & 63.10 & 36.25 & 32.94 & 93.75 \\
 & S-OOD & \textbf{30.00} & \textbf{35.87} & 88.12 & 93.30 & 59.11 & 19.21 & 72.27 & 44.97 & 42.78 & 97.50 \\
 & B-OOD & 15.83 & 21.99 & 86.52 & 89.34 & 60.95 & 20.45 & 70.73 & 29.00 & 28.49 & 100.00 \\
 & REC & 17.50 & 22.58 & 66.96 & 77.22 & \textbf{49.24} & 31.50 & 57.11 & 34.73 & 33.30 & 100.00 \\
\midrule
\rowcolor{black!4} \textbf{HyVLA} & ID & 8.33 & 11.12 & 82.61 & 89.64 & 46.35 & 35.44 & 66.48 & 22.79 & 15.49 & 72.00 \\
 & V-OOD & 6.67 & 8.58 & 77.50 & 85.31 & 41.03 & 30.92 & 47.08 & 19.71 & 13.33 & 73.33 \\
 & S-OOD & 10.83 & 13.79 & 81.67 & 89.57 & 43.49 & 41.67 & 56.18 & 21.40 & 14.44 & 47.50 \\
 & B-OOD & 12.50 & 18.03 & 75.00 & 86.81 & 49.31 & 31.63 & 56.12 & 24.52 & 22.62 & 100.00 \\
 & REC & 6.67 & 13.21 & 69.71 & 76.41 & 45.80 & 28.13 & 53.28 & 25.92 & 23.16 & 100.00 \\
\midrule
\rowcolor{black!4} \textbf{X-VLA} & ID & 7.50 & 11.42 & 84.93 & 90.03 & 43.78 & 38.31 & 61.51 & 25.11 & 17.81 & 87.78 \\
 & V-OOD & 2.50 & 4.42 & 84.24 & 85.26 & 31.66 & 42.41 & 58.33 & 13.25 & 10.40 & 88.89 \\
 & S-OOD & 4.17 & 6.25 & 84.17 & 91.33 & 41.10 & 37.27 & 25.87 & 18.87 & 11.89 & 75.00 \\
 & B-OOD & 8.33 & 14.49 & 81.25 & 82.43 & 44.01 & 28.86 & 71.03 & 21.98 & 16.90 & 90.00 \\
 & REC & 9.17 & 14.96 & 75.65 & 88.52 & 32.73 & 36.00 & 50.68 & 28.94 & 26.32 & 100.00 \\
\midrule
\rowcolor{black!4} \textbf{$\pi_{0.5}$} & ID & 9.17 & 12.67 & 87.08 & 89.57 & 41.19 & 47.30 & 69.83 & 24.40 & 21.70 & 90.28 \\
 & V-OOD & 7.50 & 11.67 & 80.00 & 88.63 & 35.83 & 25.29 & 65.83 & 25.08 & 21.11 & 90.28 \\
 & S-OOD & 10.00 & 13.88 & 82.22 & 89.97 & 39.93 & 31.74 & 48.38 & 24.65 & 19.86 & 88.33 \\
 & B-OOD & 10.83 & 16.40 & 81.04 & 83.09 & 43.34 & 32.18 & 51.29 & 26.43 & 23.10 & 96.00 \\
 & REC & 9.17 & 15.08 & 71.01 & 82.11 & 30.72 & 31.83 & 54.07 & 29.10 & 26.48 & 100.00 \\
\midrule
\rowcolor{black!4} \textbf{OpenDM} & ID & 12.50 & 16.54 & 87.50 & 93.06 & 50.59 & 46.28 & 69.50 & 27.89 & 26.11 & 100.00 \\
 & V-OOD & 9.17 & 11.38 & 85.23 & 90.26 & 38.02 & 45.33 & 74.52 & 20.24 & 17.70 & 88.89 \\
 & S-OOD & 19.17 & 24.92 & 88.64 & 90.12 & 50.17 & 38.88 & 64.03 & 39.92 & 30.67 & 85.71 \\
 & B-OOD & 6.67 & 12.61 & 86.67 & 92.66 & 39.54 & 46.61 & 55.68 & 19.21 & 17.62 & 100.00 \\
 & REC & 9.17 & 15.04 & 66.21 & 78.03 & 45.34 & 34.97 & 69.51 & 28.54 & 25.84 & 100.00 \\
\midrule
\rowcolor{black!4} \textbf{OpenWAM} & ID & \textbf{33.33} & \textbf{37.83} & 86.23 & 93.84 & \textbf{71.29} & 25.29 & 75.21 & 50.56 & 46.83 & 98.33 \\
 & V-OOD & \textbf{18.33} & \textbf{22.79} & 86.52 & 89.69 & \textbf{45.11} & 36.17 & 65.09 & 35.40 & 32.94 & 97.78 \\
 & S-OOD & \textbf{30.00} & 33.33 & 91.67 & 95.08 & \textbf{67.79} & 25.34 & 70.61 & 40.97 & 40.08 & 100.00 \\
 & B-OOD & \textbf{22.50} & \textbf{27.82} & 80.87 & 82.94 & \textbf{62.02} & 17.05 & 59.74 & 33.95 & 32.22 & 100.00 \\
 & REC & \textbf{20.00} & \textbf{24.67} & 71.67 & 81.36 & 48.67 & 35.25 & 63.75 & 35.71 & 33.27 & 100.00 \\
\midrule
\rowcolor{black!4} \textbf{Fast-WAM} & ID & 13.33 & 18.71 & 89.13 & 91.61 & 44.39 & 24.79 & 63.40 & 29.68 & 24.84 & 96.67 \\
 & V-OOD & 6.67 & 9.50 & 90.91 & 89.03 & 19.69 & 16.37 & 64.29 & 19.05 & 17.38 & 100.00 \\
 & S-OOD & 13.33 & 15.79 & 94.17 & 90.23 & 34.37 & 43.78 & 73.94 & 24.13 & 22.06 & 96.67 \\
 & B-OOD & 10.83 & 17.49 & 81.16 & 84.90 & 45.17 & 28.05 & 53.17 & 28.02 & 24.68 & 90.00 \\
 & REC & 9.17 & 15.38 & 70.65 & 80.93 & 28.03 & 38.57 & 43.24 & 29.33 & 25.94 & 75.00 \\
\bottomrule
\end{tabular*}
\end{table*}

\begin{table*}[!tp]
\ContinuedFloat
\centering\small
\setlength{\tabcolsep}{4pt}
\renewcommand{\arraystretch}{1.04}
\caption{\textbf{Condition-wise policy diagnostics (continued). (b) Motion and efficiency.} Episode values are averaged within tasks, then eligible tasks receive equal weight. Trajectory measurements are grouped separately from successful-execution time and efficiency. SET and matched-reference efficiencies follow the condition-specific definitions in \suppref{app:t3-process-metrics}. Shading marks ID; bold marks the highest SPARC within each condition.}
\label{tab:t3-motion-diagnostics}
\begin{tabular*}{\textwidth}{@{\extracolsep{\fill}}llrrrrrr@{}}
\toprule
 & & \multicolumn{3}{c}{\textbf{Executed trajectories}} & \multicolumn{3}{c}{\textbf{Successful executions}} \\
\cmidrule(lr){3-5}\cmidrule(lr){6-8}
Policy & Condition & SPARC$\uparrow$ & Path length & EE displacement & SET$\downarrow$ & Path eff.$\uparrow$ & Time eff.$\uparrow$ \\
 & & & (m) & (m) & (s) & & \\
\midrule
\rowcolor{black!4} \textbf{G0.5} & ID & -4.06 & 4.47 & 0.115 & 14.37 & 0.93 & 0.98 \\
 & V-OOD & -4.21 & 4.54 & 0.117 & 15.29 & 0.88 & 0.92 \\
 & S-OOD & -4.02 & 4.25 & 0.107 & 13.34 & 0.97 & 1.00 \\
 & B-OOD & -4.24 & 4.83 & 0.113 & 14.95 & 0.92 & 0.95 \\
 & REC & -4.10 & 4.04 & 0.117 & 10.44 & 0.88 & 0.92 \\
\midrule
\rowcolor{black!4} \textbf{HyVLA} & ID & -4.58 & 4.74 & 0.132 & 17.38 & 0.92 & 0.94 \\
 & V-OOD & -4.62 & 4.41 & 0.136 & 19.38 & 0.75 & 0.73 \\
 & S-OOD & -4.58 & 4.66 & 0.135 & 13.20 & 0.79 & 0.80 \\
 & B-OOD & -4.89 & 4.76 & 0.128 & 15.19 & 0.82 & 0.92 \\
 & REC & -4.53 & 4.01 & 0.158 & 9.94 & 1.00 & 1.00 \\
\midrule
\rowcolor{black!4} \textbf{X-VLA} & ID & -4.83 & 4.00 & 0.136 & 17.28 & 0.82 & 0.83 \\
 & V-OOD & -4.87 & 3.59 & 0.132 & 24.52 & 0.61 & 0.69 \\
 & S-OOD & -4.82 & 3.85 & 0.132 & 8.79 & 0.75 & 0.72 \\
 & B-OOD & -4.95 & 3.97 & 0.126 & 21.55 & 0.88 & 0.85 \\
 & REC & -4.74 & 3.75 & 0.128 & 11.39 & 0.99 & 0.96 \\
\midrule
\rowcolor{black!4} \textbf{$\pi_{0.5}$} & ID & -4.21 & 4.83 & 0.136 & 15.87 & 0.76 & 0.79 \\
 & V-OOD & -4.29 & 4.69 & 0.137 & 14.64 & 0.84 & 0.88 \\
 & S-OOD & -4.30 & 4.73 & 0.129 & 17.40 & 0.73 & 0.72 \\
 & B-OOD & -4.34 & 5.01 & 0.122 & 20.36 & 0.85 & 0.88 \\
 & REC & -4.20 & 4.91 & 0.139 & 11.25 & 0.85 & 0.90 \\
\midrule
\rowcolor{black!4} \textbf{OpenDM} & ID & -4.65 & 4.05 & 0.136 & 10.78 & 0.86 & 0.90 \\
 & V-OOD & -4.93 & 4.14 & 0.133 & 9.42 & 0.90 & 0.97 \\
 & S-OOD & -4.68 & 4.20 & 0.123 & 14.94 & 0.90 & 0.95 \\
 & B-OOD & -4.91 & 4.50 & 0.137 & 12.76 & 0.85 & 0.88 \\
 & REC & -4.68 & 4.51 & 0.121 & 13.32 & 0.91 & 0.94 \\
\midrule
\rowcolor{black!4} \textbf{OpenWAM} & ID & -3.55 & 4.84 & 0.094 & 17.01 & 0.89 & 0.99 \\
 & V-OOD & \textbf{-3.59} & 5.10 & 0.106 & 14.75 & 0.87 & 0.96 \\
 & S-OOD & \textbf{-3.50} & 4.86 & 0.103 & 13.58 & 0.89 & 0.98 \\
 & B-OOD & \textbf{-3.67} & 5.12 & 0.103 & 17.19 & 0.94 & 0.98 \\
 & REC & \textbf{-3.65} & 4.64 & 0.102 & 12.02 & 0.84 & 0.98 \\
\midrule
\rowcolor{black!4} \textbf{Fast-WAM} & ID & \textbf{-3.54} & 4.10 & 0.130 & 15.95 & 0.87 & 0.93 \\
 & V-OOD & -3.94 & 3.35 & 0.112 & 10.21 & 0.88 & 0.91 \\
 & S-OOD & -3.64 & 3.98 & 0.134 & 18.54 & 0.77 & 0.79 \\
 & B-OOD & -3.72 & 4.33 & 0.125 & 21.10 & 0.87 & 0.82 \\
 & REC & -3.81 & 4.04 & 0.117 & 13.78 & 0.76 & 0.81 \\
\bottomrule
\end{tabular*}
\end{table*}

\begin{figure*}[!tp]
\centering
\includegraphics[width=\textwidth]{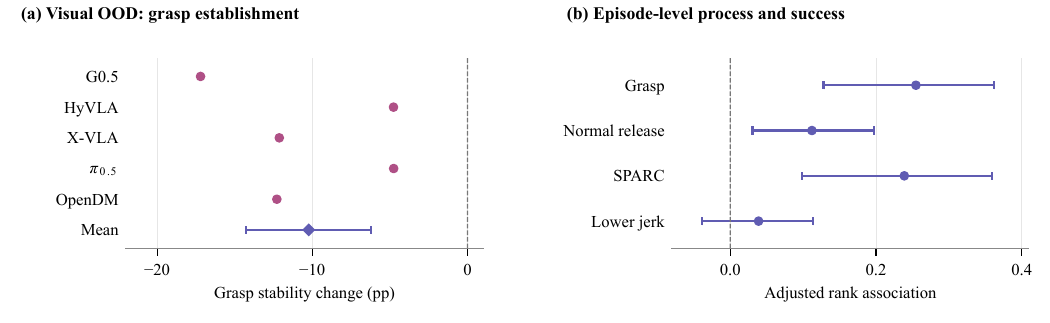}
\input{figures/t3_policy_correlations}
\caption{\textbf{Policy process changes and task completion.} (a) V-OOD grasp-establishment changes on matched eligible tasks; diamond: five-policy mean, bar: 95\% task-bootstrap interval. (b) Rank correlations with success after removing average case and model effects; bars: 95\% task-bootstrap intervals. Positive values indicate that higher metric ranks accompany success after adjustment. (c) Pearson correlations across seven policies ($n=7$), using one equally condition-averaged value per model and metric. Panel (b) compares episode-level measurements; panel (c) compares model means. Eligibility rules and calculations appear in \suppref{app:t3-diagnostics}.}
\label{fig:t3-process}
\label{fig:t3-policy-correlations}
\end{figure*}

\paragraph{Matched condition responses.}
For each response, we retain tasks with valid ID and shifted-condition measurements for all five policies. If $g_{m,t,c}$ is a task-level diagnostic for model $m$, task $t$, and condition $c$, the response is
\begin{equation}
 \Delta_c=\frac{100}{5|\mathcal T_c|}\sum_m\sum_{t\in\mathcal T_c}
 (g_{m,t,c}-g_{m,t,\mathrm{ID}}).
\end{equation}
We obtain 95\% intervals from 10,000 whole-task bootstrap resamples, keeping the model roster fixed. For ID versus V-OOD, the mean grasp-stability change is $-10.23$\,pp ($[-14.29,-6.20]$), with negative means for all five policies and on most matched tasks (\cref{fig:t3-process}(a)).

First-target selection has 22 common tasks for ID versus REC. Fold Clothes has no evaluable first-target selection in REC for any of the five policies; Solve Equation has none for HyVLA in ID or OpenDM in REC. All 24 tasks remain in the task-success evaluation. On the common panel, the mean change is $-15.50$\,pp ($[-26.88,-5.48]$), again negative for each model. First-target selection uses the eligible-target rule at the recorded start state. \Cref{tab:t3-condition-changes} gives the individual policy responses.
\begin{table}[!tp]
\centering\small
\caption{\textbf{Matched T3 process responses.} Changes from ID (pp), using each metric's common eligible task set across the five policies.}
\label{tab:t3-condition-changes}
\begin{tabular}{@{}lrr@{}}
\toprule
Policy & Grasp, V-OOD & First target, REC \\
\midrule
G0.5 & -17.20 & -20.91 \\
HyVLA & -4.77 & -10.08 \\
X-VLA & -12.12 & -7.88 \\
$\pi_{0.5}$ & -4.76 & -16.21 \\
OpenDM & -12.28 & -22.42 \\
\midrule
Mean & -10.23 & -15.50 \\
\bottomrule
\end{tabular}
\end{table}

\paragraph{Episode-level associations with success.}
We ask whether better process measurements accompany success after accounting for differences in average case difficulty and model performance. This analysis uses the 2,400 ID/OOD episodes, with each metric's eligible episode subset. We rank the process values and binary success indicators, then remove additive case and model effects from both ranked variables by alternating within-group centering. Each case identity includes task, condition, and episode index. For the resulting residuals $\tilde x_e,\tilde y_e$, we report
\begin{equation}
 r_{\mathrm{adj}}=\frac{\sum_e\tilde x_e\tilde y_e}
 {\sqrt{\sum_e\tilde x_e^2\sum_e\tilde y_e^2}}.
\end{equation}
A positive coefficient means that a higher process-metric rank accompanies success after this adjustment. Lower jerk is sign-reversed so that larger values indicate better motion quality. Each of 1,000 whole-task bootstrap draws reranks the observations and refits the case and model effects.

\Cref{fig:t3-process}(b) shows these coefficients and their 95\% intervals. Grasp stability and SPARC have stronger positive associations (0.255 and 0.239) than normal release (0.112); lower jerk is close to zero (0.039). \Cref{tab:t3-process-associations} gives the metric-specific counts and intervals. On identical eligible episodes, the association difference is 0.140 for grasp stability versus normal release ($[0.015,0.231]$; 1,454 episodes), and 0.200 for SPARC versus lower jerk ($[0.066,0.331]$; 2,400 episodes), using 1,500 paired task-bootstrap draws.
\begin{table}[!tp]
\centering\small
\setlength{\tabcolsep}{3pt}
\caption{\textbf{Process--success associations.} Ranked measurements adjusted for case and model effects; 95\% task-bootstrap intervals. Counts are valid ID/OOD episodes.}
\label{tab:t3-process-associations}
\begin{tabular}{@{}lrrl@{}}
\toprule
Metric & $n$ & $r_{\mathrm{adj}}$ & 95\% interval \\
\midrule
Grasp stability & 2357 & 0.255 & [0.128, 0.362] \\
Normal release & 1454 & 0.112 & [0.030, 0.197] \\
SPARC & 2400 & 0.239 & [0.099, 0.360] \\
Lower jerk & 2400 & 0.039 & [-0.039, 0.114] \\
\bottomrule
\end{tabular}
\end{table}

The grasp and SPARC associations remain positive after omitting any one policy or task. Omitting one policy gives ranges of 0.249--0.264 and 0.201--0.284, respectively; including REC gives 0.243 and 0.221. Progress also varies within failed executions: 431 of the 2,122 unsuccessful ID/OOD episodes (20.3\%) attain nonzero native Subtask scores.

\paragraph{Seven-policy model-level associations.}
\Cref{fig:t3-policy-correlations}(c) reports Pearson correlations across the seven policy checkpoints. Model means follow \cref{tab:t3-condition-diagnostics}, with the five conditions weighted equally.

Local success once and at end have the strongest positive correlations with TSR and Subtask ($r=0.98$--$0.99$); these measures share registered-subgoal semantics with Subtask. Grasp stability tracks TSR more closely ($r=0.89$) than first-target selection ($r=0.41$). Path and time efficiency correlate positively with TSR ($r=0.77$ and $0.89$), while EE displacement and drop rate correlate negatively ($r=-0.94$ and $-0.62$). SET and efficiency means summarize each policy's eligible successful executions.

\subsection{Task-Tag and Probe Associations}
\label{app:shared-diagnostics}

\paragraph{Task requirements and system advantages.}
\Cref{tab:task-tag-diagnostics} compares T1--T3 success-rate gaps on cases eligible and ineligible for each capability. Models receive equal weight within each track. The contrast subtracts the ineligible-subset gap from the eligible-subset gap: positive values indicate a larger T1 advantage on eligible cases, and negative values a larger T3 advantage. Intervals use 10,000 whole-task bootstrap resamples, retaining each task's models, conditions, and subset assignments together.
\begin{table}[t]
\centering\small
\setlength{\tabcolsep}{3pt}
\caption{\textbf{Capability contrasts.} With/Without are T1-minus-T3 TSR gaps on eligible/ineligible cases. Contrast is With minus Without; Tasks gives contributing task counts for the two subsets. Values are in pp, with 95\% whole-task bootstrap intervals.}
\label{tab:task-tag-diagnostics}
\begin{tabular}{@{}crrrr@{}}
\toprule
Tag & Tasks & With & Without & Contrast [95\% CI] \\
\midrule
G & 12/12 & +6.7 & -5.6 & $+12.3\,[+2.0,+23.4]$ \\
R & 13/11 & -4.8 & +6.9 & $-11.7\,[-22.9,-1.8]$ \\
F & 10/14 & +1.7 & -0.3 & $+2.0\,[-8.7,+13.3]$ \\
P & 11/13 & +1.3 & -0.1 & $+1.5\,[-9.3,+12.6]$ \\
S & 13/11 & -1.7 & +3.1 & $-4.8\,[-16.5,+7.5]$ \\
M & 14/12 & -2.7 & +4.9 & $-7.5\,[-19.1,+2.8]$ \\
\bottomrule\end{tabular}\end{table}

For object grounding (G), the mean gap is $+6.7$\,pp with the tag and $-5.6$\,pp without it, yielding a $+12.3$\,pp contrast. For spatial goals (R), the corresponding means are $-4.8$ and $+6.9$\,pp, yielding a $-11.7$\,pp contrast. Both intervals exclude zero; the other four span zero. Thus the task advantages also differ across groups defined by object-grounding and spatial-goal requirements. The G and R contrasts keep their signs after omitting any one model or excluding the four tasks with zero success across the T1 and T3 baselines.

\paragraph{Initial probes and execution progress.}
We pair initial-probe and execution records on the non-REC cases. This diagnostic uses an earlier frozen evaluation export covering 327 non-REC cases per model, with 48 MiniMax runs unfinished at export, yielding 1,587 available model--case records out of the 2,400 in the full evaluation design. Of 1,587 model--case records, 1,525 have scores for perception, instruction understanding, and reasoning, spanning 318 cases across 24 tasks. Records without an applicable or recorded score for any dimension are omitted; observed zero scores are retained. The probe index averages the three dimensions and uses initial questions from conversations separate from control. We center probe and outcome scores within task$\times$condition$\times$model groups and correlate the centered values, giving records equal weight. Whole-task bootstrap intervals retain each task's models and records. Associations with both native Subtask progress and binary success are small (\cref{tab:probe-progress-diagnostics}).
\begin{table}[t]
\centering\small
\setlength{\tabcolsep}{3pt}
\caption{\textbf{Initial probes and execution.} Correlations after centering within task$\times$condition$\times$model groups, using 1,525 eligible records and 95\% whole-task bootstrap intervals.}
\label{tab:probe-progress-diagnostics}
\begin{tabular}{@{}lr@{}}
\toprule
Outcome & $r$ [95\% CI] \\
\midrule
Subtask & $0.042\,[-0.054,0.168]$ \\
Success & $0.051\,[-0.041,0.177]$ \\
\bottomrule\end{tabular}\end{table}

\FloatBarrier

\section{Hybrid-Agent Analysis}
\label{app:acwm-analysis}
\subsection*{Experiment Overview}
The experiments in this section examine how future information becomes a physical correction. We compare complete episodes to measure system performance, replay fixed decision points to vary the available information, and inspect linked calls and actions to identify where corrections fail.

\paragraph{Questions and comparisons.}
DeepSeek-V4.1 Flash is the hybrid agent's decision model. Blank removes future frames, ACWMs provide predicted futures, and simulator GT supplies the candidate plan's true future. The outcome card adds an explicit success/failure label; on-demand geometry adds exact localization fields when queried. GPT-6.1 Sol tests the same Blank/GT comparison with another decision model. The following map locates each analysis.

\begin{table}[!htbp]
\centering\small
\setlength{\tabcolsep}{3pt}
\begin{tabular}{@{}>{\raggedright\arraybackslash}p{.37\columnwidth}>{\raggedright\arraybackslash}p{.30\columnwidth}>{\raggedright\arraybackslash}p{.22\columnwidth}@{}}
\toprule
Question & Sample & Results \\
\midrule
Full-episode benefit & 600 case pairs & \suppref{app:paired-terminal} \\
Forecast-source effects & 200 points & \suppref{app:decision-replay-design} \\
Correction where repairs exist & 21 points; 3 trials per condition & \suppref{app:repairability} \\
Another decision VLM & 58 Blank/GT pairs & \suppref{app:decision-replay-design} \\
On-demand localization & 62 Blank, 63 GT branches & \suppref{app:decision-replay-design} \\
Explicit outcome feedback & 200 points; 36 repeated points & \suppref{app:outcome-feedback} \\
Failed physical revisions & 139 branches from 59 points & \suppref{app:replay-execution-diagnostics} \\
Forecast reading and action & 261 calls; 85 human-review pairs & \suppref{app:call-evidence,app:call-cases} \\
Initial understanding & 1,591 question pairs & \suppref{app:reference-vqa} \\
Execution and progress & 600 case pairs & \suppref{app:reference-diagnostics} \\
\bottomrule
\end{tabular}
\end{table}

\paragraph{Common replay protocol.}
A decision point fixes the state, history, candidate plan, and local physical goal. A branch is the continuation under one model and information condition; a repeated trial is a fresh continuation at the same point. All decision replays use the three-reply budget and local-goal scoring in \suppref{app:decision-replay-design}. Full episodes use the separate execution budgets in \suppref{app:reference-agent}.
\subsection{Forecast Effects: Episode-Level Outcomes}
\label{app:paired-terminal}
The comparison contains 600 complete pairs: 120 ID, 360 OOD, and 120 Recovery. \Cref{tab:ablation} reports complete-episode success with and without forecasting. Both configurations succeed on 135 pairs and both fail on 363. Only the configuration with forecasting succeeds on 55 pairs, and only the configuration without forecasting succeeds on 47, giving eight additional successes with forecasting. All qualified episodes in the forecasting configuration remain in the denominator regardless of whether they request a forecast.

For case $i$, let $d_i=s_i^{\mathrm{with}}-s_i^{\mathrm{without}}$, where $s_i\in\{0,1\}$ is native terminal success. We report $\Delta=100N^{-1}\sum_i d_i$. The percentile interval resamples the 24 tasks with replacement, carrying all paired episodes from each selected task together (10,000 draws). The two-sided exact McNemar test uses the binomial null on the 102 pairs where only one configuration succeeds.

The native Recovery protocol additionally reports task-equal Subtask scores of 40.71\% without forecasting and 41.83\% with forecasting, and progress gains of 35.08 and 36.21 percentage points, respectively (\suppref{app:reference-diagnostics}). Their task-cluster difference intervals are both $[-4.96,7.83]$ percentage points (10,000 draws).
\begin{table*}[!tp]
\centering
\small
\setlength{\tabcolsep}{3pt}
\caption{\textbf{Paired complete-episode results with and without forecasting.} TSR is the percentage of successful episodes. Under Successful pairs, With only counts pairs where the forecasting configuration succeeds and its counterpart fails; Without only counts the reverse. $\Delta$ is TSR with forecasting minus TSR without forecasting, in percentage points. The 95\% intervals resample 24 task clusters, and $p$ is the two-sided exact McNemar value. ID, OOD, and Recovery are disjoint; All contains all 600 pairs (\suppref{app:paired-terminal}).}
\label{tab:ablation}
\begin{tabular*}{\textwidth}{@{\extracolsep{\fill}}lrrrrrrcr@{}}
\toprule
 & & \multicolumn{2}{c}{TSR (\%)} & \multicolumn{2}{c}{Successful pairs} & & & \\
\cmidrule(lr){3-4}\cmidrule(lr){5-6}
Scope & Pairs & \shortstack{Without\\forecasting} & \shortstack{With\\forecasting} & With only & Without only & $\Delta$ & 95\% CI & $p$ \\
\midrule
ID & 120 & 31.67 & 33.33 & 15 & 13 & +1.67 & $[-6.67,10.00]$ & .851 \\
OOD & 360 & 28.61 & 29.72 & 30 & 26 & +1.11 & $[-2.50,5.00]$ & .689 \\
Recovery & 120 & 34.17 & 35.83 & 10 & 8 & +1.67 & $[-5.00,8.33]$ & .815 \\
\midrule
All & 600 & 30.33 & 31.67 & 55 & 47 & +1.33 & $[-2.17,5.00]$ & .488 \\
\bottomrule
\end{tabular*}
\end{table*}

\subsection{Forecast Effects: Matched Decision Replay}
\label{app:decision-replay-design}
\paragraph{Decision points and forecast sources.}
The main replay comparison in \cref{sec:q4} uses 200 points from 154 episodes and 21 tasks (48 ID, 120 OOD, and 32 REC). At each point we restore the simulator state and retain the observations, instruction, interaction history, and candidate plan. The six conditions are Blank, LingBot-VA, Motus, Ctrl-World, Pelican-Sim, and simulator GT video. Blank withholds future frames throughout the replay and keeps the recorded history and current observations. The LingBot-VA condition supplies the original first forecast to a new decision replay; the other video conditions supply their own first forecast. GT videos execute the candidate controls in a separate simulator branch. Subsequent forecasts use the source assigned to that replay.

Pelican-Sim uses its 228,000-step EMA checkpoint for replay and its 78,000-step checkpoint for offline T2 evaluation (\suppref{app:t2-implementation}).

\paragraph{Decision budgets.}
Each replay has a fixed budget of three VLM replies, counted from the first reply that receives the supplied forecast or Blank input. Each reply can issue several robot API calls or request a further forecast. Replay stops when the local-goal scoring rule or a native execution limit terminates the branch, or when the three-reply budget is exhausted. The same budget applies to all forecast conditions and the additional comparisons below and in \suppref{app:outcome-feedback}.

The initial forecast is supplied before the reply budget starts. DeepSeek-V4.1 Flash replays allow up to 8,192 output tokens per request. Additional forecasts use the current branch state and candidate plan. Scoring follows the issued commands and physical state readouts.

\paragraph{Local-goal scoring.}
Each point binds a target object and a physical goal before the forecast-source comparison. The same goal is used for every source at that point. Goals include grasping and lifting, releasing into a specified region or support relation, and pressing or closing a designated mechanism.
Other goals use their fixed task-specific geometry or mechanism-state predicates. Replay success is recorded at the first state satisfying the predefined local goal.
Let $y_{im}=1$ when the continuation at point $i$ with source $m$ satisfies its goal, and $0$ otherwise. The reported percentage is
\begin{equation}
S_m=\frac{100}{N}\sum_{i=1}^{N}y_{im},\qquad N=200.
\end{equation}
Every decision point has equal weight. This is local-goal success, whereas \cref{tab:ablation} measures complete-episode success.

\paragraph{Stratification by the original plan.}
Of the 200 decision points, 137 have an original plan $A_0$ that satisfies the local goal and 63 have an original plan that fails it (9 ID, 42 OOD, and 12 REC). \Cref{tab:decision-replay} reports subsequent attainment within these two strata. A continuation is scored by its local goal, including when the agent retains the candidate API.

\paragraph{Paired comparison with Blank.}
Blank attains the goal at 130/200 points, including 125/137 originally successful and 5/63 originally failed points. GT attains 136/200, comprising 128/137 and 8/63. Across all 200 points GT has nine wins and three losses relative to Blank; within the 63 originally failed points these counts are four and one. \Cref{tab:replay-blank} gives all six conditions and their ID/OOD/Recovery counts.
\begin{table*}[!tp]
\centering\small
\caption{\textbf{Decision replay with a Blank control.} The six conditions in the main comparison and the IRASim condition use the same 200 points and a three-reply budget. Entries under All, ID, OOD, and REC are local-goal success counts. Paired wins/losses compare each source with Blank; $\Delta$ is the percentage-point difference.}
\label{tab:replay-blank}
\begin{tabular*}{\textwidth}{@{\extracolsep{\fill}}lrrrrrrr@{}}
\toprule
Source & All / 200 & ID / 48 & OOD / 120 & REC / 32 & Wins & Losses & $\Delta$ (pp) \\
\midrule
Blank & 130 & 36 & 73 & 21 & 0 & 0 & +0.0 \\
LingBot-VA & 130 & 35 & 73 & 22 & 4 & 4 & +0.0 \\
Motus & 132 & 36 & 74 & 22 & 6 & 4 & +1.0 \\
Ctrl-World & 133 & 34 & 77 & 22 & 8 & 5 & +1.5 \\
Pelican-Sim & 135 & 36 & 76 & 23 & 9 & 4 & +2.5 \\
GT & 136 & 35 & 79 & 22 & 9 & 3 & +3.0 \\
IRASim & 131 & 37 & 72 & 22 & 9 & 8 & +0.5 \\
\bottomrule
\end{tabular*}
\end{table*}

\paragraph{Additional IRASim condition.}
A three-view IRASim condition on the same 200 points uses the same three-reply budget. It attains 131/200 local goals: 125/137 at originally successful points and 6/63 at failed-plan points. These runs also contribute to the failed-revision analysis in \suppref{app:replay-execution-diagnostics}.

\paragraph{Valid samples for the additional comparisons.}
The Sol and on-demand-localization comparisons both start from the same 63 failed-plan points. A valid branch must pass state-restoration checks and yield a scored execution trace. Runtime or validation failures are excluded from the scoring denominator. Paired comparisons use points with valid scores in both compared conditions.

\paragraph{GPT-6.1 Sol replay.}
Blank yields 63 valid branch scores and GT yields 58, leaving 58 complete pairs for the GPT-6.1 Sol comparison. The two conditions share the simulator state, observation history, candidate plan, local goal, and three-reply budget. Sol uses high reasoning effort and attains the goal at 2/58 points with Blank and 7/58 with GT, with six GT-only and one Blank-only success ($+8.62$\,pp; source-episode-clustered 95\% CI $[0.00,16.95]$; exact McNemar $p=.125$). Local correction remains uncommon despite access to the candidate plan's true future.

\paragraph{On-demand simulator geometry.}
We test whether access to exact object geometry helps DeepSeek select a physical correction. This comparison yields 62 valid Blank branches and 63 valid GT branches from the 63-point starting set. When the agent makes a qualifying localization query, simulator geometry supplies the requested fields. The agent receives these fields in 7/62 Blank and 14/63 GT branches. On the same points, Blank attains 5/62 goals without the tool and 5/62 with it; GT attains 8/63 without the tool and 4/63 with it. The paired differences are $0.00$\,pp (95\% CI $[-4.84,4.84]$) and $-6.35$\,pp ($[-14.52,0.00]$), with intervals clustered by source episode. Offering on-demand geometry produced no aggregate improvement under this replay protocol.

\paragraph{Executable repairs and agent retests.}
\label{app:repairability}
We examine whether failed-plan states admit a correction within the agent's action interface and execution limits. Among the 63 failed-plan points, 11 attain the goal under at least one of the six main conditions (Blank, four ACWMs, and GT). We search the remaining $63-11=52$ points (8 ID, 36 OOD, 8 REC). At each point, we construct up to ten motion-planning and gripper-control programs using simulator target and support geometry. Programs execute through the agent's runtime with the same control limit, stopping rule, and local-goal predicate. This bounded search establishes executable repairs at 21 points from 20 episodes.

At these 21 points, DeepSeek independently selects actions from the original history and either Blank or the GT future of the original plan; it receives neither the successful repair programs nor the search logs. Each point has three fresh trials per condition, giving $21\times3=63$ trials for Blank and 63 for GT. Each trial has its own budget of at most three VLM replies. The table below separates decision-point counts from trial outcomes.

\begin{center}\small
\setlength{\tabcolsep}{3pt}
\begin{tabular}{@{}lrrrr@{}}
\toprule
 & \multicolumn{2}{c}{Decision points} & \multicolumn{2}{c}{Successful / total trials} \\
\cmidrule(lr){2-3}\cmidrule(l){4-5}
Stratum & Searched & Repair found & Blank & GT \\
\midrule
ID & 8 & 2 & 0/6 & 0/6 \\
OOD & 36 & 15 & 0/45 & 1/45 \\
Recovery & 8 & 4 & 0/12 & 0/12 \\
\midrule
All & 52 & 21 & 0/63 & 1/63 \\
\bottomrule
\end{tabular}
\end{center}

The subsequent agent trials succeed in 0/63 runs with Blank and 1/63 with GT. Averaging repeats within each point gives a GT$-$Blank difference of $+1.59$\,pp (source-episode-clustered 95\% CI $[0.00,5.00]$; 10,000 resamples). Across the eight points with an 8\,cm lift goal and four with placement or mechanism goals, both conditions give 0/36 successes.

\subsection{Forecast Effects: Outcome Feedback}
\label{app:outcome-feedback}
\paragraph{Outcome-card comparison.}
At the same 200 points, both conditions receive simulator GT video. The card condition adds a simulator-verified success or failure label for the original plan under the fixed local goal. The card contains only that binary label and appears with the first forecast. Later forecasts in both conditions use isolated-simulator GT. State, history, candidate plan, local goal, and model settings are matched.

\paragraph{Decision budget.}
Both conditions use the fixed three-reply budget in \suppref{app:decision-replay-design}.

\paragraph{Paired results.}
In this separate paired replay of the same 200 decision points, GT attains the goal at 130/200 points and GT plus the card at 133/200 ($+1.50$\,pp; 95\% CI $[-1.55,4.83]$ from 10,000 paired resamples of 154 source episodes). Among the 137 originally successful points, attainment changes from 124 to 129. Among the 63 failed-plan points, it changes from six to four (\cref{tab:outcome-feedback}).
\begin{table*}[!tp]
\centering\small
\caption{\textbf{Explicit outcome feedback with a three-reply budget per trial.} (a) Full sample: one paired trial at each of 200 points, with 137 originally successful and 63 failed-plan points. (b) Stratified repetitions: six points per ID/OOD/REC $\times$ original-plan-outcome stratum, yielding 36 points with three fresh trials per condition. This subset has 18 originally successful and 18 failed-plan points, giving 54 trials in each stratum per condition. Entries are successful / total trials. Compare GT and GT plus the card within each panel. Differences average within point before comparing conditions; 95\% intervals cluster by source episode.}
\label{tab:outcome-feedback}
\begin{tabular*}{\textwidth}{@{\extracolsep{\fill}}llrrr@{}}
\toprule
Comparison & Condition & All & $A_0$ succeeds & $A_0$ fails \\
\midrule
(a) Full sample: 200 points $\times$ 1 trial & GT & 130/200 & 124/137 & 6/63 \\
 & GT + outcome card & 133/200 & 129/137 & 4/63 \\
\multicolumn{5}{l}{Card $-$ GT: $+1.50$ pp; 95\% CI $[-1.55,4.83]$.}\\
\midrule
(b) Stratified subset: 36 points $\times$ 3 trials & GT & 54/108 & 50/54 & 4/54 \\
 & GT + outcome card & 53/108 & 48/54 & 5/54 \\
\multicolumn{5}{l}{Card $-$ GT: $-0.93$ pp; 95\% CI $[-5.56,2.78]$.}\\
\bottomrule
\end{tabular*}
\end{table*}

\paragraph{Repeated trials on a stratified subset.}
To assess whether the effect of the card is consistent across fresh decisions, we repeat the comparison on 36 of the 200 points. We select six points in each of the six ID/OOD/REC $\times$ original-plan-success/failure strata, prioritizing distinct source episodes and task coverage, with seeded tie-breaking. The selected points span 36 episodes and 21 tasks, with 18 originally successful and 18 failed-plan points. Each condition has three fresh trials per point, scheduled together, for 108 trials per condition. Every trial uses the same three-reply budget.

GT succeeds in 54/108 trials and GT plus the card in 53/108. Averaging within point and condition before taking paired differences gives $-0.93$\,pp (95\% CI $[-5.56,2.78]$ from 10,000 source-episode resamples). Panel (a) of \cref{tab:outcome-feedback} reports one trial per condition at all 200 points; panel (b) reports the repeated trials on the stratified subset.

\paragraph{Outcome feedback across the two comparisons.}
In the repeated sample, point means favor the card at one point, favor GT alone at one, and tie at 34. The two comparisons show no consistent improvement with the binary card.

\subsection{Executed Revisions and Physical Readouts}
\label{app:replay-execution-diagnostics}
\paragraph{Failed revisions with executed controls.}
We screen 1,000 branches from the 200 decision points under five ACWM sources: LingBot-VA, Motus, Ctrl-World, Pelican-Sim, and IRASim. A branch enters this analysis if it fails the fixed local goal and executes a changed command prefix. Changes are evaluated up to the scoring cutoff using position and angle thresholds of more than 10\,mm and $5^\circ$, together with method and sequence checks. This selects 139 branches from 59 distinct decision points: 120 branches at originally failed points and 19 at originally successful points. Several sources can contribute a branch at the same point. \Cref{tab:replay-revision-observations} describes the composition of these 139 executed, unsuccessful revisions.
\begin{table*}[!t]
\centering\small
\caption{\textbf{Action patterns in 139 failed revisions from 59 replay points.} From 1,000 runs (200 points $\times$ five ACWMs), we select branches that execute a changed command prefix and miss the local goal; 21 selected branches use IRASim. Counts describe the selected branches, with 120 from originally failed points and 19 from originally successful points. Each branch is assigned once, checking release and target-hold patterns before motion-return errors.}
\label{tab:replay-revision-observations}
\begin{tabular}{@{}p{0.22\textwidth}rp{0.68\textwidth}@{}}
\toprule
Observed pattern & Count & Recorded action or outcome \\
\midrule
Revision after release & 70 & The initial placement and release are retained. Later actions change, such as withdrawal or re-contact. \\
Motion returns or tilt checks & 24 & Three branches trigger the cup-tilt check. In 21, motion returns indicate targets reached and the local goal fails. \\
Motion rejected or incomplete & 22 & At least one issued motion returns not reached or an IK rejection. Some branches then retry. \\
Target remains unheld & 14 & Twelve branches retain an empty grasp and change the lift. Two retain a grasp of a non-target block while changing the lift; the task-designated target is the mug. \\
Other revision patterns & 9 & Five have preparation/reset or placement without completed release; three retain the contact manipulation and change finishing only; one changes grasp without a subsequent lift. \\
\midrule
Total & 139 & \\
\bottomrule
\end{tabular}
\end{table*}

The largest group retains the placement and release and changes later actions (70 branches). Another 12 branches retain an empty grasp and modify only the lift, within the 14 branches whose target remains unheld. These patterns identify which operations change and which physical requirements remain unmet. The cases below connect revisions to gripper feedback, target motion, and the local goal; some include GT or outcome-card records for the same decision point.

\paragraph{Revision after release.}
In a recovery case of Hang Mugs, the LingBot-VA branch retains placement, gripper opening, and withdrawal, then returns the arm to its home configuration. The motion targets are reached while the cup still fails the hanging goal.

\paragraph{Lift revision after an empty grasp.}
In a recovery case of Stack Bowls, the Motus branch keeps the approach and gripper closure, raises the lift target from 0.900 to 0.915\,m, and requests automatic routing. A single reply issues all three actions before closure feedback becomes available. Gripper feedback reports that no object is held; the lift reaches its motion target while the bowl stays on the table.

\paragraph{A changed grasp leaves the target unheld.}
In a behavioral-OOD case of Find Category Outlier, the LingBot-VA and Motus branches change the approach and end without holding the target. At the same point, GT plus the card changes the approach position, wrist yaw, and gripper opening before descending, closing, and lifting. The motion targets are reached, closure reports no hold, and the target rises only 7.54\,mm against an 80\,mm goal.

\paragraph{Lift height after a rejected path.}
In an ID case of Find Category Outlier, the original plan attains the goal. IRASim, GT, and GT plus the card all attempt a straight lift that is rejected. Each then selects automatic routing. The GT branch retains the 0.945\,m target and lifts the object by 82.06\,mm, passing the 80\,mm threshold. The other branches lower their targets and achieve rises of 16.04\,mm with IRASim and 31.96\,mm with the card. The card branch records a hold despite missing the height threshold.

\paragraph{From action changes to physical correction.}
Executed revisions can retain an unsuccessful operation or fail to establish the required contact and displacement. In the empty-grasp example, changing the lift does not establish a grasp; in the path example, an accepted route still needs sufficient lift height. Effective correction therefore requires translating outcome information into actions that satisfy the local physical goal. Linked command and state records reveal these differences beyond whether an action was revised.

\subsection{Call Review: Evidence and Aggregate Findings}
\label{app:call-evidence}
Each reviewed call links the delivered forecast frames, the VLM's reading, the action decision, the local physical outcome, and the episode outcome. $A_0$ denotes the candidate API sequence. $A_1$ denotes an executed revision. Proposed, rejected, or deferred actions are recorded as decisions, with physical outcomes attached to the controls actually executed.

\paragraph{Calls, events, and episodes.}
A \emph{call} is one forecast request; an \emph{event} is a bounded local execution, such as grasping and lifting one target; an \emph{episode} is a complete task run. Several calls can precede one event, and an episode can contain several events. For example, forecasting two candidate grasps before executing one re-grasp gives two calls and one event within the same episode. Local outcomes describe the target event; episode outcomes describe completion of the whole task.

\paragraph{Local goals and event windows.}
For the 261-call case review, we bind each comparison to the same target and local goal. Grasp windows run from closure through lift completion; placement windows run from release through withdrawal and settling. The review assesses outcomes over these event windows. Decision-replay scoring is defined in \suppref{app:decision-replay-design}. A grasp that lifts and then slips within the review window fails the retained-grasp criterion. A release from a later anchor has its own outcome record.

\paragraph{Physical evidence.}
\emph{Recorded execution} measures the action actually taken using robot and object trajectories, contact readouts, and native predicates. It supplies an $A_0$ outcome when the executed target, arguments, and event match the candidate. \emph{Original-API replay} submits $A_0$ from the restored state with native feedback and stopping behavior. \emph{Compiled-control replay} runs the exact low-level sequence supplied to the ACWM and aligns the physical observations to its timestamps. Replay checks verify the restored state, prefix, and repeat trajectories.

\paragraph{Review cohort.}
\label{app:call-sampling}
For targeted case analysis, we review 261 forecast calls from 104 episodes among 3,650 recorded calls, covering ID (68 calls), OOD (132), and REC (61). Each included call has verified delivered frames, an annotated VLM response, and a checked local goal and action decision. An AI assistant labels the delivered visuals and VLM readings separately. In \cref{fig:acwm-call-diagnostics}, \emph{Other} pools readings outside success and risk.

Forecast and reading counts use one row per call. A call can exhibit more than one observation pattern.

\paragraph{Human visual review.}
We sample 30 calls from each AI visual category without replacement, giving 90 calls from 57 episodes. Two reviewers independently label the delivered forecast against its local goal, with the AI labels and execution outcomes hidden. Reviewers A and B provide 89 and 86 usable visual labels, respectively, with 85 usable pairs. Agreement in \cref{tab:visual-review} concerns forecast visuals.

\begin{table}[t]
\centering\footnotesize
\caption{\textbf{Visual label agreement.} A and B are independent human reviewers; AI is the assistant that annotated the forecast visuals. Usable and matching labels are unweighted counts. Weighted statistics use the original AI visual strata within the 261-call cohort.}
\label{tab:visual-review}
\setlength{\tabcolsep}{4pt}
\begin{tabular}{lrrrrr}
\toprule
Pair & Match / $n$ & Agree & $\kappa$ & Wtd.\ agree & Wtd.\ $\kappa$ \\
\midrule
A vs.\ B & 59/85 & 69.4\% & .39 & 73.3\% & .38 \\
AI vs.\ A & 51/89 & 57.3\% & .36 & 63.2\% & .40 \\
AI vs.\ B & 43/86 & 50.0\% & .24 & 60.7\% & .26 \\
\bottomrule
\end{tabular}
\end{table}

Human disagreement highlights the difficulty of consistently judging local outcomes from these forecasts. The AI--human comparisons cross-check the visual labels used to analyze the acting VLM's readings.

In the label order success, risk, and unclear (rows for the first annotator, columns for the second), the observed count matrices are
\[
\begin{array}{c@{\qquad}c@{\qquad}c}
\text{A vs.\ B} & \text{AI vs.\ A} & \text{AI vs.\ B}\\[2pt]
\begin{pmatrix}43&1&0\\21&16&1\\1&2&0\end{pmatrix} &
\begin{pmatrix}26&3&0\\6&23&1\\12&16&2\end{pmatrix} &
\begin{pmatrix}29&1&0\\13&14&1\\24&4&0\end{pmatrix}.
\end{array}
\]
We estimate 95\% intervals with 5,000 episode-level exponential multiplier draws, rescaled within the original AI strata. For A--B, the intervals are $[59.6,78.4]\%$ for agreement and $[.24,.54]$ for $\kappa$. A gives a definite label to 28/30 AI-unclear calls and B to 28/28 usable calls in that stratum. A and B agree with the original risk label on 23/30 and 14/28 usable AI-risk calls, respectively. Where both labels are definite, AI--A agreement is 49/58 and AI--B agreement is 43/57.

\Cref{fig:acwm-call-diagnostics} reports readings relative to the original AI visual labels. Among the 16 calls independently labeled as risk by both human reviewers, the agent reads seven as risk, six as success, and three as mixed or uncertain.

\paragraph{Forecast, reading, and action patterns.}
\Cref{tab:call-types} groups the reviewed calls by their forecast content, VLM reading, and subsequent action. Each row counts calls exhibiting that pattern; a call can contribute to more than one row.
\begin{table*}[!tp]
\centering
\small
\setlength{\tabcolsep}{4pt}
\caption{\textbf{Forecast, reading, and action patterns in 261 calls from 104 episodes.} Each row counts forecast calls exhibiting the stated pattern. Calls can appear in more than one row; the final row counts unique calls. Representative cases appear in \suppref{app:call-cases}.}
\label{tab:call-types}
\begin{tabular*}{\textwidth}{@{\extracolsep{\fill}}p{0.86\textwidth}r@{}}
\toprule
Observed pattern & Forecast calls \\
\midrule
Risk visible; VLM reads success & 26 \\
Risk read; subsequent local execution fails & 10 \\
Risk read; release deferred; episode later fails & 1 \\
Positive prediction; local execution succeeds & 111 \\
Positive prediction; local execution fails & 20 \\
Delivered imagery insufficient for the local goal & 73 \\
Correct warning; ineffective $A_0$ followed by effective $A_1$ & 2 \\
Appearance error recognized; effective $A_0$ retained & 2 \\
Release deferred; same target succeeds at a later anchor & 1 \\
Correct warning; no actual release in the call's window & 1 \\
Risk visible; VLM uncertain; local execution fails & 2 \\
Incorrect warning; original $A_0$ and subsequent execution effective & 14 \\
Incorrect warning; effective $A_0$ retained & 1 \\
Positive prediction; VLM reads risk & 2 \\
Incorrect warning; effective $A_0$ changed to ineffective $A_1$ & 0 \\
\midrule
Unique calls & 261 \\
\bottomrule
\end{tabular*}
\end{table*}

\paragraph{Forecast fidelity under matched controls.}
\label{app:strict-matrix}
\Cref{fig:acwm-outcome-matrix} compares recorded LingBot-VA forecasts with the physical outcomes of their original plans $A_0$. This separate cohort comes from the 200-point replay pool in \suppref{app:decision-replay-design}. We review one point per source episode in a fixed hash order until 100 forecasts receive binary visual labels. Of 127 forecasts from 127 episodes, 100 are visually interpretable (78.7\% coverage); 27 remain ambiguous and are excluded from the matrix. One AI reviewer labels the forecast visuals before linking them to the physical outcomes. Physical scores use recorded $A_0$ executions aligned to the restored state, compiled conditioning controls, and last valid forecast frame, with the fixed local-goal predicates from \suppref{app:decision-replay-design}.

Physical success occurs in 61/78 forecasts labeled success (78.2\%) and 6/22 labeled failure (27.3\%); overall agreement is 77\%, against 67\% for always predicting success. Of the 78 success-labeled forecasts, 17 (21.8\%) miss the local goal and account for 17 of the 33 physical failures (51.5\%). Thus, success-looking forecasts do not guarantee physical attainment, and some failures receive no visual warning. Matching $A_0$ separates this comparison from later VLM action revisions; \suppref{app:call-cases} traces how forecasts and readings relate to subsequent decisions and execution.

\begin{figure}[!tp]
\centering
\includegraphics[width=0.92\linewidth]{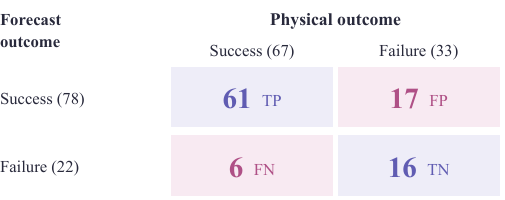}
\caption{\textbf{LingBot-VA forecast fidelity under matched controls.} Rows show AI-labeled forecast outcomes; columns show native $A_0$ local-goal outcomes under matched states, compiled controls, and valid forecast windows. Cells count 100 binary-labeled forecasts among 127 episode-distinct records (78.7\% coverage) from the 200-point replay pool, reviewed in deterministic order until 100 binary labels were obtained. Visual labels use one AI reviewer. TP/TN denote agreement; FP/FN denote forecast success/failure paired with the opposite physical outcome (\suppref{app:strict-matrix}).}
\label{fig:acwm-outcome-matrix}
\end{figure}

\subsection{Case Evidence Chains}
\label{app:call-cases}
\Cref{fig:acwm-call-cases} illustrates four call traces: a warning followed by successful revision, an unsuccessful route revision, a predicted placement that fails in replay, and a lift misreading. Each trace pairs the delivered frames and the VLM's reading with its decision and the ensuing physical outcome.
\begin{figure*}[!t]
\centering
\includegraphics[width=\textwidth]{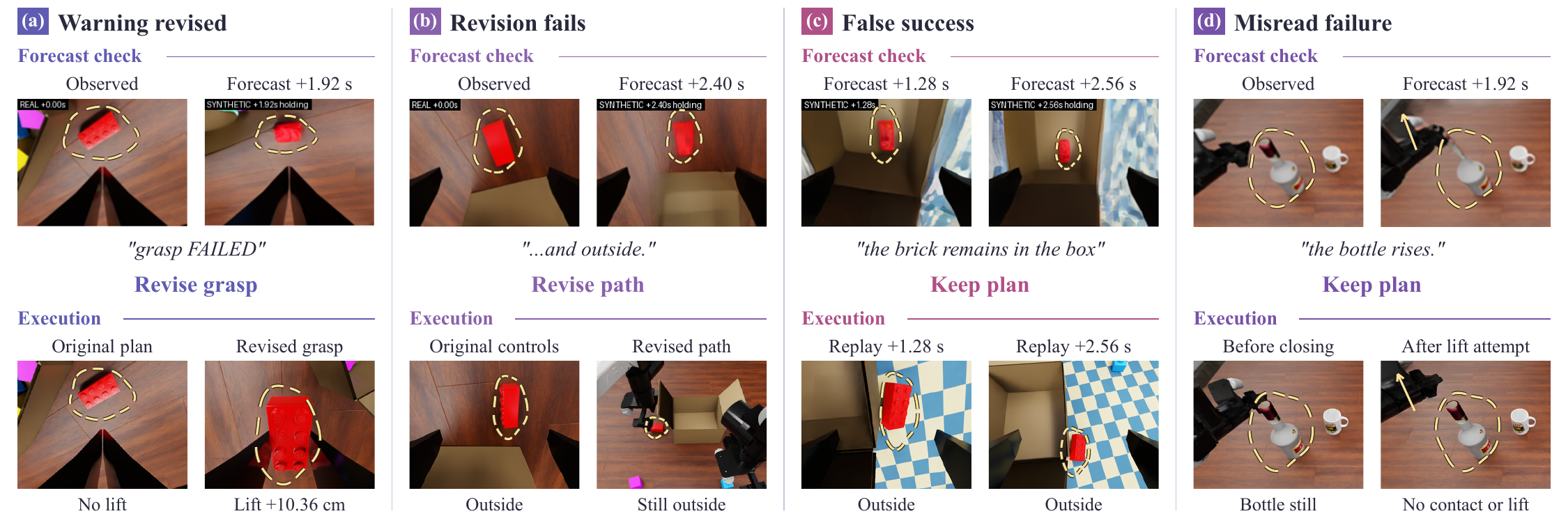}
\caption{\textbf{Forecast--decision--execution chains.} All four chains originate in forecast-enabled episodes. Execution images compare original-plan replay with recorded revised execution in (a,b), and show two times in one replay or execution in (c,d). Original-plan replay uses the original API in (a) and the forecast's compiled controls in (b,c). Quotes give the VLM's interpretation. Dashed circles and arrows are manual annotations added after the runs.}
\label{fig:acwm-call-cases}
\end{figure*}

\paragraph{(a) Warning and successful revision.}
The forecast leaves the red brick on the table. The VLM reads it as a failed grasp, re-localizes the brick from the current observations, and changes the grasp center from $(0.051,-0.072,0.784)$ to $(0.052,-0.060,0.784)$\,m and the yaw from $0^\circ$ to $90^\circ$. It then forecasts again from the same physical state. Original-API and compiled-control replays of $A_0$ leave the brick unlifted. The recorded revised grasp raises the same brick by 10.36\,cm. The forecast-enabled episode succeeds, while its paired episode without forecasting fails.

\paragraph{(b) A revised route still misses the box.}
The forecast shows the brick outside the box, and the VLM identifies the left-wall region as the risk. It changes the route using the warning and IK feedback, then forecasts again. Replay of the original conditioning controls leaves the brick outside, matching the forecast. The recorded revised release also fails containment. Both paired episodes fail.

\paragraph{(c) The forecast shows a placement that fails in replay.}
The forecast shows the red brick inside the box, and the VLM reads the placement as successful. It retains descent, opening, and withdrawal. At matched forecast times of $+1.28$ and $+2.56$\,s, two replays of the exact conditioning controls show the brick outside. The recorded descent stops short and shifts the box; that release also leaves the brick outside. The forecast-enabled episode later succeeds after a separate re-grasp and placement, while its paired episode fails.

\paragraph{(d) The VLM reads a lift while the bottle stays still.}
The predicted video shows an elongated distortion near the bottle neck while the bottle body remains stationary. The VLM reads the grasp as successful and executes the original descent, closure, and lift. The recorded wrist rises 5.89\,cm, the bottle stays still, and the fingers exert zero force on it during the lift. Both paired episodes fail.

\subsection{Hybrid-Agent Initial-State Diagnostics}
\label{app:reference-vqa}
\paragraph{Inputs and scoring.}
The hybrid agent's initial-state diagnostics use the T1 question bank and structured scorer, instantiated with the instruction, task variant, and scene truth. Questions are answered in independent requests using the initial three-view observations of the 480 ID/OOD cases. Answers do not enter the control conversations. Recovery contributes execution scores.

We pair answers by case and question: one answer from the configuration without forecasting and one from the configuration with forecasting. The number of scored questions varies by case. Each of the 480 ID/OOD cases contributes one to five question instances scored in both configurations, giving 1,591 paired question instances (3,182 answers) in total. \Cref{tab:reference-qa} lists their counts by question type. Within each subgroup, we average paired instances of each template and then weight templates equally.

\Cref{tab:reference-qa} reports the six scored subgroups. The planning subgroup covers eight tasks. Overall execution and process measurements are collected in \cref{tab:metrics}.
\begin{table}[!tp]
\centering\small
\caption{\textbf{Hybrid-agent initial-state diagnostics.} Each pair matches the two configurations' answers to the same question in the same case: 1,591 pairs (3,182 answers) across 480 ID/OOD cases. Scores (\%) average within each question template and then equally across templates.}
\label{tab:reference-qa}
\begin{tabular*}{\linewidth}{@{\extracolsep{\fill}}lrrr@{}}
\toprule
\multirow{2}{*}{Question type} & \multicolumn{2}{c}{Forecasting} & \multirow{2}{*}{Pairs} \\
\cmidrule(lr){2-3}
 & w/o & w/ & \\
\midrule
Recognition & 72.14 & 70.40 & 622 \\
Spatial relations & 89.03 & 90.39 & 197 \\
Instruction grounding & 33.43 & 33.79 & 388 \\
Constraints & 81.88 & 80.00 & 182 \\
Interaction semantics & 70.23 & 72.50 & 65 \\
Initial planning & 22.54 & 18.71 & 137 \\
\bottomrule
\end{tabular*}
\end{table}

\paragraph{Within-case association with execution.}
We examine recognition and initial planning separately. For each case, subgroup, and configuration, $q_i$ is the mean over questions scored in both configurations; $y_i$ is that configuration's native binary success. We remove task, condition, and configuration means before computing association:
\begin{equation}
 \tilde q_i=q_i-\bar q_{g(i)},\qquad
 \tilde y_i=y_i-\bar y_{g(i)},\qquad
 r=\frac{\sum_i\tilde q_i\tilde y_i}
 {\sqrt{\sum_i\tilde q_i^2\sum_i\tilde y_i^2}},
\label{eq:qa-association}
\end{equation}
where $g(i)$ is the task--condition--configuration stratum. This measures within-stratum association between question scores and execution success.

Recognition includes 820 configuration--case records across 21 tasks, with $r=0.0266$; initial planning includes 274 records across eight tasks, with $r=-0.0065$. Associations use the terminal labels of the 600-pair comparison. The task-cluster bootstrap resamples whole tasks 10,000 times (seed 20261112), retaining both configurations and all condition strata in each selected task. The 95\% percentile intervals are $[-0.0438,0.0936]$ and $[-0.1098,0.0673]$. Intervals use draws with defined correlations. The full-episode comparison appears in \suppref{app:paired-terminal}.

\subsection{Hybrid-Agent Execution Diagnostics}
\label{app:reference-diagnostics}
Overall TSR, Subtask, interaction, and motion measurements are reported in \cref{tab:metrics}. \Cref{tab:reference-diagnostics} expands the 120 recovery pairs with terminal progress and progress gained after takeover.
\begin{table}[!tp]
\centering\small
\caption{\textbf{Hybrid-agent recovery progress.} The two configurations share 120 recovery cases. Gain subtracts takeover progress from terminal Subtask before rounding. Overall results appear in \cref{tab:metrics}.}
\label{tab:reference-diagnostics}
\begin{tabular*}{\linewidth}{@{\extracolsep{\fill}}lrrr@{}}
\toprule
Forecasting & \shortstack{Takeover\\(\%)} & \shortstack{Terminal\\Subtask (\%)} & \shortstack{Gain\\(pp)} \\
\midrule
w/o & 5.625 & 40.71 & 35.08 \\
w/ & 5.625 & 41.83 & 36.21 \\
\bottomrule
\end{tabular*}
\end{table}

\paragraph{Recovery progress.}
Let $u_i^{\mathrm{start}}$ and $u_i^{\mathrm{end}}$ denote an episode's normalized native progress at takeover and termination, following the task's predefined subtasks and scoring rules. Terminal Subtask is $100u_i^{\mathrm{end}}$ (\%), and Gain is $100(u_i^{\mathrm{end}}-u_i^{\mathrm{start}})$ (percentage points). We average the five recovery cases within each task, then equally across the 24 tasks. Both configurations begin with mean progress of 5.625\%. Their terminal scores are 40.71\% and 41.83\%, and their net gains after takeover are 35.08 and 36.21 percentage points, respectively.

\paragraph{Events and motion.}
Process metrics use executed actions, native timestamps, measured dual-arm end-effector trajectories at nominally 25\,Hz, and scene/contact records. Recovery diagnostics start at takeover. Grasp events require both fingers to exceed 1\,N, normalized opening below 0.9, and the opposing-contact and duration checks. Target-selection events bind to the same episode's objects and task program. These records also support the action-level analyses in \suppref{app:replay-execution-diagnostics,app:call-evidence}.

\FloatBarrier

\section{Real-Robot Evaluation}
\label{app:real}
\subsection{Evaluation Setup}
\label{app:real-platform}
\paragraph{Platform and task coverage.}
We evaluate X-VLA, HyVLA, Fast-WAM, OpenWAM, and $\pi_{0.5}$ on dual Piper arms with front and two wrist RGB views and proprioception. Button-sequence reproduction, towel folding, and puzzle insertion use independently designed real-robot cases. Each model has 23 cases per task: five each for ID, visual, semantic, and behavioral variation, plus three missing-color cases for Buttons or continuation cases for Towel/Puzzle. The ordinary conditions change layouts, appearance, instruction wording, or requested action programs.
\Cref{fig:sim-real-conditions} illustrates the three real-robot tasks under ID, visual, semantic, and behavioral variation, together with continuation or missing-color adaptation.
\begin{figure*}[t]
  \centering
  \includegraphics[width=0.88\textwidth]{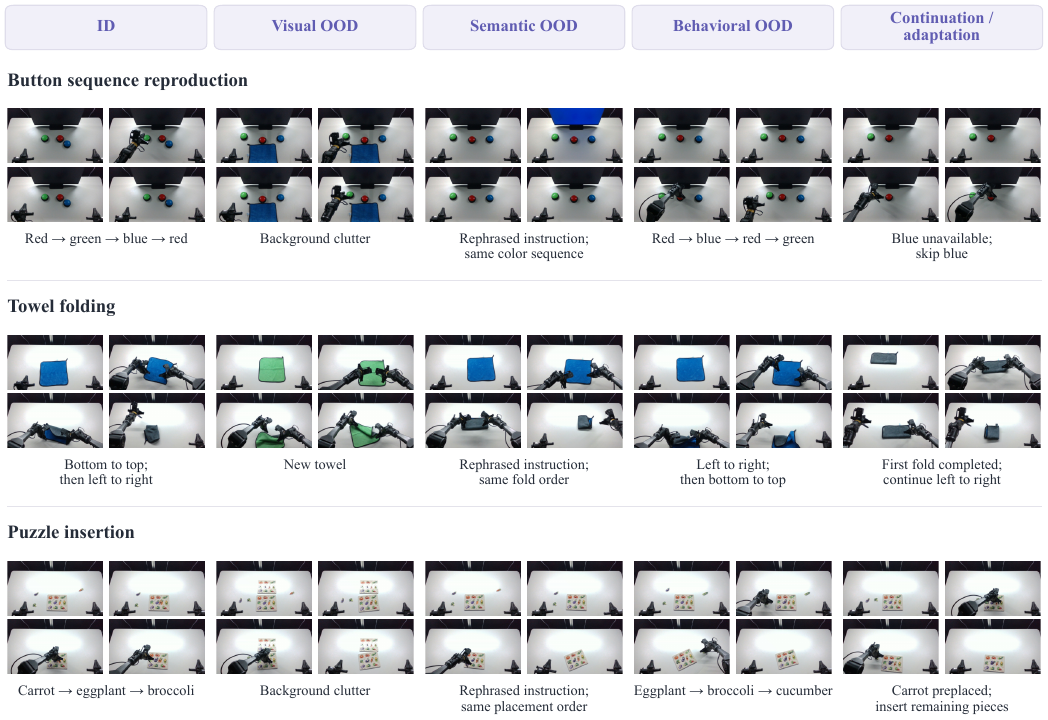}
  \caption{\textbf{Real-robot tasks and evaluation conditions.} Original front-camera frames from $\pi_{0.5}$ runs on button sequences, towel folding, and puzzle insertion. Each cell contains four chronological frames, read left to right and then top to bottom. Column notes specify the applied condition and requested actions. The last column uses missing-color adaptation for Buttons, continuation after a manually completed first fold for Towel, and continuation after manual placement of one piece for Puzzle.}
  \label{fig:sim-real-conditions}
\end{figure*}

\paragraph{Control interfaces and checkpoints.}
Fast-WAM and $\pi_{0.5}$ use 14-dimensional joint/gripper commands. X-VLA, HyVLA, and OpenWAM use 20-dimensional end-effector/gripper targets, converted to joint commands through inverse kinematics (IK), with bounded position residuals and a 3-degree orientation residual cap. All configurations publish interpolated commands nominally at 50\,Hz and allow at most 1,500 model waypoints. \Cref{tab:real-deployment-configs} lists control timing, image history, checkpoints, and IK position residual caps.
\begin{table*}[!tp]
\centering\footnotesize
\setlength{\tabcolsep}{5pt}
\caption{\textbf{T4 deployment configurations.} (a) Control timing and RGB history per camera. Grid denotes the model waypoint grid; playback scale determines nominal waypoints per physical second. HyVLA's six frames are spaced $20/30$\,s apart. (b) Checkpoints, IK position residual caps, and case counts by model and task. Extra denotes missing-color adaptation for Buttons and continuation for Towel/Puzzle. IK gives the position residual cap in millimeters; joint-command configurations have no Cartesian IK cap.}
\label{tab:real-deployment-configs}
\begin{tabular}{llrrrl}
\toprule
\multicolumn{6}{l}{\textbf{(a) Control and observations}} \\
Model & Action & Grid (Hz) & Scale & Waypoints/s & RGB frames/camera \\
\midrule
X-VLA & EE20 & 7.5 & 3 & 2.5 & Current \\
HyVLA & EE20 & 30 & 12 & 2.5 & 6-frame history \\
Fast-WAM & Joint14 & 10 & 1 & 10 & Current \\
OpenWAM (Buttons) & EE20 & 10 & 2 & 5 & Current \\
OpenWAM (Towel/Puzzle) & EE20 & 10 & 4 & 2.5 & Current \\
$\pi_{0.5}$ & Joint14 & 10 & 1 & 10 & Current \\
\bottomrule
\end{tabular}

\medskip
\begin{tabular}{lllrrrrrr}
\toprule
\multicolumn{9}{l}{\textbf{(b) Checkpoints and condition coverage}} \\
Model & Task & Checkpoint & IK (mm) & ID & V-OOD & S-OOD & B-OOD & Extra \\
\midrule
X-VLA & Buttons & 4k & 10 & 5 & 5 & 5 & 5 & 3 \\
 & Towel & 6k & 5 & 5 & 5 & 5 & 5 & 3 \\
 & Puzzle & 8k & 5--10 & 5 & 5 & 5 & 5 & 3 \\
\midrule
HyVLA & Buttons & 11k & 10 & 5 & 5 & 5 & 5 & 3 \\
 & Towel & 7.5k & 5 & 5 & 5 & 5 & 5 & 3 \\
 & Puzzle & 7.5k & 5--10 & 5 & 5 & 5 & 5 & 3 \\
\midrule
Fast-WAM & Buttons & 15k & --- & 5 & 5 & 5 & 5 & 3 \\
 & Towel & 5k & --- & 5 & 5 & 5 & 5 & 3 \\
 & Puzzle & 8k & --- & 5 & 5 & 5 & 5 & 3 \\
\midrule
OpenWAM & Buttons & 16k & 10 & 5 & 5 & 5 & 5 & 3 \\
 & Towel & 6k & 10 & 5 & 5 & 5 & 5 & 3 \\
 & Puzzle & 20k & 10 & 5 & 5 & 5 & 5 & 3 \\
\midrule
$\pi_{0.5}$ & Buttons & 15k & --- & 5 & 5 & 5 & 5 & 3 \\
 & Towel & 2k & --- & 5 & 5 & 5 & 5 & 3 \\
 & Puzzle & 3k & --- & 5 & 5 & 5 & 5 & 3 \\
\bottomrule
\end{tabular}
\end{table*}

\paragraph{Evaluation cohort.}
The main comparison contains 345 runs: five policies, each evaluated on 69 cases across three tasks. Each model--case pair contributes one scored run.

\paragraph{Button sequences and missing-color adaptation.}
The task presents four successive colors and asks the robot to press the corresponding buttons in order, then return both arms. ID uses five sequences; semantic cases rephrase the instruction, behavioral cases change the sequence, and visual cases change lighting, table height, or background. The 23 cases per model use inference-gated displays: each color remains visible until its policy request completes (at least 2\,s), the first three output chunks are withheld, and the fourth is retained for execution after the display turns black. The policies retain their native image-history interfaces. Three separate missing-color trials replace the blue button and require skipping that color.

\paragraph{Continuation.}
The three continuation cases are included in each 23-case suite and broken out from the 20 ordinary cases in \cref{tab:real-results}. Towel cases start after a manually completed bottom-to-top fold and require the left-to-right fold. The three puzzle cases start with the carrot, broccoli, or eggplant already inserted, respectively, consistently across models; the robot continues with the remaining pieces. Recorded Subtask includes credit for the precompleted state.

\subsection{Scoring and Results}
\label{app:real-scoring}
\paragraph{Terminal success.}
SR averages the on-site verified terminal labels, which take precedence over checklist annotations, and is reported as a percentage.

\paragraph{Subtask scoring.}
Button Subtask uses four effective-button credits, including appropriate skipping of the missing color; observing the sequence alone earns no progress credit. Puzzle Subtask uses four catalog credits: recognition of the completed state and three target-placement items.
Towel folding has three core subgoals: recognizing the initial or continuation state, completing the first fold or correctly skipping it when precompleted, and completing the second fold; reported Subtask values retain the recorded per-trial percentages.

\Cref{tab:capabilities} separates ordinary and missing-color/continuation cases within each task. Its Overall columns average terminal success and recorded Subtask percentages equally across all 69 cases per model; each task contributes 23 cases. \Cref{tab:real-results} provides condition-level success counts.

\begin{table*}[!tp]
\centering\footnotesize
\setlength{\tabcolsep}{4pt}
\caption{\textbf{T4 task outcomes.} ID and each OOD column report successes out of five cases. Extra reports successes out of three missing-color cases for Buttons or continuation cases for Towel/Puzzle. Ord. Sub. averages Subtask over the 20 ID/OOD cases; Extra Sub. averages the three extra cases, following the scoring definitions in \cref{app:real-scoring}. Aggregate ordinary success and the 69-case Overall appear in \cref{tab:capabilities}.}
\label{tab:real-results}
\begin{tabular}{llrrrrrrr}
\toprule
Model & Task & ID & V-OOD & S-OOD & B-OOD & Extra & Ord. Sub. & Extra Sub. \\
\midrule
\multirow{3}{*}{X-VLA} & Buttons & 0/5 & 0/5 & 0/5 & 0/5 & 1/3 & 10.00 & 33.33 \\
 & Towel & 0/5 & 0/5 & 0/5 & 0/5 & 0/3 & 17.50 & 0.00 \\
 & Puzzle & 0/5 & 0/5 & 0/5 & 0/5 & 0/3 & 0.00 & 25.00 \\
\midrule
\multirow{3}{*}{HyVLA} & Buttons & 0/5 & 0/5 & 0/5 & 0/5 & 0/3 & 0.00 & 0.00 \\
 & Towel & 0/5 & 0/5 & 0/5 & 0/5 & 0/3 & 0.00 & 0.00 \\
 & Puzzle & 0/5 & 0/5 & 0/5 & 0/5 & 0/3 & 0.00 & 16.67 \\
\midrule
\multirow{3}{*}{Fast-WAM} & Buttons & 0/5 & 0/5 & 0/5 & 0/5 & 0/3 & 5.00 & 0.00 \\
 & Towel & 0/5 & 0/5 & 0/5 & 0/5 & 0/3 & 20.00 & 0.00 \\
 & Puzzle & 0/5 & 0/5 & 0/5 & 0/5 & 0/3 & 11.25 & 16.67 \\
\midrule
\multirow{3}{*}{OpenWAM} & Buttons & 0/5 & 0/5 & 0/5 & 0/5 & 0/3 & 0.00 & 0.00 \\
 & Towel & 0/5 & 1/5 & 0/5 & 0/5 & 0/3 & 31.67 & 22.22 \\
 & Puzzle & 0/5 & 0/5 & 0/5 & 0/5 & 0/3 & 23.75 & 33.33 \\
\midrule
\multirow{3}{*}{$\pi_{0.5}$} & Buttons & 0/5 & 1/5 & 1/5 & 0/5 & 0/3 & 30.00 & 8.33 \\
 & Towel & 3/5 & 2/5 & 2/5 & 0/5 & 1/3 & 65.83 & 77.78 \\
 & Puzzle & 0/5 & 2/5 & 1/5 & 2/5 & 3/3 & 66.25 & 100.00 \\
\bottomrule
\end{tabular}
\end{table*}

\begin{figure*}[!tp]
\centering
\includegraphics[width=\linewidth]{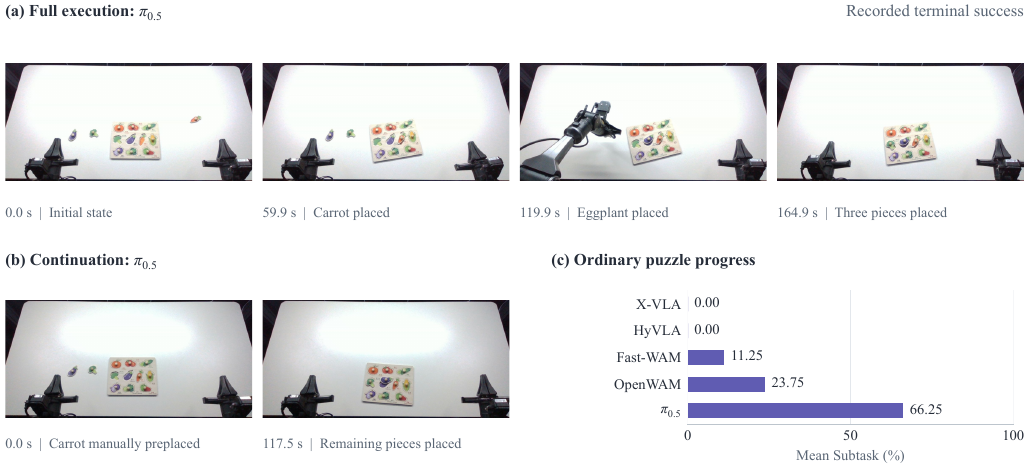}
\caption{\textbf{Real-robot execution, continuation, and partial progress.} Original front-camera frames from two $\pi_{0.5}$ puzzle runs, with time relative to recording start. (a) Full execution places the carrot, eggplant, and broccoli; the run succeeds without intervention. (b) Continuation starts with the carrot manually preplaced and proceeds with the remaining pieces. (c) Bars show mean four-item Subtask (\%) on the 20 ordinary puzzle cases per model. Continuation credit is excluded.}
\label{fig:real-examples}
\label{fig:real-progress}
\end{figure*}

\begin{figure*}[!tp]
  \centering
  \includegraphics[width=0.90\textwidth]{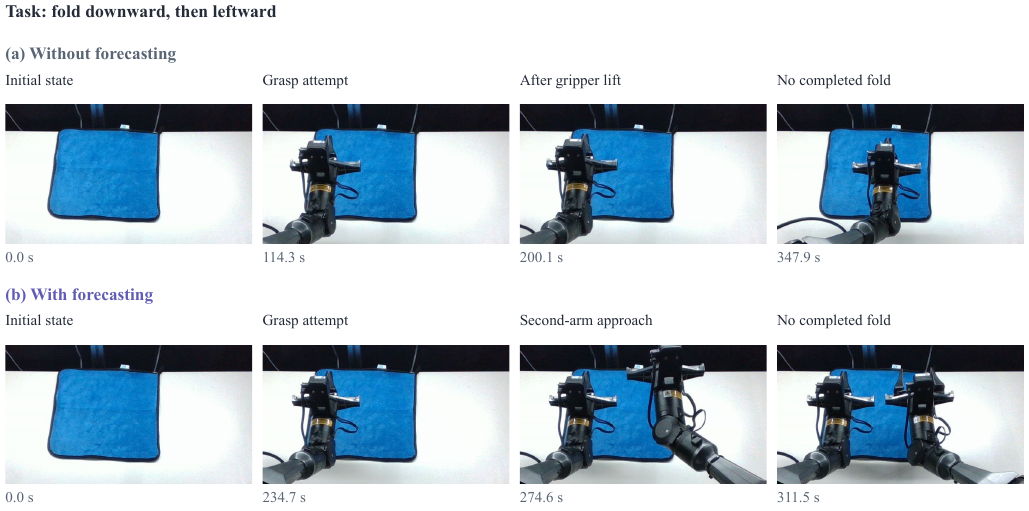}
  \caption{\textbf{PyRUA-Lean towel-folding attempts on real robots.} Two runs use the same layout and downward-then-leftward fold instruction. Each row follows one complete run, without (a) or with (b) forecasting. Both runs return a positive opening-based grasp signal, but the requested folds are not completed. In (a), a small gripper lift and subsequent grasp attempts leave the towel on the table; in (b), the agent proceeds to approach with the second arm while the towel remains unfolded. Frames are original front-camera images with a shared display crop, and times are relative to the start of each recording.}
  \label{fig:real-hybrid-towel}
\end{figure*}

\paragraph{Task outcomes.}
On ordinary cases, $\pi_{0.5}$ succeeds in 2/20 button, 7/20 towel, and 5/20 puzzle trials, versus 1/20 towel trials for OpenWAM and no other terminal successes. X-VLA succeeds in 1/3 missing-color button trials, versus zero for the other policies. Ordinary-button Subtask is 30\% for $\pi_{0.5}$, 10\% for X-VLA, 5\% for Fast-WAM, and zero for HyVLA/OpenWAM. On continuation cases, $\pi_{0.5}$ succeeds in 1/3 towel and 3/3 puzzle trials; all other configurations have zero successes. Ordinary-puzzle Subtask averages 66.25\%, 23.75\%, and 11.25\% for $\pi_{0.5}$, OpenWAM, and Fast-WAM, respectively, and zero for X-VLA and HyVLA. The latter two models' nonzero puzzle progress across the full 23-case suite comes entirely from continuation cases. \Cref{fig:real-examples} shows frames from a successful ordinary $\pi_{0.5}$ run and a separate continuation run.

\subsection{Motion Diagnostics}
\label{app:real-motion-records}
\paragraph{Measured motion.}
\Cref{tab:real-motion} reports measured end-effector motion on the 20 ordinary cases per model/task. Path length sums the arms; displacement and SPARC average them, with null measurements omitted and valid SPARC counts shown.
\begin{table}[!htbp]
\centering\footnotesize
\setlength{\tabcolsep}{4pt}
\caption{\textbf{Measured motion on ordinary T4 cases.} Each row includes 20 cases. Path length sums both arms; displacement and SPARC average them. Parentheses give valid SPARC counts.}
\label{tab:real-motion}
\begin{tabular}{llrrr}
\toprule
Model & Task & Path (m) & Displ. (cm) & SPARC (valid $n$) \\
\midrule
\multirow{3}{*}{X-VLA} & Buttons & 1.58 & 5.06 & -6.70 (19) \\
 & Towel & 8.00 & 18.48 & -3.64 (17) \\
 & Puzzle & 5.47 & 9.74 & -4.05 (16) \\
\midrule
\multirow{3}{*}{HyVLA} & Buttons & 0.65 & 3.63 & -33.68 (19) \\
 & Towel & 1.25 & 11.36 & -19.42 (20) \\
 & Puzzle & 0.47 & 3.48 & -17.28 (20) \\
\midrule
\multirow{3}{*}{Fast-WAM} & Buttons & 2.93 & 11.91 & -6.55 (20) \\
 & Towel & 10.03 & 26.04 & -3.56 (20) \\
 & Puzzle & 7.26 & 20.40 & -5.08 (20) \\
\midrule
\multirow{3}{*}{OpenWAM} & Buttons & 1.10 & 1.28 & -8.35 (19) \\
 & Towel & 6.28 & 26.62 & -5.82 (20) \\
 & Puzzle & 4.23 & 14.46 & -6.90 (20) \\
\midrule
\multirow{3}{*}{$\pi_{0.5}$} & Buttons & 2.79 & 11.62 & -14.51 (20) \\
 & Towel & 7.21 & 16.41 & -4.70 (20) \\
 & Puzzle & 5.70 & 8.48 & -7.47 (20) \\
\bottomrule
\end{tabular}
\end{table}

\paragraph{Execution records and provenance.}
The execution records link each case to its instruction, policy configuration, terminal task label, Subtask score, and recorded observations and actions.

\subsection{PyRUA-Lean Hybrid Agent on Real Robots}
\label{app:real-hybrid}
We also evaluated the PyRUA-Lean hybrid agent on real-robot towel folding.

\paragraph{Towel-folding deployment.}
The configurations without and with forecasting are each evaluated on the same five towel-folding cases: three require folding from bottom to top and then from left to right, and two require folding from top to bottom and then from right to left. They share the DeepSeek decision model and robot interface; forecasting uses a real-robot LingBot-VA checkpoint. Neither configuration completes the task in the five recorded trials (0/5 each). \Cref{fig:real-hybrid-towel} follows two runs on the same layout.

\paragraph{Grasp feedback and physical progress.}
Both illustrated runs receive a positive grasp signal based on residual gripper opening after a close command. Without forecasting, the agent commands a small gripper lift, reopens the gripper, and adjusts the contact location, while the towel remains on the table. With forecasting, the agent records the left grasp as established and proceeds to approach with the right arm; the run ends before either requested fold is completed. These cases show why a positive gripper-opening signal needs to be checked against the resulting cloth motion and support state.

\FloatBarrier

\fi

\end{document}